\pdfoutput=1
\documentclass[10pt, logo, copyright, nonumbering]{nvidiatechreport}

\usepackage{hyperref}
\usepackage{url}
\usepackage{colortbl}
\usepackage{nicefrac}
\usepackage{microtype}
\usepackage[dvipsnames]{xcolor}
\usepackage{multirow}
\usepackage{multicol}
\usepackage{graphicx}
\usepackage{xspace}
\usepackage{amsmath}
\usepackage{adjustbox}
\usepackage{tcolorbox}
\usepackage{amssymb}
\usepackage{enumitem}
\usepackage{wrapfig}
\usepackage{xcolor}
\usepackage{subcaption}
\usepackage{float}
\usepackage{stfloats}
\usepackage{listings}
\usepackage{mdframed}
\usepackage{arydshln}
\usepackage{booktabs}

\usepackage{makecell}
\usepackage[numbers]{natbib}
\usepackage{caption}
\usepackage{array}
\usepackage{algorithm}
\usepackage{algpseudocode}

\newtheorem{proposition}{Proposition}

\tcbuselibrary{listings,breakable}

\definecolor{pastelblue}{RGB}{173,216,230}
\definecolor{pastelyellow}{RGB}{255,253,208}
\definecolor{pastelpink}{RGB}{255,209,220}
\definecolor{pastelgreen}{RGB}{176,226,172}
\definecolor{pastellavender}{RGB}{230,230,250}

\definecolor{NvidiaGreen}{RGB}{118, 185, 0}
\definecolor{rfgreen}{RGB}{238,245,222}

\title{ Learning Libraries of Scheduling Heuristics with Verifiable Rewards}

\author{
\mbox{Saif Punjwani$^{1,2}$},\quad \mbox{Zhiting Zhu$^{1}$},\quad \mbox{Wael Boukhobza$^{1}$},\quad \mbox{Jiang Yan Xu$^{1}$},\quad \mbox{Cong Ding$^{1}$},\quad \mbox{Micah Goldblum$^{2}$},\quad \mbox{Klaus Ma$^{1}$}\\
{\normalfont\fontsize{9}{11}\selectfont $^{1}$NVIDIA\qquad $^{2}$Columbia University}
}

\begin{abstract}
\textbf{Abstract:}
NP-hard problems are expensive to solve exactly at scale, so practitioners resort to heuristics, hand-written rules that execute quickly and give acceptable approximate answers. Workload scheduling is one such case. If a system receives more requests than it can serve, the rule chooses the next request, and experts rewrite the rule when the workload or goals change. Since a priority rule is a concise expression, and a simulator can score it precisely on recorded traces, those scores can serve as verifiable rewards to teach a language model to write such rules. But no rule will work well across all traffic patterns and service targets, so our goal is a library of complementary heuristics. We introduce \textbf{RuleForge}, a framework for building this library. On each round, we ask a writer model to write rules given scheduling goals the current library misses, test the candidates in a simulator, and retain those that most improve the library. We train the writer with a Shapley-value reward we call \emph{library credit}, which rates each candidate by what it contributes over the current library across all training goals (giving duplicates zero credit and dividing joint gains among samples). A separate selector model learns which rule to use in each window of a workload, and we repeat the process several times to build a small library. For the same simulator budget or GPU time, RuleForge beats thirteen LLM-driven baselines on overloaded LLM inference scheduling and all eleven LLM-driven baselines tested on four classical NP-hard problems (job-shop and flow-shop scheduling, bin packing, and the traveling salesman problem). We attribute most of RuleForge's gain over CALM's reward to library credit. Using two public GPU cluster traces, RuleForge rules beat replays of documented policies of eight production schedulers in meeting more goals, while deciding within microseconds.
\end{abstract}

\begin{document}

\maketitle

\section{Introduction}
\label{sec:intro}
\suppressfloats[t]

Many core decisions in computer systems are instances of NP-hard problems, so systems in production use small, hand-written heuristics. We focus on the example of scheduling workloads. Even on one machine without preemption, minimizing total job completion time with release dates ($1 \mid r_j \mid \sum C_j$) is strongly NP-hard \citep{pinedo2022scheduling}, and LLM servers, GPU clusters, and agent servers all have such ordering problems. In all three settings, these rules are written manually by engineers and updated when traffic or service targets change.

Take, for example, a language model server shared by many tenants, where a tenant is a customer or team that makes requests and has a service guarantee on the server. Under overload, the server must choose the next waiting request, not knowing what will come later, so a priority rule gives a score to waiting requests in microseconds and runs the highest-scoring request next \citep{yoo2003slurm,kwon2023vllm}. For example, shortest first scores a request as the negative of its length so that the shortest waiting request runs first. The operator evaluates a rule by goals, constraints on metrics like the share of service each tenant receives, how long requests wait, and how many get served during a window of the workload.

\begin{figure}[t]
\centering
\includegraphics[width=\linewidth]{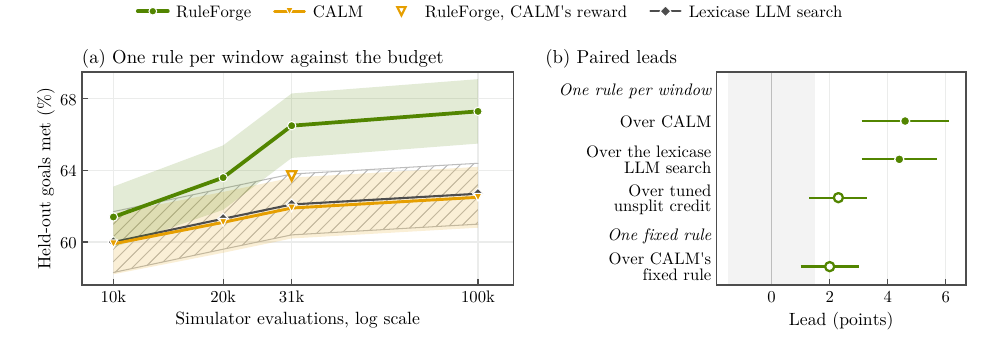}
\caption{ \textbf{With one rule per window, RuleForge meets more held-out inference goals across tested budgets than CALM and the lexicase LLM search.} (a) Five-seed means and 95\% intervals (hatched for lexicase search), with every method scaling its generations to each budget. The open triangle trains RuleForge with CALM's reward. (b) Paired gains (percentage points of goals met) at the common budget; unsplit credit is tuned at the full budget, and the fixed rule runs without a selector. Gray shading marks the 1.5-point practical threshold (Section~\ref{sec:setup}); filled marks have their entire 95\% interval above the threshold while hollow marks indicate smaller gains.}
\label{fig:headline}
\end{figure}

While it is difficult to find an optimal schedule, checking any given rule is quick. A simulator can replay a captured workload with any rule and exactly report what goals the rule achieves and the extent to which it fails on the others, giving verifiable feedback to train a language model. LLM-driven search keeps the programs that perform well in such a simulator \citep{romeraparedes2024funsearch,liu2024eoh,ye2024reevo,novikov2025alphaevolve,cheng2025adrs}. Some approaches evolve sets of complementary heuristics \citep{liu2025eohs,zhou2026dsevolve}, and others train the model with reinforcement learning \citep{surina2025evotune,huang2026calm}. Most methods reward a rule by its own score or by the amount it improves over a single reference rule (in CALM \citep{huang2026calm}, its best parent in the prompt), while prior set-level RL rewards \citep{wang2026testdecision} do not split shared gains across sampled rules.

Since no one rule will work for every workload and service target, we maintain a \emph{library} of verified rules with a selector. Because the value of a new rule is defined by how much it improves the library, rewarding each rule on its standalone score is flawed in two ways. First, it rewards duplicates: if our library already covers typical workloads with shortest first, another shortest-first rule still gets a high standalone score without adding coverage, whereas a rule with a lower standalone score that improves performance on a previously uncovered workload extends the library's coverage. Second, standalone rewards double-count progress: when three rules sampled from the same prompt solve the same missed goal, all three get full credit even though together they add only one satisfied goal.

We introduce \textbf{RuleForge}, which grows a library from a few hand-written rules over three generations (see Algorithm~\ref{alg:loop} in Appendix~\ref{app:recipe}). In each generation, the writer model proposes rules for the goals the library misses, the verifier checks each candidate in the simulator, and greedy admission adds the verified rules that most raise the library's value (measured by the number of training goals that some library rule covers with partial credit for near misses). During deployment, the selector model selects one rule from the library ahead of each workload window, and that single rule expression determines all scheduling decisions during the window without additional model calls.

The key idea in RuleForge is the writer's reward, which we call the \emph{library credit}. The writer is trained using reinforcement learning on groups of eight rules generated from one missed goal, where the library credit measures how much each group's verified rules improve the library across all training goals and divides that improvement among the group by Shapley values (Section~\ref{sec:method}). A rule that duplicates an existing library rule gets zero credit, a rule that is the only one in its group to solve a missed goal receives the full improvement from that goal, and rules that solve the same goal split the shared credit. Under Group Relative Policy Optimization (GRPO) \citep{shao2024deepseekmath}, unsplit credit \citep{wang2026testdecision} optimizes each generated rule in isolation, pushing the model toward a single safe fix, whereas library credit optimizes the collective gain of multiple rules sampled together, encouraging the writer to cover different missed goals (Proposition~\ref{prop:greedy}).

We benchmark RuleForge with Nemotron 3.5 Lightning \citep{nemotron2026lightning35} on seven problems: three trace-driven scheduling problems (LLM inference requests, agent programs, and GPU cluster jobs), and four classical NP-hard problems (dynamic job-shop and flow-shop scheduling, online bin packing, and the traveling salesman problem). Our primary benchmark is the scheduling of LLM inference under sustained overload on the BurstGPT trace \citep{wang2025burstgpt}, where every method uses the same base model, hand-written rules, verifier, and simulator or GPU budget. For each held-out window, and with only one rule, RuleForge satisfies the most goals of any method (Figure~\ref{fig:headline}) and outperforms CALM and the lexicase LLM search by more than our pre-specified 1.5-point practical threshold. This improvement over CALM occurs entirely on graded goals, which no hand-written rule satisfies (Table~\ref{tab:main}).

RuleForge stays ahead of the lexicase LLM search across all seven base models, beats all eleven LLM-driven baselines on four classical problems, and improves on a selector over classical heuristics on all four. Outside of scheduling, our library credit also improves unit-test generation and cloud spot-instance policies (Section~\ref{sec:results_transfer}). On the public Philly \citep{jeon2019philly} and Alibaba \citep{duan2026gfs} GPU cluster traces, RuleForge outperforms replays of eight production schedulers when selecting one RuleForge rule per window, whereas our comparison against a rolling-horizon mixed-integer program (MIP) remains inconclusive (Section~\ref{sec:results_systems}).

We make three contributions.
\begin{itemize}
\item \textbf{Shapley library credit.} We define a group-level writer reward that credits each rule with what it adds to the library on all training goals and splits shared gains by Shapley values. We derive the exact multi-sample objective it ascends under GRPO (Proposition~\ref{prop:greedy}, Section~\ref{sec:method}).
\item \textbf{RuleForge.} Our iterative framework converts this credit into a compact library of interpretable rules plus a selector, with each rule being a single expression which can decide in tens of microseconds with no model in the decision path (Figure~\ref{fig:overview}, Table~\ref{tab:rules_main}).
\item \textbf{Empirical validation and reward ablations.} Switching out our credit with CALM's reward largely eliminates RuleForge's benefit over CALM, and removing any part of the library credit (its library baseline, its Shapley split, or its credit on other goals) reduces goals met (Section~\ref{sec:results_credit}).
\end{itemize}

\section{Problem statement}
\label{sec:problem}

Because live schedulers must make decisions in microseconds without a model call, operators seek rules that are fast, inspectable, and compact enough to be proposed by a language model and verified by a simulator at scale. We view a heuristic as a priority \emph{rule} $r$ \citep{pinedo2022scheduling}, an arithmetic expression over an option's features with at most one conditional branch. At each decision, the rule scores every option (e.g., waiting job, open bin, unvisited city) and takes the top. An instance $x$ is either a recorded workload window (LLM requests, agent programs, GPU jobs), or a class of generated classical instances of fixed size or load. Running $r$ on $x$ gives metrics $\mu(r,x) \in \mathbb{R}^{d}$, e.g., share of requests served.

A \emph{goal} $g = (x, \mathcal{J}, \tau, \bowtie)$ sets a threshold $\tau_j$ and a direction $\bowtie_j \in \{\le, \ge\}$ on each metric $j \in \mathcal{J}$. The verifier runs $r$ on $x$, once (counted as one evaluation), and returns whether $r$ satisfies $g$,
\begin{equation}
\label{eq:verifier}
v(r, g) = \mathbf{1}\big[\, \mu_j(r,x) \bowtie_j \tau_j \text{ for all } j \in \mathcal{J} \,\big].
\end{equation}
Goals are set up in advance. For inference scheduling, we draw each goal's thresholds from the range of outcomes achieved by the hand-written rules on its window.

For the harder, multi-metric goals that no hand-written rule satisfies, the binary verdict $v(r,g)$ is zero for all but a vanishing fraction of candidates, so that search and reinforcement learning have no signal. To reward partial progress toward these goals without letting a candidate rule sacrifice metrics already satisfied, we call goals for which at least one hand-written rule falls short of only one threshold \emph{graded}. The held-out inference goals split evenly between these graded goals and feasible goals, where at least one hand-written rule satisfies every metric.

For each graded goal, we fix one \emph{remaining metric}, the one the hand-written rules miss by the least, so that how much partial progress a rule has made depends on it alone. A rule that satisfies every other threshold gets a \emph{graded score} $s(r,g) < 1$, the proportional amount that it improves on the best hand-written value $u$ on that metric, floored at zero and capped below one (Equation~\ref{eq:graded}, Appendix~\ref{app:rules}). Say that $u$ is a 0.20 tenant-share error and the goal asks for 0.10. A rule that gets to 0.15 trims the error by a quarter compared to $u$ and scores 0.25, while a rule that gets to 0.10 satisfies the goal and scores 1. In every other case the score is the verdict, $s(r,g) = v(r,g)$.

Since conflicting goals require different trade-offs, there is no single rule that satisfies all goals. A \emph{library} $L$ is a set of rules, and a \emph{selector} $\sigma$ picks which \emph{chosen rule} $\sigma(g)$ to run on each goal $g$. Since end-to-end misses could reflect either missing rules in $L$ or poor performance by the selector, we separately evaluate library coverage and deployed selection across goals $g \sim \mathcal{D}$. \emph{Goals met} is the proportion of goals for which the selector chooses a rule $\sigma(g)$ that satisfies them, whereas the \emph{library oracle} is the proportion of goals satisfied by any rule in $L$, which defines a hard ceiling for a selector's performance on $\mathcal{D}$,
\begin{equation}
\label{eq:metrics}
V(L, \sigma) = \mathbb{E}_{g \sim \mathcal{D}}\, v\bigl(\sigma(g), g\bigr), \qquad V^*(L) = \mathbb{E}_{g \sim \mathcal{D}}\, \max_{r \in L} v(r,g).
\end{equation}
Binary verdicts flatten $V^*(L)$ on unmet training goals. Thus during training, RuleForge grows $L$ to raise a graded training surrogate called the \emph{library value} $F$, which sums the library's best graded score over the training goals $G$,
\begin{equation}
\label{eq:value}
F(L) = \sum_{g \in G} s(L, g), \qquad s(L,g) = \max_{r \in L} s(r, g).
\end{equation}
Since a new rule never decreases $s(L,g)$, and never contributes more to a library than it does to any subset of it, $F$ is monotone submodular \citep{nemhauser1978submodular}. This explains why greedy rule admission (Section~\ref{sec:method}) enjoys its $1 - 1/e$ guarantee, and why every rule's marginal gain over $L$ is well-defined.

\paragraph{Budget and task.} Given hand-written rules $L_0$ and training goals $G$, the goal is to choose a library $L \supseteq L_0$ and a selector $\sigma$ that maximizes $V(L, \sigma)$ under a budget of $N$ evaluations. This budget counts every simulation, except for those on held-out goals, including the ones that score the reinforcement-learning samples. On inference scheduling, the shared budget is the number of evaluations that RuleForge uses for its three generations (Appendix~\ref{app:cost}).

Since a scheduler runs one rule at a time, our main protocol assigns one rule to each held-out window, the one that the selector most often chose for the goals in the window. We found that evaluating each goal with its own selected rule (one rule per goal) did better in every run, and thus report that as an upper bound. On the four classical problems a goal constrains the average gap or tardiness over a family of training instances, and we report the chosen rule's average gap or tardiness over the test sets.

\section{RuleForge}
\label{sec:method}
\label{sec:method_loop}

Starting from hand-written rules $L_0$, RuleForge runs three generations of five steps: (1) proposing rules for missed goals, (2) verifying and greedily admitting top survivors, (3) scoring writer groups by library credit, (4) updating the writer via GRPO, and (5) training the selector (Figure~\ref{fig:overview}, Algorithm~\ref{alg:loop}, and terminology in Appendix Table~\ref{tab:terms}). Both admission (Step 2) and the library credit (Step 3) use the same quantity, the gain a rule adds to $F(L)$.

\begin{figure}[t]
\centering
\includegraphics[width=\linewidth]{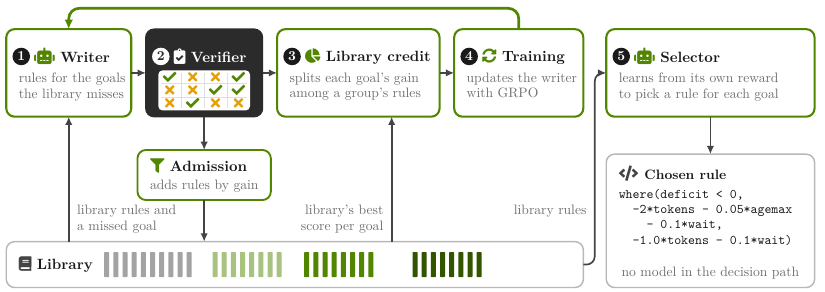}
\caption{ \textbf{One generation of RuleForge, Steps 1--5 of Section~\ref{sec:method}.} A generation starts at the writer, Step 2 covers the verifier and admission, and training returns an updated writer to start again. Each arrow exiting the library reads the current library. In the verdict grid, rows are goals and columns are rules. In the library, gray ticks are hand-written rules and green ticks are admitted rules, darker for later generations. The rule shown is the second most-picked inference rule (Table~\ref{tab:final_rules}, features in Table~\ref{tab:app_features}).}
\label{fig:overview}
\end{figure}

\paragraph{Step 1: Writing for missed goals.} To steer the proposals towards filling the identified gaps, we build one prompt for each graded training goal that is missed, listing the current library, the closest rule, and which threshold it misses. For each prompt we then sample six rules from the writer. To explore local constant and feature edits, without making extra calls to the model, grammar mutation adds a random edit of a library rule for every proposal that parses, generating up to twelve candidates per prompt.

\paragraph{Step 2: Verification and admission.} Since most candidates do not improve on the library, the verifier first \emph{prescreens} each candidate on just its goal's instance $x$. A candidate survives this prescreen if it either (1) meets a goal on $x$ which the library misses, or (2) meets all but one of a missed graded goal's thresholds and improves upon the library's best value for the remaining metric by a small fixed step. Every generation produces a few hundred survivors, which are then run on all of the training instances. Admission then adds survivors one at a time, taking the survivor of largest gain in library value,
\begin{equation}
\label{eq:admission}
\mathrm{gain}(r \mid L) = F(L \cup \{r\}) - F(L) = \sum_{g \in G} \bigl[s(r,g) - s(L,g)\bigr]_+,
\end{equation}
 and it recomputes each gain after every addition until $K = 8$ rules have joined. This greedy choice ensures at least $1 - 1/e$ of the best gain of any $K$ survivors, since $F$ is monotone submodular \citep{nemhauser1978submodular}.

\paragraph{Step 3: The library credit.}
\label{sec:method_credit}
Admission jointly evaluates a group of rules because only the best new rule on each goal increases $F(L)$, while GRPO must reward each individual sample in a group with a scalar. The writer trains on groups of $n = 8$ rules $r_1, \dots, r_n$ on a single missed goal $g$, the \emph{prompting goal}. These groups are generated on-policy from the current writer against the updated library $L$, independently from Step 1 proposals, and their survivors are added to the next generation's admission candidates. Fresh samples fill the majority of slots in a group, and rule reuse fills the remaining slots with rules previously verified, whose verdicts are already cached and thus do not require evaluation. To attribute the group's joint library gain to individual rules, we think of the group as a cooperative game. Since $L$ is fixed after admission, the marginal gain of rule $r_i$ on training goal $g'$, and the joint gain $\gamma(S)$ of any subset $S$ of the group are
\begin{equation}
\label{eq:marginal}
\Delta_i(g') = \mathbf{1}[\, r_i \text{ survives} \,]\, \bigl[s(r_i, g') - s(L, g')\bigr]_+, \qquad \gamma(S) = \sum_{g' \in G} \max_{r_i \in S} \Delta_i(g'),
\end{equation}
 where $\gamma(S)$ quantifies how much admitting survivors in $S$ would improve $F(L)$. A rule that fails prescreening receives 0 credit on any goal. To prevent duplicates of $L$ from receiving credit and to fairly credit overlapping fixes, each rule receives its Shapley value \citep{shapley1953value,littlechild1973airport}, the average of the gain it contributes when the group's rules join the library in all possible orders,
\begin{equation}
\label{eq:writer_reward}
R_W(r_i) = \sum_{g' \in G} \phi_i(g'), \qquad \phi_{(k)}(g') = \sum_{j=1}^{k} \frac{\Delta_{(j)}(g') - \Delta_{(j-1)}(g')}{n - j + 1},
\end{equation}
 where the group's gains on $g'$ are ordered as $\Delta_{(1)}(g') \le \dots \le \Delta_{(n)}(g')$, with $\Delta_{(0)}(g') = 0$, and the rank-$k$ rule $r_i$ in this order gets $\phi_i(g') = \phi_{(k)}(g')$. Then $R_W$ (the \emph{library credit}) consists of three parts: (1) the \emph{library baseline} $s(L, g')$, (2) the Shapley \emph{split} of each goal's gain among the group, and (3) the \emph{credit on other goals} via the training goals $g' \ne g$.

\begin{figure}[t]
\centering
\includegraphics[width=\linewidth]{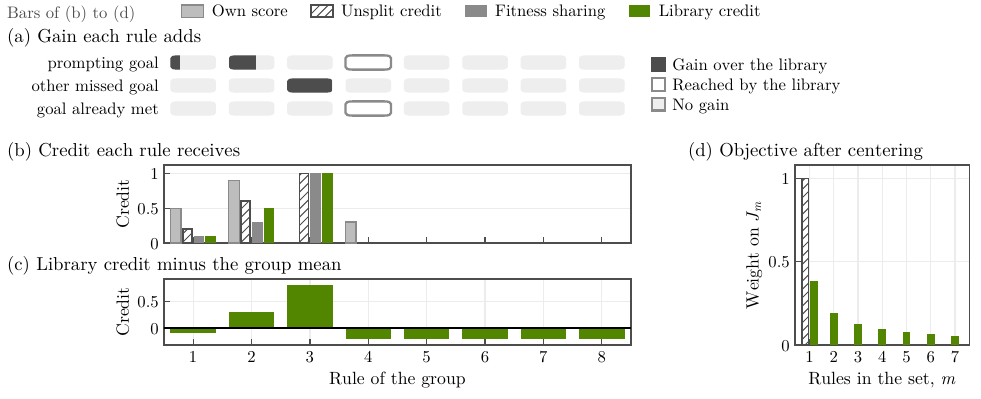}
\caption{ \textbf{The library credit gives library repeats zero credit and gives the highest-scoring rule sole credit for the gain it alone achieves.} (a) The gains of the Step 3 group on three goals. (b) Own score is each rule's graded score on the prompting goal. It gives the repeat the library's 0.3 and rule 3 nothing. Fitness sharing \citep{mckay2000fitnesssharing} splits both graded gains in half. (c) With credits centered at the group mean, the repeat gets the same negative credit as a failed rule. (d) Weights on $J_m$, the expected gain of $m$ sampled rules, normalized to sum to one.}
\label{fig:credit}
\end{figure}

For each goal, the library credit splits each increment of gain equally among rules which hit it. On the group in Figure~\ref{fig:credit}, rules 1 and 2 raise the prompting goal's graded score by 0.2 and 0.6 above the library's 0.3, respectively. Rules 1 and 2 share the first 0.2, and rule 2 receives the remaining 0.4 on its own, hence the credit is 0.1 and 0.5. Rule 3 independently solves another goal that the library misses, receiving the entire gain on it. Rule 4 merely repeats the library and receives no credit. Since a group's gain on a goal is just the highest of its members' gains, computing the credit needs no additional simulation beyond verifying each rule.

\paragraph{Step 4: Training the writer.} The writer and the selector are both LoRA adapters \citep{hu2022lora} on the same base model. Before reinforcement learning, we supervise the writer on the hand-written rules that pair with their goals using supervised fine-tuning (SFT) to teach it a valid rule syntax and format (the \emph{SFT writer}). After admission in generations 0 and 1, the writer fine-tunes on its own admitted rules, then takes GRPO updates \citep{shao2024deepseekmath} on the library credit $R_W$ (Appendix~\ref{app:recipe}). Like Dr.\ GRPO \citep{liu2025drgrpo}, each GRPO update centers the credits on their group mean without dividing by their spread. RuleForge trains with the full recipe, which adds rule reuse, DAPO's dynamic sampling \citep{yu2025dapo}, GAPO's clipping \citep{jia2026gapo}, and GSPO's length-normalized ratio \citep{zheng2025gspo} on top of plain GRPO.

\paragraph{Step 5: Training the selector.} The selector consumes a goal and an instance summary (for inference, the statistics of the previous trace window) and produces a ranked list of at most three rules. Only the first rule runs at run time, but the other two can still give denser training feedback in case of a top-choice miss. On each new library, it is trained with first supervised fine-tuning, and then by GRPO, with a reward depending on the position $\mathrm{pos}(\ell, g)$ of the first rule in $\ell$ that satisfies $g$,
\begin{equation}
\label{eq:selector_reward}
R_\sigma(\ell, g) = w_{\mathrm{pos}(\ell, g)}, \qquad w = \bigl(1, \tfrac12, \tfrac14\bigr),
\end{equation}
and zero when no listed rule satisfies $g$, except on goals unreachable by the library, where a near miss gets partial credit (Appendix~\ref{app:recipe}).

\paragraph{At run time.} On inference scheduling, the selector reads the goals of the next window, and a summary of the previous one, once per window, in less than a second. The rule which it picks most frequently across those goals is used for the window. Whenever a slot becomes available, the rule scores the waiting requests in tens of microseconds on one CPU core, with no model along the decision path (see Table~\ref{tab:app_hparams_env}).

\paragraph{Why this reward.}
\label{sec:method_theory}
TestDecision's unsplit credit \citep{wang2026testdecision} rewards each rule individually without splitting shared gains. As such, when many rules fix the same goal, they all receive full credit and thus the writer is tempted to fix the same problems it has already solved. The library credit, in contrast, will count this shared gain only once. To more precisely compare these two rewards, and to also compare them to other group credits such as PKPO and leave-one-out, we will examine what objective these different credits optimize. We first analyze $J_m(\theta)$, the expected gain in library value $\gamma$ of $m$ rules that the writer $\pi_\theta(\cdot \mid g)$ samples independently for a missed goal $g$. Thus $J_1$ is the expected gain of one rule and $J_n$ is that of an entire group of rules ($J_1 \le \dots \le J_n$). To cover these group credits in one family, a semivalue credit $R_q$ of a rule averages its marginal gains over subsets of the other rules in its group, where the weight of each subset depends only on its size. Precisely, if the size of a subset of rules is $k \in \{0, \dots, n-1\}$, then $R_q$ gives it weight $q_k \ge 0$, with $\sum_k q_k = 1$. The unsplit credit is given by $q_0 = 1$. The library credit is given by $q_k = 1/n$ for all $k$.

\medskip\noindent\textbf{Proposition~\ref{prop:greedy}} (proof in Appendix~\ref{app:theory}). \emph{Assume that the $n$ rules of a group are drawn independently from the current writer $\pi_\theta(\cdot \mid g)$ and that the library $L$, and with it the game $\gamma$, is fixed before the group is sampled. Let each rule's credit enter the plain score-function gradient as its advantage, with no importance ratio, clipping or length normalization. Then every semivalue credit $R_q$ has the expected update}
\begin{equation}
\label{eq:objective}
\mathbb{E}\Bigl[\sum_{i=1}^{n} R_q(r_i)\, \nabla_\theta \log \pi_\theta(r_i \mid g)\Bigr] = \nabla_\theta \sum_{m=1}^{n} \frac{n\, q_{m-1}}{m}\, J_m(\theta),
\end{equation}
\emph{and centering the credits on their group mean adds $q_m - q_{m-1}$ to the weight of each $J_m$, with $q_n = 0$.}

\medskip
Centered unsplit credit ascends $(n-1) J_1$, the gain from a single rule alone, which is linear in each goal's success rate. The centered library credit ascends $\sum_{m=1}^{n-1} J_m/m$, which places highest weight on $J_1$, and weights higher-order sets more weakly (Figure~\ref{fig:credit}d). Set values saturate if any of the rules in the set succeed, so this weighting shifts credit from goals that the writer already solves. The writer that optimizes this objective still recovers at least a third of the maximum obtainable $J_1$ and $J_n$ (Proposition~\ref{prop:admission}) and opposing goals can only compete for the run's budget (Proposition~\ref{prop:conflict}). Section~\ref{sec:results_credit} also evaluates most of the credits in plain on-policy GRPO.

\section{Evaluation}
\label{sec:results}

\subsection{Setup}
\label{sec:setup}

\paragraph{Problems.} For inference scheduling, synthetic tenants generate BurstGPT requests at $3\text{--}6\times$ the server's capacity, so about a third of requests are served. Held-out goals appear on later parts of the trace than any training goal. The clairvoyant upper bound of the CP-SAT constraint solver \citep{ortools_cpsat} limits how many of the held-out goals a schedule can satisfy if it had foreknowledge of every arrival and could construct a separate schedule for each goal. The four classical problems include a dynamic job shop \citep{holthaus2000efficient}, a permutation flow shop, online bin packing, and the traveling salesman problem, the latter two from a benchmark of automatic heuristic design \citep{liu2024llm4ad,zheng2025mctsahd}.

\paragraph{Baselines.} We compare with thirteen LLM-driven methods and three baselines without an LLM (Table~\ref{tab:main}). All methods share the same base model, hand-written rules, and verifier, and all rules pass through the same admission and selector.

Multi-task MAP-Elites and the lexicase LLM search (which evolves the writer's proposals via lexicase selection over the training goals \citep{helmuth2015lexicase}) evaluate every rule against all training goals simultaneously. These two methods run for as many GPU hours (H100s) as the time RuleForge spends sampling and training, while all other methods share the same evaluation budget. Each baseline uses its published prompts and the best of its tuned and published settings. Only RuleForge incorporates grammar mutation, a supervised warm-up, rule reuse, and a prompt naming the library rule most similar to the goal, all of which were tuned on development windows disjoint from the held-out trace segments (Figure~\ref{fig:app_sens}).

\begin{table}[!t]
\centering
\setlength{\abovetopsep}{4pt}
\caption{ \textbf{RuleForge satisfies the most held-out inference goals under all protocols and outperforms all eleven LLM-driven baselines we evaluate on the four classical problems.} Five-seed means with 95\% intervals using Nemotron 3.5 Lightning. Multi-task MAP-Elites and lexicase search take as many GPU-hours as RuleForge (Appendix~\ref{app:recipe}), whereas other approaches execute 30,833 evaluations on inference (2,816 held-out goals) and 20,000 elsewhere. In job shop, the score is tardiness relative to genetic programming; the other classical scores are percentage gap from a reference bound (Appendix~\ref{app:benchmarks}). The fixed rule is the library rule satisfying the most training goals, and hand-written runs the selector over the ten seed rules on inference (or the domain's classical rule elsewhere). Each column's best method is bold and the best search without reinforcement learning is underlined.}
\label{tab:main}
\footnotesize
\setlength{\tabcolsep}{2.3pt}
\begin{tabular}{@{}lrrrrrrr@{}}
\toprule
& \multicolumn{3}{c}{Inference, goals met (\%) $\uparrow$} & Rel.\ tardiness $\downarrow$ & \multicolumn{3}{c}{Gap (\%) $\downarrow$} \\
\cmidrule(lr){2-4}\cmidrule(lr){5-5}\cmidrule(lr){6-8}
Method & Per window & Per goal & Leak-free & Dyn.\ job shop & Flow shop & Bin packing & TSP \\
\midrule
Hand-written rules & 43.6{\scriptsize$\,\pm$1.1} & 45.2{\scriptsize$\,\pm$1.1} & 40.0{\scriptsize$\,\pm$1.1} & 1.12{\scriptsize$\,\pm$0.034} & 3.35{\scriptsize$\,\pm$0.18} & 2.40{\scriptsize$\,\pm$0.23} & 24.6{\scriptsize$\,\pm$0.34} \\
\multicolumn{8}{@{}l}{\emph{No language model in the search}} \\
Classical pool & 55.3{\scriptsize$\,\pm$1.6} & 57.5{\scriptsize$\,\pm$1.6} & 51.5{\scriptsize$\,\pm$1.5} & 0.99{\scriptsize$\,\pm$0.031} & 2.64{\scriptsize$\,\pm$0.15} & 1.41{\scriptsize$\,\pm$0.14} & 7.4{\scriptsize$\,\pm$0.14} \\
Genetic programming & 60.6{\scriptsize$\,\pm$1.7} & 63.1{\scriptsize$\,\pm$1.8} & 56.8{\scriptsize$\,\pm$1.9} & 1.00{\scriptsize$\,\pm$0.028} & 3.05{\scriptsize$\,\pm$0.15} & 1.05{\scriptsize$\,\pm$0.10} & 6.0{\scriptsize$\,\pm$0.16} \\
Mutation, greedy admission & 60.5{\scriptsize$\,\pm$1.5} & 63.3{\scriptsize$\,\pm$1.8} & 56.7{\scriptsize$\,\pm$1.6} & 1.01{\scriptsize$\,\pm$0.027} & 3.02{\scriptsize$\,\pm$0.14} & 1.08{\scriptsize$\,\pm$0.10} & 7.2{\scriptsize$\,\pm$0.19} \\
\multicolumn{8}{@{}l}{\emph{LLM evolutionary search}} \\
FunSearch \citep{romeraparedes2024funsearch} & 60.6{\scriptsize$\,\pm$2.0} & 62.4{\scriptsize$\,\pm$2.0} & 56.7{\scriptsize$\,\pm$2.3} & 1.00{\scriptsize$\,\pm$0.035} & 3.00{\scriptsize$\,\pm$0.18} & 0.92{\scriptsize$\,\pm$0.11} & 5.9{\scriptsize$\,\pm$0.20} \\
EoH \citep{liu2024eoh} & 61.0{\scriptsize$\,\pm$1.9} & 62.8{\scriptsize$\,\pm$1.9} & 57.2{\scriptsize$\,\pm$1.8} & 1.00{\scriptsize$\,\pm$0.032} & 2.99{\scriptsize$\,\pm$0.17} & 1.02{\scriptsize$\,\pm$0.11} & 5.9{\scriptsize$\,\pm$0.18} \\
ReEvo \citep{ye2024reevo} & 60.8{\scriptsize$\,\pm$1.8} & 62.6{\scriptsize$\,\pm$1.9} & 56.9{\scriptsize$\,\pm$1.9} & 0.99{\scriptsize$\,\pm$0.033} & 2.99{\scriptsize$\,\pm$0.18} & 1.38{\scriptsize$\,\pm$0.16} & 5.6{\scriptsize$\,\pm$0.18} \\
MCTS-AHD \citep{zheng2025mctsahd} & 61.4{\scriptsize$\,\pm$1.7} & 63.2{\scriptsize$\,\pm$1.8} & 57.5{\scriptsize$\,\pm$1.8} & 0.98{\scriptsize$\,\pm$0.029} & 2.97{\scriptsize$\,\pm$0.15} & 0.81{\scriptsize$\,\pm$0.08} & \underline{5.2{\scriptsize$\,\pm$0.14}} \\
OpenEvolve \citep{sharma2025openevolve} & 61.3{\scriptsize$\,\pm$1.9} & 63.4{\scriptsize$\,\pm$2.1} & 57.5{\scriptsize$\,\pm$2.0} & 0.99{\scriptsize$\,\pm$0.038} & 2.98{\scriptsize$\,\pm$0.20} & 0.88{\scriptsize$\,\pm$0.12} & 5.8{\scriptsize$\,\pm$0.21} \\
ShinkaEvolve \citep{lange2025shinka} & 61.7{\scriptsize$\,\pm$2.0} & 63.7{\scriptsize$\,\pm$1.9} & 57.9{\scriptsize$\,\pm$2.3} & 0.98{\scriptsize$\,\pm$0.030} & 2.96{\scriptsize$\,\pm$0.16} & 0.79{\scriptsize$\,\pm$0.08} & 5.4{\scriptsize$\,\pm$0.16} \\
LEVI \citep{tanveer2026levi} & 61.7{\scriptsize$\,\pm$1.8} & 63.9{\scriptsize$\,\pm$1.9} & 57.9{\scriptsize$\,\pm$1.7} & 0.98{\scriptsize$\,\pm$0.033} & 2.96{\scriptsize$\,\pm$0.17} & 0.83{\scriptsize$\,\pm$0.10} & 5.4{\scriptsize$\,\pm$0.18} \\
\multicolumn{8}{@{}l}{\emph{Searches over sets of heuristics or against all training goals}} \\
EoH-S \citep{liu2025eohs} & 61.7{\scriptsize$\,\pm$1.8} & 64.3{\scriptsize$\,\pm$1.8} & 57.9{\scriptsize$\,\pm$1.7} & \underline{0.97{\scriptsize$\,\pm$0.027}} & \underline{2.95{\scriptsize$\,\pm$0.14}} & \underline{0.74{\scriptsize$\,\pm$0.07}} & \underline{5.2{\scriptsize$\,\pm$0.14}} \\
DSevolve \citep{zhou2026dsevolve} & 61.5{\scriptsize$\,\pm$1.8} & 64.1{\scriptsize$\,\pm$2.0} & 57.6{\scriptsize$\,\pm$1.9} & \underline{0.97{\scriptsize$\,\pm$0.036}} & 2.96{\scriptsize$\,\pm$0.19} & 0.86{\scriptsize$\,\pm$0.11} & 5.5{\scriptsize$\,\pm$0.20} \\
Multi-task MAP-Elites & 61.4{\scriptsize$\,\pm$1.7} & 65.8{\scriptsize$\,\pm$2.0} & 57.6{\scriptsize$\,\pm$1.9} & -- & -- & -- & -- \\
Lexicase LLM search & \underline{62.1{\scriptsize$\,\pm$1.9}} & \underline{66.7{\scriptsize$\,\pm$1.9}} & \underline{58.3{\scriptsize$\,\pm$1.9}} & -- & -- & -- & -- \\
\multicolumn{8}{@{}l}{\emph{Reinforcement learning in the loop}} \\
EvoTune \citep{surina2025evotune} & 62.1{\scriptsize$\,\pm$1.6} & 64.6{\scriptsize$\,\pm$1.9} & 58.2{\scriptsize$\,\pm$1.8} & 0.97{\scriptsize$\,\pm$0.031} & 2.94{\scriptsize$\,\pm$0.16} & 0.76{\scriptsize$\,\pm$0.09} & 5.3{\scriptsize$\,\pm$0.16} \\
CALM \citep{huang2026calm} & 61.9{\scriptsize$\,\pm$1.7} & 65.0{\scriptsize$\,\pm$1.8} & 58.1{\scriptsize$\,\pm$1.8} & 0.96{\scriptsize$\,\pm$0.030} & 2.93{\scriptsize$\,\pm$0.16} & 0.64{\scriptsize$\,\pm$0.07} & 5.1{\scriptsize$\,\pm$0.15} \\
CALM, fixed rule & 60.8{\scriptsize$\,\pm$1.7} & 60.8{\scriptsize$\,\pm$1.7} & 56.6{\scriptsize$\,\pm$1.8} & 0.98{\scriptsize$\,\pm$0.025} & 3.00{\scriptsize$\,\pm$0.13} & 0.70{\scriptsize$\,\pm$0.06} & 5.2{\scriptsize$\,\pm$0.13} \\
\midrule
RuleForge, fixed rule & 62.8{\scriptsize$\,\pm$1.7} & 62.8{\scriptsize$\,\pm$1.7} & 58.6{\scriptsize$\,\pm$1.8} & 0.94{\scriptsize$\,\pm$0.023} & 2.70{\scriptsize$\,\pm$0.12} & 0.55{\scriptsize$\,\pm$0.06} & 4.8{\scriptsize$\,\pm$0.14} \\
\rowcolor{rfgreen}\textbf{RuleForge} & \textbf{66.5{\scriptsize$\,\pm$1.8}} & \textbf{71.0{\scriptsize$\,\pm$1.8}} & \textbf{61.9{\scriptsize$\,\pm$2.0}} & \textbf{0.89{\scriptsize$\,\pm$0.028}} & \textbf{2.45{\scriptsize$\,\pm$0.14}} & \textbf{0.38{\scriptsize$\,\pm$0.06}} & \textbf{4.5{\scriptsize$\,\pm$0.15}} \\
\quad gain over CALM, paired & 4.6{\scriptsize$\,\pm$1.5} & 6.0{\scriptsize$\,\pm$1.5} & 3.8{\scriptsize$\,\pm$1.1} & 0.068{\scriptsize$\,\pm$0.021} & 0.48{\scriptsize$\,\pm$0.15} & 0.26{\scriptsize$\,\pm$0.08} & 0.58{\scriptsize$\,\pm$0.17} \\
\quad gain over lexicase, paired & 4.4{\scriptsize$\,\pm$1.3} & 4.3{\scriptsize$\,\pm$1.3} & 3.6{\scriptsize$\,\pm$1.3} & -- & -- & -- & -- \\
\midrule
Clairvoyant bound & -- & 81.3 & -- & -- & -- & -- & -- \\
\bottomrule
\end{tabular}
\end{table}

\paragraph{Protocol.} We compare approaches via the paired difference on the same held-out goals or instances, using a cluster bootstrap with added seed variance to report 95\% confidence intervals \citep{cameron2008bootstrap}. On goals-met metrics, a difference exceeds our 1.5-point practical threshold when the full 95\% confidence interval lies above 1.5 points (Appendix~\ref{app:cost}). If the 95\% confidence interval spans zero, we call approaches equivalent only if two one-sided tests (TOST) pass within $\pm 1.5$ points \citep{lakens2017equivalence}, and otherwise report the comparison as inconclusive (as on classical gaps, which have no fixed threshold). For cluster traces, which span few independent weeks, we pair four-day block intervals with an exact weekly sign test and report a difference as \emph{significant in only some weeks} when the block interval excludes zero yet the weekly sign test fails to reject (Table~\ref{tab:terms}).

By default, held-out inference goals take their thresholds from the window they score on, and rules are given the true request lengths to read. The leak-free protocol takes thresholds from the prior window and gives rules predicted lengths (Table~\ref{tab:main}). One rule per window is used by default unless stated otherwise.

\subsection{Main result}

\begin{table}[!t]
\centering
\setlength{\abovetopsep}{4pt}
\caption{ \textbf{RuleForge finds short, readable priority rules across domains.} Each row shows the rule chosen most frequently by the final selector, written as a single expression with at most one branch. Table~\ref{tab:final_rules} in Appendix~\ref{app:libraries} lists all eight rules (including the second inference rule and the two-expression flow-shop rule), and Table~\ref{tab:app_features} describes the features.}
\label{tab:rules_main}
\footnotesize
\setlength{\tabcolsep}{4pt}
\begin{tabular}{@{}l>{\raggedright\arraybackslash}p{2.3in}>{\raggedright\arraybackslash}p{2.35in}@{}}
\toprule
Problem & Rule picked most often & What it does \\
\midrule
Inference scheduling & \leavevmode{\scriptsize\texttt{where(deficit > 0, 2*deficit - 0.5*tokens, -1.5*tokens) - 0.05*wait}} & Shortest first, tilted toward tenants below an equal share, newer requests slightly ahead \\
Dynamic job shop & \leavevmode{\scriptsize\texttt{-(2*p + wnq + np) - 0.5*max(slack, 0)}} & Short work here and at the next machine first, jobs with spare slack later \\
Online bin packing & \leavevmode{\scriptsize\texttt{where(abs(rem - item - 0.165*cap) < 0.085*cap, -cap, item - rem)}} & Best fit, except bins the item would leave with a modest gap go last \\
Traveling salesman & \leavevmode{\scriptsize\texttt{dt - 0.5*ci + 0.3*dm - 0.4*(1 - left)*dm}} & City farthest from the tour, favoring cities that are cheap to insert and, early in the tour, far from the other unvisited cities \\
GPU cluster scheduling & \leavevmode{\scriptsize\texttt{where(short > 0, short - 0.002*gpus, short - 0.008*gpus) + 0.0005*wait}} & Tenant furthest below its promised GPUs first, small jobs and long waits favored, no evictions \\
\bottomrule
\end{tabular}
\end{table}
\paragraph{Inference scheduling.}
\label{sec:results_library}
RuleForge satisfies more held-out goals than any other method in all three inference protocols: per-window, per-goal, and leak-free (Table~\ref{tab:main}). Using one rule per window, RuleForge beats both CALM and lexicase LLM search by more than our 1.5-point practical threshold.

\paragraph{Budget scaling.} When each method scales its generations up to match each budget we ran, RuleForge outperforms CALM and the lexicase LLM search at all of them (Figure~\ref{fig:headline}a).

\paragraph{Role of the selector.}
The gap between a library's best fixed rule and its library oracle is what the selector must bridge. The same selector bridges more of that gap on RuleForge's library than on CALM's, and selects the correct rule more frequently on goals where only one library rule covers the goal (Figure~\ref{fig:selector_main}). Under the per-window protocol, it selects the most-popular rule on most held-out windows, but switches to the second rule more often as offered load increases (Figure~\ref{fig:inference_rules}). Even without a selector and only one fixed rule, RuleForge beats CALM, but by less than half the per-window gain (Table~\ref{tab:main}).

\paragraph{Graded and feasible goals.}
On the feasible half, RuleForge and CALM are equivalent, so the per-goal gain comes from the graded half, those goals that are not satisfied by any hand-written rule (Figure~\ref{fig:robust}b). The gap grows as the proportion of graded goals increases.

\paragraph{Classical benchmarks.} On every test set, RuleForge achieves lower tardiness on job shop and smaller gaps on flow shop, bin packing, and TSP than all eleven LLM-driven baselines we evaluate on these benchmarks (Table~\ref{tab:main} and Figures~\ref{fig:app_classical_leads} and~\ref{fig:app_classical_sets}). RuleForge also beats the classical pool (the selector over each problem's classical heuristics) on all four problems.

\paragraph{Learned rules.}
\label{sec:results_rules}
The most-picked inference rule is ``shortest first'', serving as many requests as possible with a slight tilt toward tenants below an equal share so they tend to go first (Table~\ref{tab:rules_main}). The most-picked cluster rule resembles dominant resource fairness (DRF) \citep{ghodsi2011drf}, starting the job whose tenant is furthest below its promised GPUs, never evicting a running job, and slightly preferring smaller jobs. Since no model runs during the scheduler's decision time, an operator can trace each decision back to the terms of just one rule.

\paragraph{Robustness checks.}
RuleForge keeps this advantage on disjoint fresh goal sets (Figure~\ref{fig:app_inf_robust}), when training from scratch with an empty library or without the SFT warm start (Figure~\ref{fig:robust}b), and when CALM runs at triple the shared budget or OpenEvolve uses a frontier model (Figure~\ref{fig:robust}a). RuleForge also stays ahead across redrawn goal sets (including fixed operator thresholds), when CALM, EvoTune, EoH-S, and ShinkaEvolve evolve native Python functions each with their own populations (Appendix~\ref{app:libraries}), and when each recipe choice is ablated individually (Figure~\ref{fig:app_sens}).

\subsection{Why the credit works}
\label{sec:results_credit}

Below, we conduct ablations that apply one rule per goal to isolate library quality from the per-window vote of the selector; when instead applying one rule per window, each gain over a tuned credit remains about three-fourths as large (Appendix~\ref{app:rl}).

\begin{figure}[t]
\centering
\includegraphics[width=\linewidth]{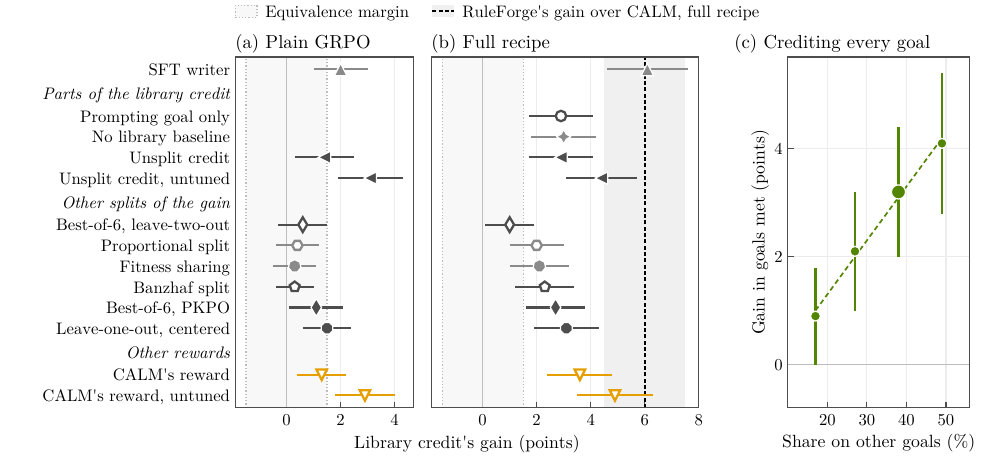}
\caption{ \textbf{In our full recipe, replacing the library credit with CALM's reward or untuned unsplit credit loses most of RuleForge's benefit over CALM.} (a, b) Paired per-goal gains of library credit over other rewards with unadjusted 95\% intervals (untuned arms use library credit's learning rate, and prompting-goal and no-baseline arms use the full recipe only). Light shading marks the $\pm 1.5$-point equivalence margin, and the darker band in (b) marks RuleForge's gain over CALM. (c) Gain from cross-goal credit versus the off-prompt share of group gain across $0.25\times$ to $2\times$ training goals, with points running left to right from a quarter of the training goals to double (large dot: default; dashed line: predicted slope). Figures~\ref{fig:app_variants} and~\ref{fig:app_variants_controls} include further variants and controls.}
\label{fig:why}
\end{figure}

\paragraph{Reward swap.}
\label{sec:results_parts}
Keeping RuleForge's recipe and learning rate fixed, replacing its reward with CALM's reward or untuned unsplit credit cuts most of RuleForge's advantage over CALM (Figure~\ref{fig:why}b). Gradient updates are also essential, since either a zero learning rate or the SFT writer alone matches CALM (Figure~\ref{fig:app_variants}). Training also reduces duplicate proposals (Appendix~\ref{app:rl}), while using library credit only to rank proposals in CALM's loop without training improves by about one point over CALM (Figure~\ref{fig:robust}a).

\paragraph{Tuned competing credits.}
We also tune every competing credit at the full budget (Table~\ref{tab:credits} and Appendix~\ref{app:rl}). Stripping the library baseline (retaining only GCPO's split \citep{chen2026gcpo}), stripping the Shapley split, or limiting credit to the prompting goal each costs about half of the advantage over CALM (Figure~\ref{fig:why}b). Library credit beats PKPO's best-of-6 credit \citep{walder2025pkpo}, the leave-one-out credit, tuned unsplit credit, and CALM's reward; lower gradient noise accounts for most of its advantage over PKPO and leave-one-out, but not over unsplit credit (Figure~\ref{fig:credit_mech}a).

\label{sec:results_writer}
\paragraph{Cross-goal credit, alternative splits, and rule reuse.}
\label{sec:results_reward}
Off-prompt cross-goal credit accounts for a large share of the gain: hybrid ablations and two controls in Appendix~\ref{app:rl} show that restricting credit to the prompting goal (as in TailRL \citep{ramasubramanian2026tailrl}) loses more goals the larger the share of group gain due to other goals (Figures~\ref{fig:app_hybrids}a and~\ref{fig:why}c), whereas on dynamic job shop and flow shop where that share is small the contrast is inconclusive. When competing against tuned alternative splits (fitness sharing \citep{mckay2000fitnesssharing}, Banzhaf, proportional, and max@$k$'s leave-two-out best-of-6 credit), library credit outperforms each in the full recipe, though no single gain reaches the 1.5-point threshold across five seeds (Figure~\ref{fig:why}b); over fifteen seeds on fresh goals it beats all three splits by more than 1.5 points (Figure~\ref{fig:learning_curves}). The Shapley split differs from fitness sharing only when two rules earn unequal graded gains on a single goal. Such groups are infrequent under plain on-policy GRPO (the setting of Proposition~\ref{prop:greedy}), where the splits are equivalent to library credit and no contrast against a tuned credit exceeds 1.5 points (Figure~\ref{fig:why}a and Appendix~\ref{app:rl}), while rule reuse makes unequal graded gains common and widens the gap over fitness sharing (Figures~\ref{fig:app_hybrids}b, c, and~\ref{fig:app_reuse}).

\label{sec:results_selector}

\subsection{Transfer}
\label{sec:results_transfer}

\begin{figure}[!t]
\centering
\includegraphics[width=\linewidth]{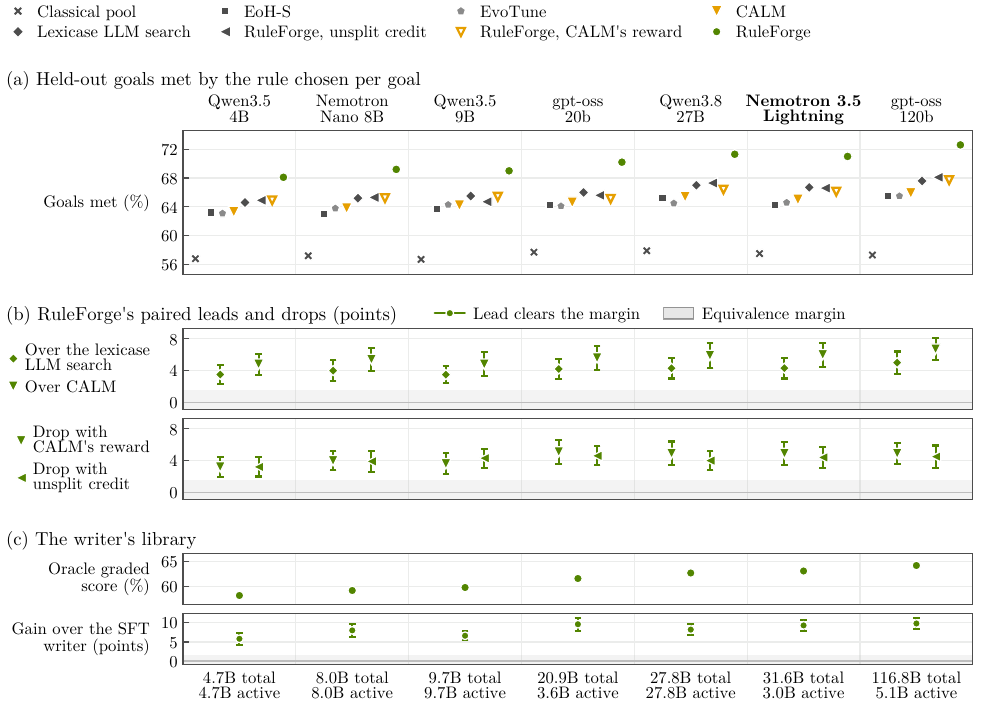}
\caption{ \textbf{On every base model, RuleForge outperforms the best other method, and using CALM's reward or unsplit credit instead of the library credit largely loses its improvement over CALM.} Each column repeats the inference comparison on one base model \citep{qwen2026qwen35,bercovich2025llamanemotron,openai2025gptoss,qwen2026qwen38,nemotron2026lightning35}, and (a) averages five seeds with every tuning grid rerun and each selector an adapter of the same model. (c) evaluates each model's generation-2 library against an SFT writer of the same model. DeepSeek-V4.1-Flash \citep{deepseek2026v41flash} as a writer without fine-tuning achieves a 52.1 oracle graded score. The Nemotron 3.5 Lightning column repeats Table~\ref{tab:main}.}
\label{fig:app_models}
\end{figure}
\paragraph{Base models, shifts and other domains.} One recipe runs on inference scheduling and the four classical problems, with only its learning rates set per base model. With each of seven base models RuleForge outperforms the lexicase LLM search, and again replacing the library credit with CALM's reward nearly brings performance back to CALM (Figure~\ref{fig:app_models} and Appendix~\ref{app:libraries}). Without retraining, the final libraries and selectors retain their edge on other traces, tenant counts, due-date allowances, and instance sizes, with a rule per goal on inference (Appendix~\ref{app:robust}). The credit also improves the pipelines of CALM, EvoTune, and ShinkaEvolve, in unit-test generation, and on the spot-instance problem of ADRS (AI-Driven Research for Systems) \citep{cheng2025adrs}, where RuleForge beats every method (Figures~\ref{fig:app_spaces} and~\ref{fig:app_transplants}, Appendix~\ref{app:general}).

\paragraph{Role of the language model.} The RuleForge writer beats a probabilistic grammar trained on the same credit in the same loop (Figure~\ref{fig:app_spaces}). Its library of just a few dozen rules achieves a higher library oracle than a grammar search's full rule archive or a greedy library from the pooled survivors of eleven baselines and mutation (Figure~\ref{fig:app_paired} and Appendix~\ref{app:libraries}). The language model helps mostly at training time, as without training, every LLM evolutionary search on inference scheduling meets about as many goals as mutation (Table~\ref{tab:main}).

\subsection{Comparisons with production systems}
\label{sec:results_systems}

\paragraph{Setup.} We evaluate cluster scheduling on the public Philly \citep{jeon2019philly} and Alibaba Spot GPU \citep{duan2026gfs} traces, running every rule on a shared placement and backfill engine. For training and our main comparisons, we replay a share of each cluster's machines. We replay the documented policies of eight production schedulers (at defaults) including the Kubernetes schedulers (KAI, Volcano, Koordinator, YuniKorn, Kueue), and batch systems (Slurm, Flux, HTCondor) \citep{kai2025scheduler,volcano2024,koordinator2024,yunikorn2024,kueue2024fairsharing,yoo2003slurm,ahn2014flux,thain2005condor}. Of the replays we checked against released code, only Kueue's matches closely.

\begin{figure}[!t]
\centering
\includegraphics[width=\linewidth]{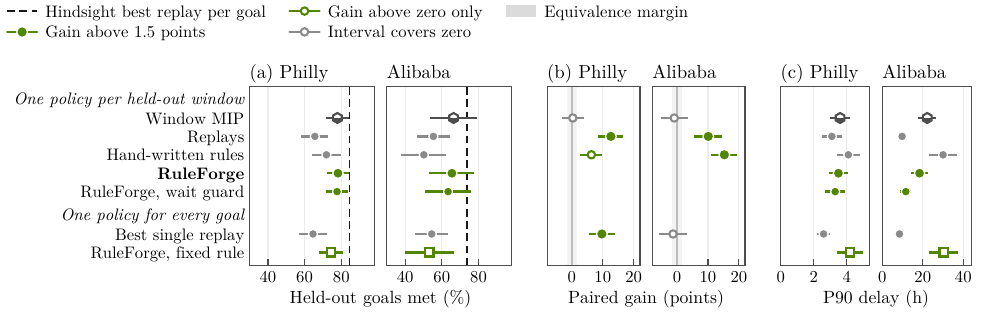}
\caption{ \textbf{Selecting a single RuleForge rule per window outperforms production-scheduler replays on both cluster traces, with an inconclusive comparison against the window MIP.} Three panel pairs, each Philly then Alibaba, with 95\% intervals over four-day blocks. (a) Held-out goals met on contended windows, with dashed lines indicating the hindsight-best replay per goal. (b) RuleForge's paired gain in goals met over the policy in each row: per-window RuleForge over the window MIP, the replays, and the hand-written rules, and the fixed rule over the best single replay (rows for RuleForge, the wait guard, and the fixed rule are empty). Filled marks show gains above 1.5 points, hollow green marks show gains above zero only, hollow gray marks cover zero, and the gray band is the equivalence margin. (c) 90th-percentile wait time. In the top rows, the shared selector picks one rule, replay (among all eight), or MIP weight per window from prior-week bounds; the bottom rows run a single fixed policy for all goals. The other metrics and all pairwise comparisons appear in Figure~\ref{fig:app_cluster_window}.}
\label{fig:cluster_main}
\end{figure}

We also compare to solvers, which plan the whole queue at once, while a rule scores just one job at a time. We run our own model of NVIDIA's allocator, a staged mixed-integer program (MIP) which mimics its Kubernetes scheduling from quotas to preemption, its rolling-horizon extension (window MIP), and a local-search reimplementation of Meta's Rebalancer solver \citep{kumar2024rebalancer} with a fair-share term. We did not validate these solver implementations against the production systems they emulate.

\paragraph{Cluster results.} On both Philly and Alibaba, one RuleForge rule per window beats the selector among eight production-scheduler replays, and wins all calendar weeks (Figure~\ref{fig:cluster_main}). Against our solvers, RuleForge beats the allocator model on Philly, but is inconclusive against the rolling-horizon window MIP on both traces (Figure~\ref{fig:app_cluster_window}b). RuleForge's fixed rule, on the other hand, beats Slurm (the best replay on Philly) but is inconclusive against Kueue (the best replay on Alibaba, where Kueue is slightly ahead with shorter tail waits).

There are four caveats. First, part of RuleForge's advantage on Philly stems from the shared placement engine: even hand-written DRF on that engine already beats replays. Second, when we replay all Philly GPUs, many goals become easy, and only in some weeks do we improve over replays per goal by a significant margin. Third, on Alibaba, RuleForge's tail waits are longer than the replays', likely because it reserves capacity for tenants below their share; adding a wait guard that prioritizes jobs that have waited more than twelve hours brings its tail waits near the replays with only a small drop in goals met, while still keeping RuleForge ahead. Finally, as fixed policies, our fair-share Rebalancer and the single-weight window MIP are ahead of RuleForge's single fixed rule on Alibaba and by a smaller margin on Philly (Appendix~\ref{app:cluster}), likely because they re-plan the queue at every event.

\paragraph{Agentic scheduling.} On the programs of the coding agents from OpenHands \citep{wang2025openhands} on SWE-Gym tasks \citep{pan2024swegym}, RuleForge beats CALM and the classical orderings with one rule per window and with one fixed rule. This improvement stems from tenant shares, since on a single tenant it reduces to the classical pool and is inconclusive against the queue order of Autellix \citep{luo2025autellix} (Appendix~\ref{app:agentic}).

\paragraph{Serving in vLLM.} In a vLLM replay on one H100, the RuleForge rules selected for each goal satisfy more latency and tenant-share goals than CALM rules and the fair scheduler VTC \citep{sheng2024vtc}. Above capacity, a single fixed RuleForge rule outperforms every ordering on per-tenant goals and on service-level objective (SLO) attainment, and well below capacity, it is equivalent to CALM's fixed rule (Appendix~\ref{app:robust}).

\section{Related work}
\label{sec:related}

\paragraph{Language models that write heuristics.} Searches from FunSearch to AlphaEvolve and its open versions do not train the model as they evolve programs \citep{romeraparedes2024funsearch,liu2024eoh,ye2024reevo,zheng2025mctsahd,novikov2025alphaevolve,sharma2025openevolve,lange2025shinka}. EoH-S scores a set of heuristics by the top member per instance, like evaluating a library \citep{liu2025eohs}, while DSevolve further employs a learned selector \citep{zhou2026dsevolve}. Both EvoTune and CALM learn to generate heuristics via RL, but optimize a single heuristic on its own score or increase over one parent \citep{surina2025evotune,huang2026calm}.

\paragraph{Credit for a group of samples.} Pass@$k$ training and PKPO optimize the best of $k$ samples \citep{chen2025passk,walder2025pkpo}, and max@$k$ centers this objective with a leave-two-out baseline \citep{takashiro2026maxpo}. TailRL, MaxRL, GCPO, ShapE-GRPO, and parallel-reasoning Shapley attribution split one prompt's credit across its samples \citep{ramasubramanian2026tailrl,tajwar2026maxrl,chen2026gcpo,ai2026shapegrpo,zhang2026freeriders}. Diversity rewards encourage unlikely, diverse, or rare samples that are correct \citep{he2025unlikely,li2025darling,song2025outcome,hu2024amortizing}, and VPO measures sets directly on their own prompts \citep{bahlousboldi2026vpo}. All of them still assign positive value to samples that merely repeat existing answers to one prompt. In contrast, library credit accumulates the contribution of a rule to a library-wide pool, combining TestDecision's library baseline \citep{wang2026testdecision} with a goal-wise split akin to TailRL's recurrence \citep{ramasubramanian2026tailrl}. Proposition~\ref{prop:greedy} extends TailRL's objective and PKPO's gradient to any fixed game (Appendix~\ref{app:theory}).

\paragraph{Shared credit and portfolios outside language models.} Lexicase selection and fitness sharing help avoid crowding in evolutionary search and genetic programming of job-shop dispatching heuristics \citep{helmuth2015lexicase,mckay2000fitnesssharing,branke2016review}. With binary gains, library credit's split reduces to fitness sharing in a single group. Shapley Q-values compute multi-agent RL credit as marginal contributions \citep{wang2020shapleyq}. Multi-task MAP-Elites scores its archive according to best-member coverage \citep{mouret2020multitask}. Hydra grows a solver portfolio by marginal gain \citep{xu2010hydra}, and \citet{frechette2016shapley} assign portfolio members Shapley values. However, these methods all score fixed solvers, whereas RuleForge uses Shapley marginal gains to train a writer of new heuristics.

\paragraph{Scheduling policies and solvers.} The LLM-server orderings we compare against sort requests by attained service, estimated length, fairness, and SLOs \citep{wu2026fastserve,fu2024ltr,sheng2024vtc,liu2024andes,patke2024qlm}. Autellix sorts agent calls by the call's program \citep{luo2025autellix}. Production queues implement fair-share and prioritization policies \citep{yoo2003slurm,kueue2024fairsharing,kai2025scheduler}. GPU job queues are sorted by attained service, finish-time fairness, or heterogeneity-aware throughput \citep{gu2019tiresias,mahajan2020themis,narayanan2020gavel}, and learned schedulers train neural or interpretable policies \citep{decima2019,qiao2021pollux,hu2023lucid}. In contrast, RuleForge synthesizes readable expressions that satisfy arbitrary operator goals.

\section{Limitations and conclusion}
\label{sec:conclusion}

\paragraph{Simulators, goals, and tail waits.} RuleForge requires gradable goals, an exact verifier, and a seed library to improve upon, and cross-goal credit depends on training goals echoing production trade-offs. Cross-goal credit has little influence on groups where most progress stays in the prompt, and its split only affects goals that multiple sampled rules can fix. We use fixed slots without the batching or KV cache of production engines \citep{yu2022orca,kwon2023vllm} for our inference simulator, synthetic tenants, and hand-written rules or scheduler replays to set thresholds, and a rule can satisfy one goal while making an unconstrained metric worse. Under operator thresholds fixed ahead of time, RuleForge's chosen rules still beat replays on Philly, whereas on Alibaba the gain is significant in only some weeks (Figure~\ref{fig:app_cluster_goals}). In vLLM, RuleForge's fixed rule prioritizes short, recent queries, leaving the longest tenth waiting much longer for their first token than under first-come-first-served order; introducing a starvation bound brings that tail in line with length-aware heuristics (Figure~\ref{fig:app_vllm_steady}), much as the wait guard controls tail waits on cluster traces.

\paragraph{Training and deployment trade-offs.} Operators often configure a scheduler once for weeks, where one fixed rule meets fewer goals than one rule per window (Table~\ref{tab:main}). Training past our three generations to a plateau narrows the gap over unsplit credit and CALM's reward though RuleForge stays ahead (Figure~\ref{fig:learning_curves}), the Shapley split outperforms other splits only when rules are reused (outside Proposition~\ref{prop:greedy}), and RuleForge uses more GPU-hours than CALM while still beating it when held to CALM's GPU-hours (Figure~\ref{fig:robust}a).

\paragraph{Conclusion.} We argued that a model generating heuristics should be rewarded for what it contributes to a library. Using library credit to train a writer, we construct a small library of complementary, easily readable rules and a selector that matches each workload window to the appropriate library rule. On LLM inference scheduling and four classical NP-hard problems, these heuristics beat every LLM-driven baseline at the same simulator budget or GPU time, and outperform replays of eight production schedulers on public GPU cluster traces while deciding in microseconds. The same library credit also worked for unit-test generation and cloud spot-instance policies, and should apply in any setting where a language model proposes short programs judged by an exact verifier across a collection of tasks.

\section*{Acknowledgments}
We thank Drew Bishop for setting up and managing our compute infrastructure. We are grateful to Ken Ding and Anthony Romano for their encouragement and many helpful discussions throughout this work. We also thank Mohammed Elshall and Mohamed Fawzy for their guidance and support, and colleagues across NVIDIA Research, the Nemotron team, and the MARS team for valuable conversations.

\clearpage
\setlength{\bibsep}{1pt plus 0.5pt}\bibliographystyle{abbrvnat}
\bibliography{paper}

\clearpage
\appendix

\renewcommand{\topfraction}{0.9}\renewcommand{\bottomfraction}{0.8}\renewcommand{\textfraction}{0.07}\renewcommand{\floatpagefraction}{0.8}\setcounter{topnumber}{4}\setcounter{bottomnumber}{2}\setcounter{totalnumber}{6}\setlength{\floatsep}{5pt plus 1pt minus 1pt}\setlength{\textfloatsep}{7pt plus 1pt minus 1pt}\setlength{\intextsep}{5pt plus 1pt minus 1pt}\captionsetup{font=footnotesize,skip=3pt}\renewcommand{\arraystretch}{0.86}
\section*{Guide to the appendix}

{\small\noindent\begin{tabular}{@{}l>{\raggedright\arraybackslash}p{0.33\linewidth}l>{\raggedright\arraybackslash}p{0.33\linewidth}@{}}
Appendix~\ref{app:rules} & Inference rules, goals and windows & Appendix~\ref{app:robust} & Other inference settings, serving in vLLM and the selector \\
Appendix~\ref{app:cost} & Statistics, budgets and tuning parity & Appendix~\ref{app:rl} & Writer credits and learning curves \\
Appendix~\ref{app:recipe} & Prompts, settings and simulators & Appendix~\ref{app:general} & The credit beyond scheduling \\
Appendix~\ref{app:theory} & Proofs and their assumptions & Appendix~\ref{app:cluster} & GPU cluster scheduling \\
Appendix~\ref{app:libraries} & Chosen rules, baselines and base models & Appendix~\ref{app:agentic} & Agentic inference scheduling \\
Appendix~\ref{app:benchmarks} & The four classical problems & & \\
\end{tabular}\par}

\noindent Table~\ref{tab:terms} lists the terms the paper names.

\begin{table}[H]
\centering
\caption{ \textbf{Terminology used in this paper.} Each term is defined in plain English where it first appears.}
\label{tab:terms}
\footnotesize
\setlength{\tabcolsep}{5pt}
\begin{tabular}{@{}l>{\raggedright\arraybackslash}p{0.8\linewidth}@{}}
\toprule
Term & Meaning \\
\midrule
Goal & Thresholds on one to three metrics of one instance, met when every threshold holds (Section~\ref{sec:problem}) \\
Graded goal & A goal that no hand-written rule meets but one misses on a single threshold, scored by progress on that metric \\
Library & The set of verified rules that RuleForge grows from the hand-written rules \\
Chosen rule & The library rule that the selector picks to run \\
Library oracle & The share of goals that some library rule meets, which a perfect selector would reach \\
Prompting goal & The missed training goal that the writer's prompt targets (Section~\ref{sec:method}) \\
Library credit & The writer's reward, each rule's Shapley share of its group's gain over the library on every goal \\
Unsplit credit & Each rule's own gain over the library on every goal, with no split, as in TestDecision \\
SFT writer & The writer after supervised fine-tuning on the hand-written rules, before its first GRPO update \\
Verdicts & Paired comparison outcomes: \emph{gain above 1.5 points} (entire 95\% CI above 1.5 points), \emph{gain above zero only}, \emph{interval covers zero} (\emph{equivalent} when TOST passes within the $\pm 1.5$-point equivalence margin, \emph{inconclusive} otherwise), and \emph{significant in only some weeks} (block interval excludes zero while weekly sign test does not reject) (Section~\ref{sec:setup}) \\
\bottomrule
\end{tabular}
\end{table}
\section{Inference rules, goals and windows }
\label{app:rules}

Inference rules are expressions in the grammar
\begin{equation}
\label{eq:grammar}
\begin{aligned}
e \;::=\;& f \mid c \mid d \mid e \circ e \mid \mathrm{min}(e,e) \mid \mathrm{max}(e,e) \mid \mathrm{abs}(e)\\
&\mid \mathrm{pow}(e,e) \mid \mathrm{round}(e) \mid \mathrm{where}(e \lessgtr e,\, e,\, e), \qquad \circ \in \{+,-,\times,\div\},
\end{aligned}
\end{equation}
 where $f$ is some feature of the request or its tenant (Table~\ref{tab:app_features}), $c$ is a constant and $d = 10^{-6}$ keeps divisions finite. Every rule is compiled from this grammar within a whitelist of functions, and thus cannot call other code. The hand-written rules are in Table~\ref{tab:app_menu_inference}.

A window has three slices of requests. Each slice has several times the work its slots can serve. Each held-out trace segment is replayed under four tenant setups, giving four windows (Table~\ref{tab:app_sim_inference}).

Let $A$ be the requests that start before a slice ends at time $T$. Request $i$ from tenant $\kappa_i$ has work $c_i$ and wait $\omega_i$, and tenant $\kappa$ receives a share $\psi_\kappa$ of served work,
\begin{equation}
\label{eq:inference}
c_i = \alpha h_i + \beta o_i, \qquad \omega_i = \min(t_i, T) - a_i, \qquad \psi_\kappa = \frac{\sum_{i \in A,\, \kappa_i = \kappa} c_i}{\sum_{i \in A} c_i},
\end{equation}
 where $h_i$ and $o_i$ are its prompt and response token counts and $a_i$ and $t_i$ its arrival and start times. We fit $\alpha$ and $\beta$ to Nemotron 3.5 Lightning \citep{nemotron2026lightning35} served by vLLM on one H100 (Table~\ref{tab:app_vllm_setup}). The L1 and L2 share errors are the distances of these shares from equal shares (Table~\ref{tab:app_metrics}).

Each held-out goal bounds two or three of the four metrics. Each threshold is sampled uniformly within the hand-written rules' outcomes on the window, padded by 10\% either side. Half the goals are graded (Section~\ref{sec:problem}); the rest form the feasible half. Training goals are drawn similarly or use thresholds at quantiles of the outcomes of the hand-written rules and a dozen rules from the grammar search's rule archive (Table~\ref{tab:app_sim_inference}). Table~\ref{tab:app_goal_sets} reports four goal sets.

\begin{table}[!htbp]
\centering
\setlength{\abovetopsep}{4pt}
\caption{ \textbf{The fresh goal set has no window in common with any other goal set, and the clairvoyant bound has few undecided held-out goals.} Seeds are for NumPy's default generator. The middle table gives CP-SAT runs behind the clairvoyant bound of Table~\ref{tab:main}. The printed bound counts undecided goals as met; its lower value counts them as missed. Training uses windows 0--14 and development uses windows 15--23 (72 goals); Table~\ref{tab:app_sim_inference} gives window start rows, draw order, and seeds.}
\label{tab:app_goal_sets}\label{tab:app_windows_dev}
\footnotesize
\setlength{\tabcolsep}{3.5pt}
\begin{tabular}{@{}llrrrl@{}}
\toprule
Goal set & Traces & Segments & Goals & Seed & Shares windows with \\
\midrule
Training & BurstGPT & 15 & 720 & 11 & none \\
Held out, Table~\ref{tab:main} & BurstGPT & 44 & 2,816 & 7 & the pooled set \\
Pooled, Figure~\ref{fig:learning_curves} & BurstGPT, Azure \citep{stojkovic2025dynamollm}, Mooncake \citep{qin2024mooncake} & 132 & 8,448 & 7 & the held-out set \\
Fresh, Figure~\ref{fig:learning_curves} & BurstGPT, Azure, Mooncake & 132 & 8,448 & 2027 & none \\
\bottomrule
\end{tabular}

\vspace{3pt}
\begin{tabular}{@{}rrrrrrr@{}}
\toprule
\makecell[r]{Time limit\\per goal (s)} & Workers & \makecell[r]{Held-out\\goals} & \makecell[r]{Proven\\feasible} & \makecell[r]{Proven\\infeasible} & Undecided & \makecell[r]{Bound, lower\\and printed (\%)} \\
\midrule
300 & 8 & 2,816 & 2,225 & 527 & 64 & 79.0, 81.3 \\
\bottomrule
\end{tabular}

\end{table}

\begin{figure}[!htbp]
\centering
\includegraphics[width=0.88\linewidth]{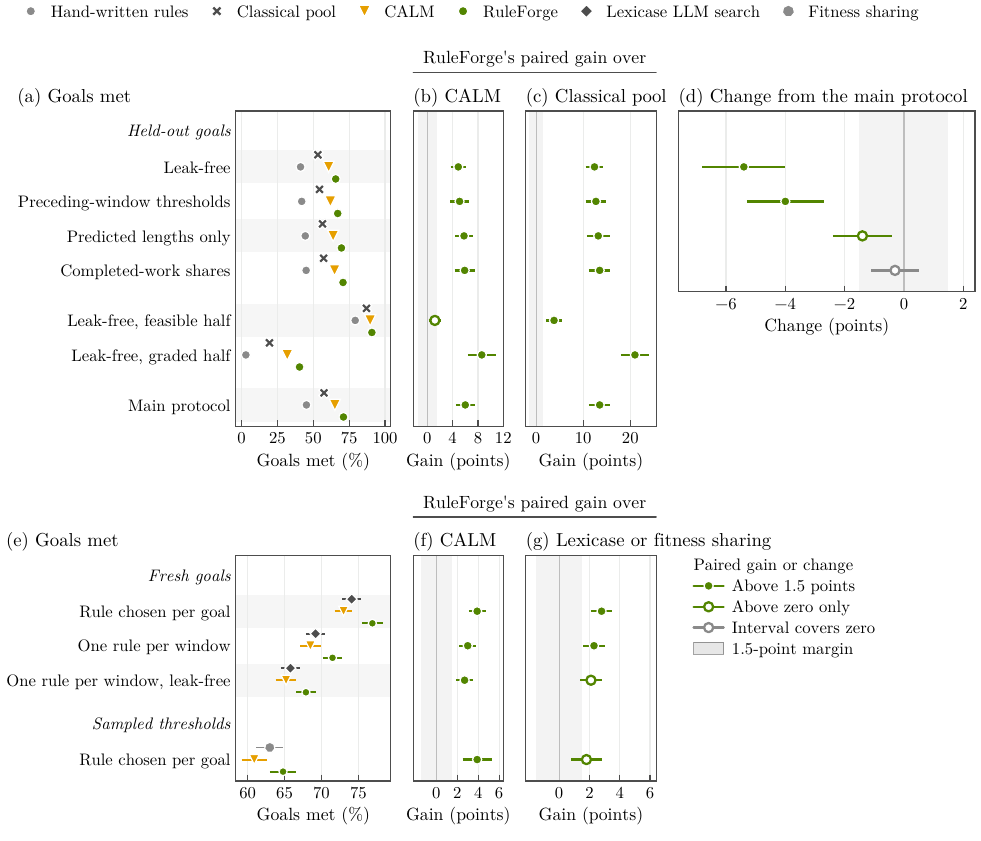}
\caption{ \textbf{Each method attains fewer goals on the leak-free protocol, and RuleForge beats CALM by more than the 1.5-point threshold in each row except the feasible half.} The top plots are the rule chosen per goal, and (d) is RuleForge's. Predicted lengths correlate with the actual ones at a Kendall rank correlation of 0.61. Completed-work shares count only work completed during the slice, and the fresh goal set in Table~\ref{tab:app_goal_sets} fixes operator thresholds ahead of time before any run. Under sampled thresholds 41 percent of the goals are awarded, and RuleForge, CALM and fitness sharing retrain on the new training goals.}
\label{fig:app_inf_robust}
\end{figure}

Thresholds from the scored window and true response lengths provide more information to the methods than is available to a live server. In the leak-free protocol of Section~\ref{sec:setup}, each method meets fewer goals. RuleForge still beats CALM and the classical pool with one rule per goal and one rule per window. On the feasible half, its per-goal gain over CALM stays below the 1.5-point threshold (Table~\ref{tab:main} and Figure~\ref{fig:app_inf_robust}).

On the fresh goal set, which contains no windows of any other set, RuleForge outperforms CALM with one rule per window, exceeding the 1.5-point threshold for both true and predicted lengths (Figure~\ref{fig:app_inf_robust}). The second goal set aims to determine if RuleForge's performance advantage results from the goal construction strategy. This goal set randomly samples thresholds across the entire domain for each metric without referencing hand-written rules. Even though fewer goals are graded under sampled thresholds, RuleForge still outperforms CALM and fitness sharing on them.

Each graded goal has exactly one relaxed metric $k^*$, which the main text calls the remaining metric. That metric is the one metric where the smallest relative miss exists across all hand-written rules which pass all the other thresholds. Let $u$ be that metric's best value among those hand-written rules. Section~\ref{sec:problem} defines the graded score as
\begin{equation}
\label{eq:graded}
s(r, g) =
\begin{cases}
1 & \text{if } v(r,g) = 1,\\
\min\bigl(0.99,\ \max(0,\ (u - \mu_{k^*}(r,x)) / |u|)\bigr) & \text{if } r \text{ misses only } \tau_{k^*},\\
0 & \text{otherwise,}
\end{cases}
\end{equation}
 written for a metric where lower is better, with the sign flipped where higher is better. The cap prevents a near miss from counting as met. Fixing the relaxed threshold per goal means that $s(r, g)$ depends only on how the rule fares, so $F$ is one static set function for all rules. A library's oracle graded score takes the average of the highest rule score on each graded goal.

\begin{table}[!htbp]
\centering
\setlength{\abovetopsep}{4pt}
\caption{ \textbf{Features a rule can read, calculated for one waiting request or ready operation at the time a slot or machine frees.} Inference times are normalized by the running mean work of the requests arrived, so the rule cannot read a later request. Work is the number of response tokens the live server must predict.}
\label{tab:app_features}
\footnotesize
\setlength{\tabcolsep}{4pt}
\begin{tabular}{@{}lp{4.7in}@{}}
\toprule
Feature & Meaning \\
\midrule
\multicolumn{2}{@{}l}{\emph{Inference domain, eight features of a waiting request and its tenant}} \\
\texttt{deficit} & \raggedright\arraybackslash the tenant's target share minus its realized share of served work \\
\texttt{tokens} & \raggedright\arraybackslash the request's work $c_i$ of Equation~\ref{eq:inference}, over the running mean work \\
\texttt{wait} & \raggedright\arraybackslash the time since the request arrived \\
\texttt{target} & \raggedright\arraybackslash the tenant's target share, one over the number of tenants \\
\texttt{tput} & \raggedright\arraybackslash the tenant's realized share of served work so far \\
\texttt{qshare} & \raggedright\arraybackslash the tenant's share of the queued requests \\
\texttt{backlog} & \raggedright\arraybackslash the tenant's share of the queued work \\
\texttt{agemax} & \raggedright\arraybackslash the wait of the tenant's oldest queued request \\
\midrule
\multicolumn{2}{@{}l}{\emph{Job-shop dispatching, sixteen features of a ready operation, its job and the shop}} \\
\texttt{p} & \raggedright\arraybackslash the operation's processing time \\
\texttt{wr} & \raggedright\arraybackslash the job's remaining work, including this operation \\
\texttt{nr} & \raggedright\arraybackslash the job's remaining operations \\
\texttt{done} & \raggedright\arraybackslash the job's completed work \\
\texttt{due} & \raggedright\arraybackslash the job's due date \\
\texttt{slack} & \raggedright\arraybackslash the due date minus the current time minus the remaining work, which can be negative \\
\texttt{wait} & \raggedright\arraybackslash the time the operation has been ready \\
\texttt{now} & \raggedright\arraybackslash the current time \\
\texttt{tq} & \raggedright\arraybackslash the number of operations ready on this machine \\
\texttt{nq} & \raggedright\arraybackslash the number of operations queued at the job's next machine \\
\texttt{wnq} & \raggedright\arraybackslash the work queued at the job's next machine \\
\texttt{np} & \raggedright\arraybackslash the processing time of the job's next operation, zero for the last operation \\
\texttt{tw} & \raggedright\arraybackslash the job's total work \\
\texttt{k} & \raggedright\arraybackslash the due-date tightness factor, each job's due date over its total work (Appendix~\ref{app:benchmarks}) \\
\texttt{n} & \raggedright\arraybackslash the number of jobs \\
\texttt{m} & \raggedright\arraybackslash the number of machines \\
\bottomrule
\end{tabular}
\end{table}
\begin{table}[!htbp]
\centering
\setlength{\abovetopsep}{4pt}
\caption{ \textbf{The metrics a goal constrains}, one to three per goal and two or three per held-out inference goal. A rule satisfies a goal if every constrained metric is on the allowed side of its threshold to within $10^{-9}$, averaging inference metrics over a window's three slices. SLO attainment and goodput enter no goal and differ only by denominator. Grading each rule by its own nearest miss, instead of by the fixed $k^*$ of Equation~\ref{eq:graded}, preserves method order. RuleForge's chosen rule then satisfies 70.6 percent of the held-out inference goals and the best other method's rule satisfies 64.7.}
\label{tab:app_metrics}
\footnotesize
\setlength{\tabcolsep}{4pt}
\begin{tabular}{@{}llp{3.55in}@{}}
\toprule
Metric & Goal form & Definition \\
\midrule
\multicolumn{3}{@{}l}{\emph{Inference domain}} \\
L2 share error & $\le$ threshold & \raggedright\arraybackslash the Euclidean distance between the tenants' realized and target shares of served work, counting the full work of every request that starts by the slice's end, since started requests run to completion \\
L1 share error & $\le$ threshold & \raggedright\arraybackslash the sum over tenants of the absolute gap between realized and target share \\
Wait spread & $\le$ threshold & \raggedright\arraybackslash the population standard deviation, over tenants with a request in the slice, of each tenant's mean wait, where an unserved request waits until the slice ends, divided by the mean work of the slice's requests \\
Served fraction & $\ge$ threshold & \raggedright\arraybackslash the share of the slice's requests that start by the slice's end \\
\midrule
\multicolumn{3}{@{}l}{\emph{Inference in vLLM}} \\
p90 TTFT & $\le$ threshold & \raggedright\arraybackslash the 90th percentile of time to first token over the slice's requests, where a request that does not start by the slice's end counts its wait until then \\
Mean TPOT & $\le$ threshold & \raggedright\arraybackslash the mean time per output token after the first, over requests that finish, including any time spent preempted \\
Share error & $\le$ threshold & \raggedright\arraybackslash the L1 share error above, on the tokens the engine has served by the slice's end \\
SLO attainment & reported & \raggedright\arraybackslash the share of all offered requests that start by the slice's end and meet a 2 s limit on time to first token and a 100 ms limit on time per output token \\
Goodput & reported & \raggedright\arraybackslash the same share among the requests that start \\
\bottomrule
\end{tabular}
\end{table}
\begin{table}[!htbp]
\centering
\setlength{\abovetopsep}{4pt}
\caption{ \textbf{The hand-written inference rules.} Each of them compiles like any other rule, and the waiting request with higher score is admitted first.}
\label{tab:app_menu_inference}
\footnotesize
\setlength{\tabcolsep}{4pt}
\begin{tabular}{@{}llp{3.45in}@{}}
\toprule
Name & Form & Body \\
\midrule
\texttt{fifo} & simple & \raggedright\arraybackslash \texttt{wait} \\
\texttt{fair\_tree} & simple & \raggedright\arraybackslash \texttt{deficit} \\
\texttt{sjf} & simple & \raggedright\arraybackslash \texttt{0 - tokens} \\
\texttt{deficit\_per\_token} & simple & \raggedright\arraybackslash \texttt{deficit / (tokens + d)} \\
\texttt{deficit\_plus\_wait} & simple & \raggedright\arraybackslash \texttt{deficit + 0.1 * wait} \\
\texttt{rich\_gate} & full & \raggedright\arraybackslash \texttt{where(deficit > 0.02, deficit / (tokens + d), 0.1 * wait - 0.5 * tput)} \\
\texttt{rich\_age} & full & \raggedright\arraybackslash \texttt{deficit / (tokens + d) + 0.05 * agemax} \\
\texttt{rich\_over} & full & \raggedright\arraybackslash \texttt{where(tput > target, 0.1 * wait - tput, deficit / (tokens + d))} \\
\texttt{rich\_backlog} & full & \raggedright\arraybackslash \texttt{where(backlog > 0.3, deficit / (tokens + d), deficit + 0.1 * wait)} \\
\texttt{rich\_floor} & full & \raggedright\arraybackslash \texttt{max(deficit, 0) / (tokens + d) + 0.02 * wait} \\
\bottomrule
\end{tabular}
\end{table}
\section{Statistics, budgets and tuning parity}
\label{app:cost}

\begin{figure}[!htbp]
\centering
\includegraphics[width=\linewidth]{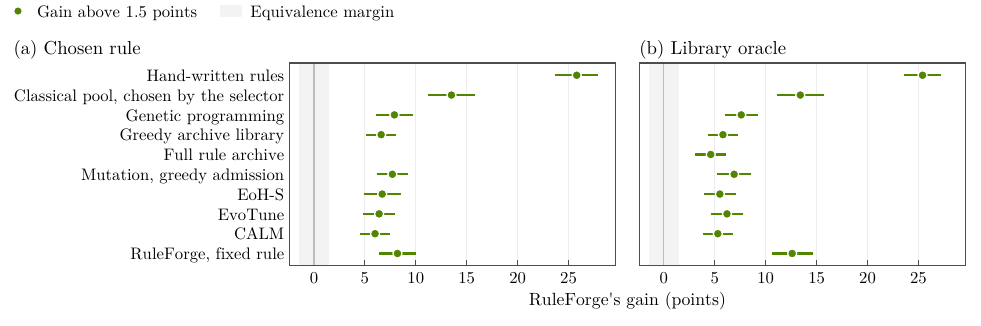}
\caption{ \textbf{On inference scheduling RuleForge outperforms every method and rule archive.} RuleForge minus each row in points of held-out inference goals met, unadjusted 95\% intervals from the paired bootstrap of Appendix~\ref{app:cost}, for (a) the chosen rule and (b) the library oracle. The seven LLM evolutionary searches and DSevolve are behind CALM in Table~\ref{tab:main} and omitted here. The library oracle of the hand-written rules, 50.0, is exact. The full rule archive has no chosen rule.}
\label{fig:app_paired}
\end{figure}

\paragraph{Paired differences.} Each comparison is a paired difference of seed-averaged arms on the same goals. On inference, a wild cluster bootstrap \citep{cameron2008bootstrap} reweights trace segments, and a difference has half-width $t_{0.975,\nu}\,\bigl(\hat\sigma^2_{\mathrm{boot}} + s_A^2/n_A + s_B^2/n_B\bigr)^{1/2}$. Here $\hat\sigma_{\mathrm{boot}}$ is the bootstrap standard error, $s_A$ and $s_B$ are each arm's standard deviation over its $n_A$ and $n_B$ seeds, and $\nu$ is the number of segments minus one. Seed variance thus enters every interval. The bootstrap resamples seed-averaged outcomes that already carry this noise at the goal level, so the intervals count it twice and are conservative. An interaction is tested as a difference of differences. Cluster contrasts resample four-day blocks of windows. Figure~\ref{fig:app_paired} draws the inference differences. Figure~\ref{fig:app_variants} Holm-adjusts $p$-values within three families of contrasts, the nineteen ablations on the chosen rule, the same nineteen on the oracle graded score and the four selector variants.

\begin{figure}[!htbp]
\centering
\includegraphics[width=\linewidth]{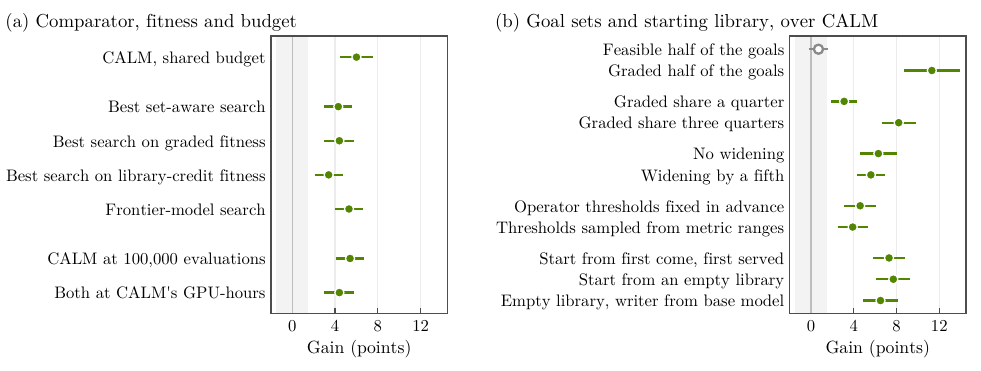}
\caption{ \textbf{With a rule per goal, RuleForge outperforms the alternatives by a clear margin across every setup change except the feasible half, where its performance is equivalent to CALM's.} Each point shows paired gains in held-out inference goals with 95\% intervals; filled marks exceed the 1.5-point threshold and the hollow mark covers zero. Panel (a): the best set-aware search is lexicase LLM search, graded and library-credit fitness re-score each search's rules (Appendix~\ref{app:cost}), and the frontier search runs OpenEvolve with DeepSeek-V4.1-Flash \citep{deepseek2026v41flash} at RuleForge's busy GPU-hours. Panel (b): both models are retrained on each redrawn goal set, with sampled thresholds drawn from each metric's range (Appendix~\ref{app:rules}). Last three rows: both models start from first come, first served or an empty library, and the last row also excludes RuleForge's supervised writer start while keeping the same goals and graded scores.}
\label{fig:robust}
\end{figure}

\paragraph{Equivalence tests.} Two one-sided tests \citep{lakens2017equivalence} at the 1.5-point threshold of Section~\ref{sec:setup} distinguish equivalent contrasts from inconclusive ones. Across 15 reseeds the SFT writer's progress on development goals has an sd of 0.51, 95\% upper bound 0.75, so the threshold is twice the upper bound.

\paragraph{Budgets.} An evaluation is one simulation of one rule on one training window or instance class, and a method's count includes all simulations except held-out ones. A run counts each hand-written rule once on all training instances, each distinct candidate once in the prescreen, and each survivor once on all other training instances. A GRPO sample that revisits an evaluated rule reuses its verdicts. The rule archive contains all valid rules of one grammar search run. The greedy archive library includes rules from the rule archive by their library gain on the training goals, thus its cost equals building the rule archive. The full rule archive selects each goal's rule on the held-out windows, thus it can only serve as an oracle. Testing budgets beyond RuleForge's plan shows that none of the baselines' selected rules improve by a point, even with each method's budget plan refitted (Figure~\ref{fig:headline}a), and a denser graded fitness adds at most two points to any baseline.

\begin{figure}[!htbp]
\centering
\includegraphics[width=\linewidth]{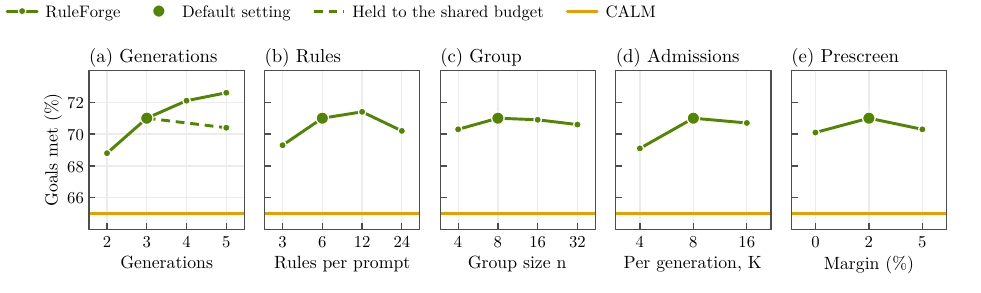}
\caption{ \textbf{Every recipe variation stays within 2.2 points of the default and remains ahead of CALM.} Held-out inference goals met with a rule per goal across five seeds as one recipe choice varies. The larger dot marks the default and the horizontal line marks CALM at 65.0. In (a), four and five generations at their own budgets take 39,100 and 47,400 evaluations, while the dashed curve caps five generations at 30,833. All settings in (b) through (e) use 30,833 evaluations.}
\label{fig:app_sens}
\end{figure}

\paragraph{Tuning parity.} CALM, EvoTune, EoH-S and the lexicase LLM search all add fewer than one goal met when retuned using five-fold cross-validation with as many GPU-hours as RuleForge spent in its development. In our port, CALM's GRPO updates increase its library value on the training goals named in its prompt. But its reward gives credit for a win which repeats a solution already in its library, so that gain rarely transfers to held-out goals. Changing one aspect of RuleForge's recipe at a time changes goals met by less than 2.2 (Figure~\ref{fig:app_sens}).

\begin{table}[!htbp]
\centering
\setlength{\abovetopsep}{4pt}
\caption{ \textbf{Tuning grids, and CALM with and without its GRPO updates.} The first table lists the grids each method uses to tune on development goals. A setting runs two seeds at 1/3 budget, and the setting whose rule meets the most development goals is selected. No tuning run counts towards a budget. Every search grid is rerun per base model, and the credit grids run on the main model alone. Retuning four baselines on the larger grid shown in the last row of the first table adds fewer than one goal met. The second table shows CALM in our inference port, and CALM's own bin packing and traveling salesman protocols, both scored by percent gap at 2,000 queries (CALM's own traveling salesman protocol builds tours city by city, so its gaps are on a different scale from Table~\ref{tab:main}). In our port, the training library value is the graded value $F$ of CALM's library as a percentage of the number of training goals.}
\label{tab:app_tuning}
\label{tab:app_rl_parity}
\footnotesize
\setlength{\tabcolsep}{4pt}
\begin{tabular}{@{}>{\raggedright\arraybackslash}p{1.9in}>{\raggedright\arraybackslash}p{3.4in}@{}}
\toprule
Methods & Grid \\
\midrule
FunSearch, EoH, ReEvo, MCTS-AHD, OpenEvolve, ShinkaEvolve, LEVI, EoH-S, DSevolve & population, island, or set size at $0.5\times$, $1\times$, and $2\times$ published value; temperature 0.7 or 1.0 \\
EvoTune & learning rate $5 \times 10^{-7}$, $5 \times 10^{-6}$ or $3 \times 10^{-5}$, the ends and middle of its published sweep \\
CALM & learning rate $5 \times 10^{-6}$, $10^{-5}$ or $5 \times 10^{-5}$, the last its published value, group size 4 or 8 \\
Genetic programming & population 200 or 500, tournament size 3 or 7 \\
Every writer credit & learning rate $\{1, 2, 3.5, 5, 7\} \times 10^{-6}$, advantages centered or also divided by the group's spread, a KL penalty of weight 0.02 toward the initial adapter or none, 20 settings at the full budget with 3 seeds each, under plain GRPO and in the full recipe \\
Credits at the library credit's rate & learning rate $2 \times 10^{-6}$, $5 \times 10^{-6}$, $10^{-5}$, $2 \times 10^{-5}$ or $5 \times 10^{-5}$, which picks $5 \times 10^{-6}$ for every credit \\
CALM, EvoTune, EoH-S and the lexicase LLM search, retuned & 48 configurations each, 3 seeds at the full budget and 5-fold cross-validation on the training goals, about 4,000 busy GPU-hours per method \\
\bottomrule
\end{tabular}

\vspace{3pt}
\begin{tabular}{@{}llll@{}}
\toprule
CALM in its own protocol & Trained writer & No GRPO & No GRPO minus trained \\
\midrule
Bin packing & 0.74{\scriptsize$\,\pm$0.07} & 0.88{\scriptsize$\,\pm$0.08} & 0.14 [0.05, 0.23] \\
Traveling salesman & 11.8{\scriptsize$\,\pm$0.3} & 12.5{\scriptsize$\,\pm$0.3} & 0.7 [0.3, 1.1] \\
\midrule
\multicolumn{4}{@{}l}{\emph{CALM in our inference port, goals in percent}} \\
Training library value & 70.9 & 68.2 & $-$2.7 [$-$3.7, $-$1.7] \\
Training goals met & 74.1 & 71.8 & $-$2.3 [$-$3.4, $-$1.2] \\
Held-out goals met & 65.0 & 64.9 & $-$0.1 [$-$0.8, 0.6] \\
\bottomrule
\end{tabular}
\end{table}

\section{Prompts, settings and simulators}
\label{app:recipe}

Algorithm~\ref{alg:loop} describes the loop. The writer prompt presents the task grammar (Equation~\ref{eq:grammar}), current library, missed training goal, and closest rule's missed threshold; the selector prompt presents the window summary, goal thresholds, and library expressions (Table~\ref{tab:app_hparams_selector}). All LLM-driven baselines share the same task context and grammar.

\begin{algorithm}[H]
\caption{The RuleForge loop.}
\label{alg:loop}
\small
\begin{algorithmic}[1]
\Require hand-written rules $L_0$, training goals $G$, writer $W$ after supervised fine-tuning
\For{generation $t = 0, 1, 2$}
\State $C \gets$ rules from $W$ and grammar mutation for goals $L_t$ misses that pass the prescreen (Steps 1 and 2)
\State $L_{t+1} \gets L_t$ plus up to $K$ rules of $C$ and of generation $t-1$'s surviving GRPO samples, by largest gain (Step 2)
\State \textbf{if} $t < 2$ \textbf{then} train $W$ with GRPO on the library credit $R_W$ of groups of $n$ rules (Steps 3 and 4)
\State train the selector on $L_{t+1}$ with the reward $R_\sigma$ (Step 5)
\EndFor
\State \Return library $L_3$ and selector
\end{algorithmic}
\end{algorithm}

\paragraph{The writer's supervised start.} No rule in the rule archive (Appendix~\ref{app:cost}) is present in the writer's supervised data (Table~\ref{tab:app_hparams_loop}), so the verifier alone controls what the writer imitates. The archive variant in Figure~\ref{fig:app_variants} instead imitates the closest archive rule on each training goal that no hand-written rule solves.

\paragraph{Model, budget and seeds.} RuleForge's inference runs use Nemotron 3.5 Lightning \citep{nemotron2026lightning35}, stop at the common budget and use five seeds per arm, unless stated otherwise by a figure or table. The library credit test on the prompting goal uses ten seeds on bin packing and TSP.

\paragraph{The selector's reward.} On a goal the library can meet, reward is the position weight $w_{\mathrm{pos}}$ (Table~\ref{tab:app_hparams_selector}) of the first listed rule that meets the goal, or 0 if no listed rule meets it. On a goal the library cannot meet,
\begin{equation}
\label{eq:selector_reward_full}
R_\sigma = w_{\mathrm{pos}}\, \mathbf{1}[\text{pass}] + \lambda \min\Bigl(1,\ \max\Bigl(0,\ \frac{u - u_{\mathrm{list}}}{u - u_{\mathrm{lib}}}\Bigr)\Bigr),
\end{equation}
where $\mathrm{pos}$ is the position of the first listed rule that passes and $\lambda$ weights the second term (Table~\ref{tab:app_hparams_selector}). A listed rule passes when it meets every other threshold and comes within a small tolerance of the library's best value on the relaxed metric. The values $u$, $u_{\mathrm{lib}}$ and $u_{\mathrm{list}}$ are the best values on that metric among the hand-written rules, the library and the list, counting only rules that meet the other thresholds.

\begin{table}[H]
\centering
\setlength{\abovetopsep}{4pt}
\caption{ \textbf{Where each baseline's code comes from, and what we changed beyond the shared adaptation.} The adaptation seeds every method with the hand-written rules and replaces its task description and function signature with the shared task context and the grammar of Equation~\ref{eq:grammar}. It scores the first expression of each answer by its gain in the graded library value of Equation~\ref{eq:value} after the shared prescreen, so a rule that fails the prescreen or beats the library on no training goal scores zero. Operator prompts are kept word for word apart from the signature. EvoTune and CALM run on our TRL stack with each paper's loss, and every baseline uses the best development setting from its tuning grid (Table~\ref{tab:app_tuning}).}
\label{tab:app_baseline_sources}
\footnotesize
\setlength{\tabcolsep}{4pt}
\begin{tabular}{@{}>{\raggedright\arraybackslash}p{1.0in}>{\raggedright\arraybackslash}p{1.15in}>{\raggedright\arraybackslash}p{3.1in}@{}}
\toprule
Method & Code & Change beyond the shared adaptation \\
\midrule
FunSearch & LLM4AD & islands and resets kept, and the prompt shows an island's two best rules in place of two versioned functions \\
EoH & LLM4AD & each individual is a thought and an expression, with its five operators \\
EoH-S & LLM4AD & its set score is replaced by the gain in library value, which also scores a rule against a set \\
ReEvo & authors' code & the reflections read each parent's gain in place of its objective \\
MCTS-AHD & authors' code & the tree's values are gains in library value \\
OpenEvolve & authors' code & default program database, with rule length as its complexity measure \\
ShinkaEvolve & authors' code & a single model, so its bandit over models is off \\
LEVI, DSevolve & our implementation from the paper & none \\
EvoTune & our implementation on TRL & DPO pairs ranked by the gain in library value \\
CALM & our implementation on TRL & its GRPO reward compares a rule's gain with that of its best parent \\
Genetic programming & our implementation & the grammar of Equation~\ref{eq:grammar}, with subtree crossover and mutation \\
Multi-task MAP-Elites & our implementation from the paper \citep{mouret2020multitask} & the SFT writer proposes, and the archive keeps each training goal's best rule, so its score is the library value. It runs for RuleForge's busy GPU-hours \\
Lexicase LLM search & our implementation & the SFT writer's closest-miss proposals evolve under lexicase parent selection over training goals \citep{helmuth2015lexicase}, for RuleForge's busy GPU-hours \\
\bottomrule
\end{tabular}
\end{table}

\begin{table}[!htbp]
\centering
\setlength{\abovetopsep}{3pt}
\caption{\textbf{RuleForge loop, writer GRPO, selector, and inference-simulator settings.} Consolidates every hyperparameter for generation $t$, run seed $s$, and deterministic BurstGPT replay; model compute and hardware live in Table~\ref{tab:app_hparams_env}.}
\label{tab:app_hparams_loop}\label{tab:app_hparams_writer}\label{tab:app_hparams_selector}\label{tab:app_sim_inference}
\scriptsize
\setlength{\tabcolsep}{3.5pt}
\begin{tabular}{@{}p{1.0in}p{4.45in}@{}}
\toprule
Component & Settings \\
\midrule
\multicolumn{2}{@{}l}{\emph{Generation loop \& verification (3 generations from 10 hand-written rules)}} \\
Warm-up \& EI & \raggedright\arraybackslash 2 epochs SFT (completion-only loss) on hand-written rule/goal pairs (seed $s$); repeated on newly admitted writer rules after generations 0 and 1 before GRPO. \\
Proposals & \raggedright\arraybackslash 6 bodies per missed graded training goal ($T=1.0$, top-$p=0.95$, $\le 160$ tokens, seed $s+t$) plus 1 random grammar mutation per parsed rule (0.5 literal edit, 0.3 feature swap, 0.2 append). \\
Prescreen \& admit & \raggedright\arraybackslash Survives if meeting a missed goal or improving the library's relaxed metric by $>2\%$; greedy admission (Eq.~\ref{eq:admission}) up to $K=8$/gen, deduplicating outcomes to 6 decimals. \\
\midrule
\multicolumn{2}{@{}l}{\emph{Writer GRPO (after admission in generations 0 and 1)}} \\
Updates \& groups & \raggedright\arraybackslash 100 steps (seed $s+100+t$), groups of $n=8$ (4 groups/step, 6,400 slots/run), skipping equal-reward groups without refill; Dr.\ GRPO mean centering (no std div., no KL). \\
Sampling \& reuse & \raggedright\arraybackslash $T=1.0$, $\le 160$ tokens, fresh rank-32 LoRA; up to 2 reused verified rules/group (1.6 avg., cached verdicts); GAPO clip $[0.2, 0.28\text{--}0.48]$ with GSPO sequence ratio. \\
Reward \& LR & \raggedright\arraybackslash Library credit (Eq.~\ref{eq:writer_reward}); copies split shares equally. LR $10^{-5}$ ($\le 9$B models) or $5\times 10^{-6}$ (Nemotron 3.5 Lightning, gpt-oss-20b/120b, Qwen3.8-27B). \\
Diagnostics & \raggedright\arraybackslash SFT writer skips GRPO; gradient noise measured over 512 gen-1 groups (32/step); $J_m$ estimated from all $m$-subsets of 48 samples/prompt across 64 held-out prompts. \\
\midrule
\multicolumn{2}{@{}l}{\emph{Selector SFT \& GRPO}} \\
Inputs \& targets & \raggedright\arraybackslash Window summary (tenants, slots, $\rho$, stickiness, p50/p90 tokens, arrival CV, count, skew), goal thresholds, and library expressions $\to$ JSON first pick + top-3 shortlist. \\
Training \& eval & \raggedright\arraybackslash 6 epochs SFT (LR $10^{-4}$, batch 16, len 3,072) + 400 steps Dr.\ GRPO ($n=8$, batch 32, clip $[0.2, 0.28]$, $w=(1,\tfrac12,\tfrac14)$, $\lambda=1.0$, 2\% slack; LR $10^{-5}$, $5\times 10^{-6}$ on 27B/120B). Greedy eval ($\le 300$ tok); per-window picks modal first rule. \\
\midrule
\multicolumn{2}{@{}l}{\emph{Inference simulator (BurstGPT deterministic replay)}} \\
Slices \& windows & \raggedright\arraybackslash 1,000 rows/slice, 3 slices/window; train/dev windows $0\text{--}23$ start at $2{,}000+4{,}500i$ (seeds $100i+k$); 44 held-out segments after row 120,000 $\times 4$ configs $= 176$ windows (2,816 goals, half graded; 720 train goals). \\
Tenants \& service & \raggedright\arraybackslash drawn uniformly in order $(T,\rho,\text{slots},\text{stickiness})$ from $\{8,12,16\}\times\{3,4,5,6\}\times\{4,6,8\}\times\{0.7,0.85\}$ (seed 11 train/dev, 2026 held-out); arrival skew $1.5\times$; work $c_i = 0.05 h_i + 0.17 o_i$ scaled to $\rho$; non-preemptive slot service without batching/KV cache. \\
\bottomrule
\end{tabular}
\end{table}

\paragraph{Seeds.} With a run seed and the verifier's outputs, the supervised start, admission and the selector are deterministic, so runs with one seed only differ through non-deterministic GPU kernels. A deterministic replay (e.g., a production scheduler) runs once.

\begin{table}[H]
\centering

\setlength{\abovetopsep}{4pt}
\caption{\textbf{Models, training setup, compute and decision time.} Each model's learning rates are in Tables~\ref{tab:app_hparams_writer} and~\ref{tab:app_hparams_selector}.}
\label{tab:app_hparams_env}
\scriptsize
\setlength{\tabcolsep}{4pt}
\begin{tabular}{@{}p{1.05in}p{4.3in}@{}}
\toprule
Item & Setting \\
\midrule
Models & \raggedright\arraybackslash Nemotron 3.5 Lightning, Qwen3.5-4B, Nemotron Nano 8B from the checkpoint Llama-3.1-Nemotron-Nano-8B-v1, Qwen3.5-9B, gpt-oss-20b, Qwen3.8-27B and gpt-oss-120b in bf16, and DeepSeek-V4.1-Flash without fine-tuning in the precision of its public weights. Each at a pinned revision of its public model card, with that revision's tokenizer and chat template \\
Thinking & \raggedright\arraybackslash Disabled through the chat template, for DeepSeek-V4.1-Flash through the chat mode of its encoding script. The gpt-oss models run at low reasoning effort, with the analysis channel capped at 512 tokens and the writer's 160 new tokens counting the final answer \\
Optimizer & \raggedright\arraybackslash AdamW, $\beta = (0.9, 0.999)$, $\epsilon = 10^{-8}$, no weight decay, gradient-norm clipping at 1.0, bf16, gradient checkpointing, for every supervised and GRPO stage of the writer and the selector \\
Adapters & \raggedright\arraybackslash LoRA rank 32, alpha 64, dropout 0.05, on the attention, MLP or expert, and Mamba-2 input and output projections \\
Schedules & \raggedright\arraybackslash Writer's supervised start and expert iteration, learning rate $10^{-4}$ with a linear schedule, batch 1 with 16 accumulation steps, maximum length 3,072. Writer's GRPO, cosine with 10 warm-up steps \\
Software & \raggedright\arraybackslash TRL 1.7.1, PEFT 0.19.1, the Mamba-2 and linear-attention kernels of the hybrid models, vLLM for sampling at the version each model's card names, vLLM 0.11.0 for the replays of Table~\ref{tab:app_vllm_setup} \\
Hardware & \raggedright\arraybackslash H100 GPUs with 80 GB, one per run for models up to 10 billion parameters, eight per run for larger ones, sixteen for DeepSeek-V4.1-Flash \\
Seeds & \raggedright\arraybackslash Five per run, $s \in \{0, \dots, 4\}$, for every method, variant and model. Ten, $s \in \{0, \dots, 9\}$, for the full recipe and the prompting-goal credit on bin packing and the traveling salesman problem, and 15 per arm on the pooled and fresh goal sets of Figure~\ref{fig:learning_curves}. The seed $s$ also drives the loop's own sampling and mutation, the supervised stages and the selector's GRPO. Simulator seeds belong to windows (Table~\ref{tab:app_sim_inference}), so every rule meets the same slices \\
Compute & \raggedright\arraybackslash 132 thousand busy GPU-hours and 320 thousand allocated ones, tuning included. In thousands of busy hours, RuleForge's runs used 9.6, its ablations and controls 29.1, the baselines 14.2, code, test and spot-instance generation 6.1, clusters, agents and vLLM 2.9, tuning and development 69.8. \\
CPU time & \raggedright\arraybackslash The inference rule archive took 1,060 s to build on a laptop. A cluster evaluation replays its window in a median of 3.4 s on Philly and 6.8 s on Alibaba on one CPU core, so the 20,000 evaluations of one search run take about 19 and 38 core-hours \\
Decision time & \raggedright\arraybackslash A chosen inference rule scores a queue of 12 to 310 requests in a median of 40 microseconds, as one Python 3.11 with NumPy 2.1 call on one AMD EPYC 9654 core. The selector runs once per held-out window in vLLM on one H100, with a median of 410 ms and a 99th percentile of 620 ms from its prompt of about 1,700 tokens to the parsed first rule \\
\bottomrule
\end{tabular}
\end{table}

\paragraph{The writer's training.} Each GRPO \citep{liu2025drgrpo} group has rules about one missed goal, while reused rules fill some of its slots (Table~\ref{tab:app_hparams_writer}). Its loss is Dr. GRPO with DAPO's dynamic sampling \citep{yu2025dapo}, GAPO's clipping \citep{jia2026gapo} and GSPO's length-normalized sequence ratio \citep{zheng2025gspo} that prefers short rules. Before fresh rules are sampled, a group saves its reuse slots, ensuring they remain independent as needed by assumption (i) in Proposition~\ref{prop:greedy}. We retain DAPO's skipping of groups whose credits are all equal, but not DAPO's refill of such groups with new prompts, so that skipping reduces the batch size without overvaluing some prompts.

\section{Proofs for Section~\ref{sec:method}}
\label{app:theory}

\paragraph{The greedy bound.} For one goal $g$, adding a rule $r$ raises $s(L,g) = \max_{r' \in L} s(r',g)$ by $[s(r,g) - s(L,g)]_+$, a gain that is never negative and never increases as $L$ grows. So $L \mapsto s(L,g)$ is monotone and submodular, and so is its sum $F$ over goals. For fixed $L$ and the survivors $V$ that admission chooses from, $h(C) = F(L \cup C) - F(L)$ is monotone submodular with $h(\emptyset) = 0$. Admission adds the survivor of largest marginal gain at each step (Equation~\ref{eq:admission}), so the greedy bound \citep{nemhauser1978submodular} gives $h(A) \ge (1 - 1/e) \max_{C} h(C)$ over sets $C \subseteq V$ no larger than the greedy set $A$. Admission stops early only when no survivor adds value, and by submodularity no set of survivors then gains more than $A$. Duplicates of library rules have zero gain, so dropping them loses nothing. On the recipe's survivor pools, about 790, 440 and 260 rules in generations 0, 1 and 2, greedy admission reaches over 98 percent of the exact gain that CP-SAT \citep{ortools_cpsat} finds. Exact admission changes held-out goals met per goal by 0.3 [$-$0.5, 1.1] points.

\paragraph{The library game and efficiency.} The players of a group $\mathcal{N}$ are its $n$ samples, so two samples of one expression are two players with equal gains. A game sees a coalition only through the multiset of rules it holds. Let $U$ be the survivors of $\mathcal{N}$ and $\gamma(S) = F(L \cup (S \cap U)) - F(L)$ the gain from admitting the survivors in $S \subseteq \mathcal{N}$. Since $s(L \cup C, g') = \max(s(L,g'), \max_{r \in C} s(r,g'))$, this gain is $\gamma(S) = \sum_{g' \in G} \max_{r_i \in S} \Delta_i(g')$ with $\max \emptyset = 0$. It is a sum of one game per goal, and the Shapley value of a sum of games is the sum of their Shapley values \citep{shapley1953value}. On a goal $g'$ the game's value is $\int_0^1 \mathbf{1}[\max_{r_i \in S}\Delta_i(g') \ge t]\,dt$. For each $t$, let $T_t$ hold the $N(t)$ rules whose gain on $g'$ is at least $t$. By symmetry and efficiency the game $\mathbf{1}[S \cap T_t \neq \emptyset]$ gives each rule of $T_t$ the value $1/N(t)$, and every other rule gets 0 as a null player. With the gains on $g'$ sorted by rank as in Equation~\ref{eq:writer_reward}, $N(t) = n - j + 1$ for $\Delta_{(j-1)}(g') < t \le \Delta_{(j)}(g')$, and linearity gives $\phi_i(g') = \int_0^{\Delta_i(g')} dt/N(t)$. This is Equation~\ref{eq:writer_reward} and the form of TailRL's recurrence \citep{ramasubramanian2026tailrl}. The credits sum to $\gamma(\mathcal{N})$, rules with equal gains get equal credit, and a goal the library already meets adds nothing to any credit.

\paragraph{Fitness sharing and what centering keeps.} With gains of 0 or 1 the split on one goal $g'$ gives each of the $N$ rules that meet the goal $1/N$, which is implicit fitness sharing within one group \citep{mckay2000fitnesssharing}. On graded gains the two differ. Fitness sharing divides each rule's gain by the number of rules gaining on the goal, while the split shares each level of gain among the rules that reach it. Centering subtracts the group mean, $\gamma(\mathcal{N})/n$ by efficiency, from every credit, so by linearity the centered credits are the Shapley values of $\gamma(S) - |S|\,\gamma(\mathcal{N})/n$. The shift keeps every difference between credits. It moves a rule that adds nothing from zero to $-\gamma(\mathcal{N})/n$ under the library credit and to $-\sum_i \gamma(\{r_i\})/n$ under unsplit credit, which gives each rule its own gain $\gamma(\{r_i\})$.

\paragraph{Semivalue credits.} A \emph{semivalue} credit weights a rule's marginal gains over subsets of size $k$ of its group's other rules by $q_k \ge 0$, with $\sum_k q_k = 1$,
\begin{equation}
\label{eq:semivalue}
R_q(r_i) = \sum_{k=0}^{n-1} q_k \binom{n-1}{k}^{-1} \sum_{S \subseteq \{r_j\}_{j \ne i},\ |S| = k} \bigl[\gamma(S \cup \{r_i\}) - \gamma(S)\bigr],
\end{equation}
and the Shapley value, $q_k = 1/n$, gives $R_q = R_W$. Let $J_m(\theta) = \mathbb{E}\, \gamma(\{r_1, \dots, r_m\})$ for $m$ rules sampled independently from the writer $\pi_\theta(\cdot \mid g)$.

\paragraph{Assumptions.} Proposition~\ref{prop:greedy} makes three assumptions. (i) The $n$ rules of a group are drawn independently from $\pi_\theta(\cdot \mid g)$. (ii) The game $\gamma$ is a function of the multiset of rules in a coalition with $\gamma(\emptyset) = 0$, fixed before the group is sampled and free of $\theta$, as the library game is while $L$ is fixed. (iii) Each credit enters the plain score-function gradient as the advantage of its rule, with no importance ratio, clipping or length normalization.
\begin{proposition}
\label{prop:greedy}
Under (i) to (iii), if each rule of a group receives a semivalue credit $R_q$ as its advantage, the expected policy-gradient update is
\begin{equation}
\label{eq:harmonic}
\mathbb{E}\Bigl[\sum_{i=1}^{n} R_q(r_i)\, \nabla_\theta \log \pi_\theta(r_i \mid g)\Bigr] = \nabla_\theta \sum_{m=1}^{n} \frac{n\, q_{m-1}}{m}\, J_m(\theta),
\end{equation}
and centering the credits by their group mean adds $(q_m - q_{m-1})\, \nabla_\theta J_m(\theta)$ to the term of each $m$, with $q_n = 0$.
\end{proposition}
So $R_W$ ascends $\sum_m J_m/m$, or $\sum_{m<n} J_m/m$ once centered (Equation~\ref{eq:objective}). On a single goal this is TailRL's result \citep{ramasubramanian2026tailrl}.

\paragraph{Proof of Proposition~\ref{prop:greedy}.} Let the $n$ rules of a group be sampled independently from $\pi_\theta(\cdot \mid g)$, give each the credit of Equation~\ref{eq:semivalue}, and let $Q_k$ be a set of $k$ further independent samples. Given $r_i$, every coalition of $k$ other rules is distributed as $Q_k$, so $\mathbb{E}[R_q(r_i) \mid r_i] = \sum_k q_k\, c_k(r_i)$, where $c_k(r) = \mathbb{E}[\gamma(Q_k \cup \{r\}) - \gamma(Q_k)]$ is the expected marginal gain of $r$ against $k$ other rules. For $J_m(\theta) = \mathbb{E}[\gamma(Q_m)]$, the score-function identity and exchangeability give $\nabla_\theta J_m = m\, \mathbb{E}[\gamma(Q_m) \nabla_\theta \log \pi_\theta(r_1 \mid g)]$ for one sample $r_1$. Write $\gamma(Q_m) = \gamma(Q_m \setminus \{r_1\}) + [\gamma(Q_m) - \gamma(Q_m \setminus \{r_1\})]$. The first term does not depend on $r_1$ and has zero expected product with the score, so $\nabla_\theta J_m = m\, \mathbb{E}[c_{m-1}(r_1) \nabla_\theta \log \pi_\theta(r_1 \mid g)]$. Hence
\begin{align*}
\mathbb{E}\Bigl[\sum_{i=1}^{n} R_q(r_i) \nabla_\theta \log \pi_\theta(r_i \mid g)\Bigr] &= n\, \mathbb{E}\bigl[\mathbb{E}[R_q(r_1) \mid r_1] \nabla_\theta \log \pi_\theta(r_1 \mid g)\bigr]\\
&= \sum_{k=0}^{n-1} n\, q_k\, \frac{\nabla_\theta J_{k+1}}{k+1} = \sum_{m=1}^{n} \frac{n\, q_{m-1}}{m} \nabla_\theta J_m,
\end{align*}
which for the Shapley value is $\nabla_\theta \sum_m J_m/m$. Subtracting the group mean $\bar R_q$ from every credit subtracts $\mathbb{E}[\bar R_q \sum_i \nabla_\theta \log \pi_\theta(r_i \mid g)] = \nabla_\theta \mathbb{E}[\bar R_q]$. The average of $c_k$ over $r$ is $J_{k+1} - J_k$ with $J_0 = 0$, so $\mathbb{E}[\bar R_q] = \sum_{m=1}^{n} (q_{m-1} - q_m) J_m$ with $q_n = 0$, and centering adds $(q_m - q_{m-1}) \nabla_\theta J_m$ to each term. For the Shapley value $\bar R_q = \gamma(\mathcal{N})/n$ by efficiency, which removes the term $m = n$. For a binary gain on one goal the centered library credit is the practical estimator of MaxRL \citep{tajwar2026maxrl}.

\paragraph{Special cases and uniqueness.} Unsplit credit $\gamma(\{r_i\})$ has $q_0 = 1$ and gives $n \nabla_\theta J_1$, or $(n-1) \nabla_\theta J_1$ once centered. Averaging over more groups does not bring this estimate closer to the Shapley update, so the split changes the objective itself. The two objectives part only where several rules of a group can add value on a common goal. Elsewhere $J_m = m J_1$. Leave-one-out credit $\gamma(\mathcal{N}) - \gamma(\mathcal{N} \setminus \{r_i\})$ has $q_{n-1} = 1$ and gives $\nabla_\theta J_n$, or $\nabla_\theta J_{n-1}$ once centered. PKPO's best-of-$b$ credit with its leave-one-out-minus-one baseline is $b/n$ times the semivalue credit with $q_{b-1} = 1$ \citep{walder2025pkpo}, so it ascends a single $J_b$. Its other baselines leave the expected update unchanged. Weighted by $1/b$, PKPO's credits for $b = 1, \dots, n$ sum to the uncentered library credit, which ascends TailRL's objective $\sum_{m \le n} J_m/m$. The Shapley value is the only semivalue that is efficient for every $\gamma$ \citep{dubey1981value}. The library games in which $j$ rules share one gain on one goal already force $q_k = 1/n$. Centering gives up efficiency, so the centered credit is justified by the objective it ascends.

\paragraph{The weights of a binary gain.} For a binary gain with success probability $p$ on a goal, $J_m = 1 - (1-p)^m$. The centered update of $R_W$ then weights $\nabla_\theta p$ by $(1 - (1-p)^{n-1})/p$, that of unsplit credit by $n - 1$ and that of a single $J_k$ by $k(1-p)^{k-1}$. A graded gain has these weights at each level of gain. Without centering the Shapley and unsplit weights are $(1 - (1-p)^n)/p$ and $n$. Because $\gamma$ sums a gain over training goals, both centered objectives separate by goal. With $p_{g',t}(\theta)$ the probability that one sampled rule gains at least $t$ on the training goal $g'$,
\begin{equation}
\label{eq:separable}
\sum_{m=1}^{n-1} \frac{J_m}{m} = \sum_{g' \in G} \int_0^1 \Phi_n\bigl(p_{g',t}\bigr)\, dt, \qquad \Phi_n(p) = \sum_{m=1}^{n-1} \frac{1 - (1-p)^m}{m},
\end{equation}
and centered unsplit credit ascends the same sum with $\Phi_n(p) = (n-1)\,p$. The derivative $\Phi_n'(p)$ is the weight above, which is also MaxRL's \citep{tajwar2026maxrl}.

\paragraph{Relation to TailRL, PKPO and MaxRL.} By linearity, Proposition~\ref{prop:greedy} generalizes TailRL's split of one prompt's reward \citep{ramasubramanian2026tailrl} and PKPO's unbiased best-of-$b$ gradient \citep{walder2025pkpo} to every semivalue and any fixed game, including the Banzhaf weights. On each goal and each level of gain, the centered library credit has MaxRL's weighting \citep{tajwar2026maxrl}, up to $n - 1$ times smaller on goals the writer already solves than unsplit credit (Equation~\ref{eq:separable}). Table~\ref{tab:credits} displays every credit's weights, its credit for a repeat, its credit on the introduction's binary fix and the graded fix in Figure~\ref{fig:credit}, and the objective it ascends.

\begin{table}[h]
\centering
\caption{ \textbf{Every credit versus the library gives a repeat no credit, but only the library credit evenly divides each tier of a graded gain among the rules reaching it.} Semivalues weight groups of $k$ other rules from a set of $n = 8$ via $q_k$. The rightmost column is the objective ascended after centering (Proposition~\ref{prop:greedy}). PKPO's row keeps its own baseline rather than the group mean. In the binary fix of the introduction, three rules just reach a goal and are credited as a fraction of a solo rule's credit. The graded fix is the set of Figure~\ref{fig:credit}.}
\label{tab:credits}
\small
\setlength{\tabcolsep}{3pt}
\begin{tabular}{@{}lccccc@{}}
\toprule
 & Weight on & Credit for & Binary fix, & Graded fix, & Objective \\
Credit & coalitions & a repeat & each rule & rules 1 and 2 & ascended \\
\midrule
Own score & -- & library's level & $1$ & $0.5,\ 0.9$ & -- \\
CALM's reward & -- & gain over its parent & $1$ & -- & -- \\
Unsplit, TestDecision \citep{wang2026testdecision} & $q_0 = 1$ & $0$ & $1$ & $0.2,\ 0.6$ & $J_1$ \\
Best-of-$b$, PKPO \citep{walder2025pkpo} & $q_{b-1} = 1$ & $0$ & $(8-b)(7-b)/42$ & $(8-b)/35,\ (22-b)/35$ & $J_b$ \\
Leave-one-out & $q_7 = 1$ & $0$ & $0$ & $0,\ 0.4$ & $J_7$ \\
Fitness sharing \citep{mckay2000fitnesssharing} & -- & $0$ & $1/3$ & $0.1,\ 0.3$ & -- \\
Library credit (ours) & $q_k = 1/8$ & $0$ & $1/3$ & $0.1,\ 0.5$ & $\textstyle\sum_{m<8} J_m/m$ \\
\bottomrule
\end{tabular}
\end{table}

\paragraph{Fitness sharing on graded gains.} Fitness sharing credits rule $r_i$ on goal $g'$ with $\Delta_i(g')/N_{g'}$, its own gain divided by the number $N_{g'}$ of the group's rules that gain on $g'$. Under the assumptions of Proposition~\ref{prop:greedy}, each other rule gains on $g'$ with probability $p_{g',0^+}$, the probability of a strictly positive gain, independently of $r_i$. With $\Psi_n(p) = (1 - (1-p)^n)/p$ the expected update on $g'$ is then $\Psi_n(p_{g',0^+}) \int_0^1 \nabla_\theta p_{g',t}\, dt$. On the same goal, the uncentered library credit has expected update $\int_0^1 \Psi_n(p_{g',t})\, \nabla_\theta p_{g',t}\, dt$, which weights each level of gain by how rarely the writer reaches it. Fitness sharing is not a semivalue, so its update is in general not the gradient of any fixed objective. Because $p_{g',t} \le p_{g',0^+}$ and $\Psi_n$ falls in $p$, fitness sharing underweights every level above the lowest. A rule that alone reaches the top level thus gets only a share of its own gain, while the split credits it with the whole increment that no other rule reaches. The two coincide when every rule that gains on $g'$ gains the same amount, as with binary gains. Proposition~\ref{prop:greedy} holds for every semivalue and so does not single out the Shapley split. We choose it because the Banzhaf and proportional splits and fitness sharing all trail it in the full recipe (Figures~\ref{fig:why}b and~\ref{fig:learning_curves}).

\paragraph{Scope.} Proposition~\ref{prop:greedy} holds for the plain policy gradient on fresh on-policy samples. The recipe departs from it in four ways, through the length-normalized ratio, dynamic sampling, reuse and clipping. GSPO's length-normalized ratio scales each score by $1/|r_i|$, so the proposition is exact only for rules of equal length. Dynamic sampling drops zero advantages and so rescales the expected update. Under reuse, the fresh rules' expected update keeps the form of the result. Let a group hold $f$ fresh rules and a set $R$ of $n - f$ reused ones, drawn before the fresh rules and so free of $\theta$, and let $J^T_m(\theta) = \mathbb{E}[\gamma(Q_m \cup T) - \gamma(T)]$ for $T \subseteq R$. Each game $\gamma(\cdot \cup T) - \gamma(T)$ satisfies (ii), so the proof of Proposition~\ref{prop:greedy} applied to each $T$ gives the fresh rules' expected update as
\begin{equation*}
\nabla_\theta \sum_{T \subseteq R} \sum_{m=1}^{f} c_{|T|,m}\, J^T_m(\theta), \qquad c_{j,m} = \frac{f}{m}\binom{f-1}{m-1}\frac{(m-1+j)!\,(n-m-j)!}{n!},
\end{equation*}
 which becomes Equation~\ref{eq:harmonic} when $f = n$. A rule that is reused but still useful reduces the library credit of the new rules that repeat it, but not their unsplit credit, so that reuse and the split can interfere (Figure~\ref{fig:app_reuse}). We do not discuss clipping or the terms from the reused rules' own off-policy objectives. The simple on-policy runs in Appendix~\ref{app:rl} remove the ratio, clipping, length normalization and zero advantage filter. The normalized arm divides its library credit by its spread. In these simple on-policy runs the proposition gives the expected gradient before AdamW rescales the coordinates, but in the full recipe the proposition only holds approximately. A hand calculation on small groups of size 1-2 and softmax policies confirms the proposition on single and two-goal problems with and without centering under Shapley, Banzhaf, unsplit, leave-one-out and single-size credits.

\paragraph{The objective and the next admission.} Proposition~\ref{prop:greedy} names the objective each credit ascends, and the next result ties the library credit's objective to the gain that admission can take up.

\begin{proposition}
\label{prop:admission}
Let $\gamma$ be monotone and submodular with $\gamma(\emptyset) = 0$, and let $J_m$ be as in Proposition~\ref{prop:greedy}. Then $J_m/m$ does not increase with $m$, and for $n \ge 2$
\begin{equation}
\label{eq:sandwich}
\frac{n-1}{n}\, J_n \;\le\; \sum_{m=1}^{n-1} \frac{J_m}{m} \;\le\; H_{n-1}\, J_n, \qquad H_{n-1} = \sum_{m=1}^{n-1} \frac{1}{m}.
\end{equation}
A writer $\hat\theta$ that maximizes this sum over a set of writers has $J_1(\hat\theta) \ge \frac{H_{n-1}}{n-1} J_1(\theta_1)$ and $J_n(\hat\theta) \ge \frac{n-1}{n H_{n-1}} J_n(\theta_n)$, where $\theta_1$ and $\theta_n$ maximize $J_1$ and $J_n$ over the same set. If the survivors of a group $\mathcal{N}$ join the pool of the next admission from $L$, which adds up to $K \ge n$ rules greedily, that admission raises $F$ by at least $(1 - 1/e)\, \gamma(\mathcal{N})$.
\end{proposition}

\paragraph{Proof of Proposition~\ref{prop:admission}.} Let $r_1, r_2, \dots$ be sampled independently from $\pi_\theta(\cdot \mid g)$, let $S_k = \{r_1, \dots, r_k\}$ and $\delta_k = \mathbb{E}[\gamma(S_k) - \gamma(S_{k-1})]$, so that $J_m = \sum_{k \le m} \delta_k$. By submodularity, $\gamma(S_{k+1}) - \gamma(S_k) \le \gamma(S_{k-1} \cup \{r_{k+1}\}) - \gamma(S_{k-1})$, whose expectation is $\delta_k$ since $r_k$ and $r_{k+1}$ are exchangeable. So $\delta_{k+1} \le \delta_k$, and $J_m/m$, the mean of the first $m$ increments, does not increase with $m$. Then $J_m/m \ge J_{n-1}/(n-1)$ for $m \le n - 1$, so the sum is at least $J_{n-1} \ge \frac{n-1}{n} J_n$, and monotonicity gives $J_m \le J_n$, so the sum is at most $H_{n-1} J_n$. Write $O$ for the sum. Since $J_1 \le J_m \le m J_1$, $O$ lies between $H_{n-1} J_1$ and $(n-1) J_1$, so $J_1(\hat\theta) \ge O(\hat\theta)/(n-1) \ge O(\theta_1)/(n-1) \ge H_{n-1} J_1(\theta_1)/(n-1)$, and Equation~\ref{eq:sandwich} gives $J_n(\hat\theta) \ge O(\hat\theta)/H_{n-1} \ge O(\theta_n)/H_{n-1} \ge (n-1) J_n(\theta_n)/(n H_{n-1})$. A single $J_k$ gives the factors $1/k$ and $k/n$ by the same steps. For the admission, $h(C) = F(L \cup C) - F(L)$ is monotone and submodular, the survivors of $\mathcal{N}$ form a set of at most $n \le K$ rules in the pool with $h$ equal to $\gamma(\mathcal{N})$, and the greedy bound gives $h(A) \ge (1 - 1/e)\, \gamma(\mathcal{N})$ for the admitted set $A$. If admission stops before $K$ rules because no survivor adds value, every survivor of $\mathcal{N}$ has zero marginal gain on $A$, so $h(A) \ge \gamma(\mathcal{N})$ by submodularity and monotonicity. Both bounds of Equation~\ref{eq:sandwich} are tight, the upper one for a writer that always samples one rule, where $J_m = J_n$ for every $m$, and the lower one in the limit where every rule's gain is rare and $J_m$ grows linearly in $m$.

With $n = 8$, the centered library credit's objective lies between $0.875\, J_n$ and $2.59\, J_n$, so the next admission from a pool holding a group's survivors gains at least $(1 - 1/e)/H_{n-1}$, about 0.24, times that objective in expectation. The library credit's factors are 0.37 and 0.34. Unsplit credit guarantees only $1/8$ of the largest $J_n$, and the best-of-4, best-of-6 and leave-one-out credits only $1/4$, $1/6$ and $1/7$ of the largest $J_1$, which matters because a group has few survivors and admission keeps $K = 8$ rules across all groups. Each factor is attained in the limit in a choice between a writer that always samples the same rule and one that spreads its samples over rules that gain on different goals. For weights $w_m \ge 0$, a maximizer of $\sum_m w_m J_m$ gets the factors $W_0/W_1$ and $W_1/(n W_0)$, with $W_0 = \sum_m w_m$ and $W_1 = \sum_m m\, w_m$, whose product is $1/n$, so no weighting guarantees more than $1/\sqrt{8} = 0.35$ of both.

\paragraph{Goals that conflict.} The library credit rewards a rule for goals beyond the one its prompt names.

\begin{proposition}
\label{prop:conflict}
For any training goals $G$ and library $L$, (i) every share is nonnegative, $\phi_i(g') \ge 0$, with $\phi_i(g') = 0$ when $r_i$ does not improve on $L$ at $g'$, so each goal adds a nonnegative term to every rule's credit. (ii) Under the assumptions of Proposition~\ref{prop:greedy}, the expected centered update of $R_W$ for a prompting goal $g$ is $\sum_{g' \in G} \nabla_\theta \sum_{m=1}^{n-1} J^{g'}_m / m$, where $J^{g'}_m$ is the expected gain on $g'$ of $m$ rules sampled for $g$, and the library credit on the prompting goal alone keeps only the term $g' = g$. (iii) For a binary gain on $g'$ that a sample reaches with probability $p_{g'}$, the centered library credit weighs $\nabla_\theta p_{g'}$ by $(1-(1-p_{g'})^{n-1})/p_{g'}$, which falls from $n-1$ at $p_{g'} = 0$ to 1 at $p_{g'} = 1$, and centered unsplit credit weighs it by $n-1$.
\end{proposition}

\paragraph{Proof of Proposition~\ref{prop:conflict}.} (i) The gains $\Delta_i(g')$ of Equation~\ref{eq:marginal} are nonnegative, so every increment $\Delta_{(j)}(g') - \Delta_{(j-1)}(g')$ in Equation~\ref{eq:writer_reward} is nonnegative, and a rule with $\Delta_i(g') = 0$ sums only zero increments. (ii) The game is a sum of per-goal games, $\gamma(S) = \sum_{g' \in G} \gamma_{g'}(S)$ with $\gamma_{g'}(S) = \max_{r_i \in S} \Delta_i(g')$, each independent of $\theta$. The semivalue credit of Equation~\ref{eq:semivalue}, its group mean and the expected update of Proposition~\ref{prop:greedy} are linear in the game, so the update is the sum over $g'$ of Proposition~\ref{prop:greedy} applied to $\gamma_{g'}$, which for the centered library credit is $\nabla_\theta \sum_{m<n} J^{g'}_m/m$. The proof of Proposition~\ref{prop:greedy} uses no property of the prompt, so the result holds although the prompt names only $g$. (iii) With $J^{g'}_m = 1 - (1-p_{g'})^m$, $\sum_{m<n} \nabla_\theta J^{g'}_m / m = \sum_{m=1}^{n-1} (1-p_{g'})^{m-1}\, \nabla_\theta p_{g'}$, a geometric sum equal to the stated weight. Centered unsplit credit ascends $(n-1) J^{g'}_1 = (n-1)\, p_{g'}$.

Since $s(L, g)$ selects the best library rule on each goal, goals cannot trade off in library value and opposed goals only compete for run resources, i.e., the writer's samples, the evaluation budget, and the $K$ admissions of each generation. The update optimizes a sum of one term per training goal, which is the appropriate objective if training goals correspond to the goals the library will serve; a training goal that does not resemble any served goal draws samples away under both credits. An opposed goal pulls the writer only through samples that improve it, and after centering its credit it reduces the advantage of rules meeting the prompting goal. Hence, a goal that rarely improves by sampling exerts weak pull, and a goal that improves frequently weighs up to $n - 1$ times less under the library credit than under unsplit credit.

\section{Chosen rules, baselines and base models}
\label{app:libraries}\label{app:additional}

Table~\ref{tab:final_rules} gives the rule each problem's selector picks most often.

\begin{table}[!htbp]
\centering
\setlength{\abovetopsep}{4pt}
\caption{ \textbf{The rule that each problem's final selector picks most often and, on inference scheduling, the second most often, which Figure~\ref{fig:overview} shows.} The nearest classical rule is the one that agrees most often with the picked rule on the problem's training instances. Rules use the grammar of Equation~\ref{eq:grammar}, the features in Table~\ref{tab:app_features} on inference scheduling, the dynamic job shop and Appendix~\ref{app:cluster} on cluster scheduling. On the flow shop tp, sd and sk are a job's total processing time and the standard deviation and skewness of its processing times, and idle and pos are the idle time an insertion adds and the insertion's position. On bin packing item, rem and cap are the item's size, the bin's remaining capacity and the bin capacity. On the traveling salesman problem dt, ci and dm are a city's distance to the nearest city of the tour, the cost of its cheapest insertion into the tour and its average distance to the other unvisited cities, and left is the share of cities left.}
\label{tab:final_rules}
\footnotesize
\setlength{\tabcolsep}{4pt}
\begin{tabular}{@{}l>{\raggedright\arraybackslash}p{1.75in}>{\raggedright\arraybackslash}p{1.0in}>{\raggedright\arraybackslash}p{1.8in}@{}}
\toprule
Problem & Rule picked most often & Nearest classical rule & What it does \\
\midrule
Inference scheduling & \leavevmode{\scriptsize\texttt{where(deficit > 0, 2*deficit - 0.5*tokens, -1.5*tokens) - 0.05*wait}} & shortest first & Shortest first, tilted toward tenants below an equal share, newer requests slightly ahead \\
Inference, second & \leavevmode{\scriptsize\texttt{where(deficit < 0, -2*tokens - 0.05*agemax - 0.1*wait, -1.0*tokens - 0.1*wait)}} & shortest first & Shortest first, size counts double for tenants above an equal share, newer requests ahead \\
Dynamic job shop & \leavevmode{\scriptsize\texttt{-(2*p + wnq + np) - 0.5*max(slack, 0)}} & 2PT+WINQ+NPT & Short work here and at the next machine first, jobs with spare slack later \\
Flow shop, initial order & \leavevmode{\scriptsize\texttt{tp + sd - 0.3*sk*sd}} & NEHLJP2 & More total and more varied processing time first, right-skewed jobs later \\
Flow shop, tie-breaking score & \leavevmode{\scriptsize\texttt{-idle - 0.1*pos}} & NEHFF & Among tied insertions, the one adding the least idle time, then the earliest \\
Online bin packing & \leavevmode{\scriptsize\texttt{where(abs(rem - item - 0.165*cap) < 0.085*cap, -cap, item - rem)}} & best fit & Best fit, except bins the item would leave with a modest gap go last \\
Traveling salesman & \leavevmode{\scriptsize\texttt{dt - 0.5*ci + 0.3*dm - 0.4*(1 - left)*dm}} & farthest insertion & City farthest from the tour, favoring cities that are cheap to insert and, early in the tour, far from the other unvisited cities \\
GPU cluster scheduling & \leavevmode{\scriptsize\texttt{where(short > 0, short - 0.002*gpus, short - 0.008*gpus) + 0.0005*wait}}, no reclaim & DRF & Tenant furthest below its promised GPUs first, small jobs and long waits favored, no evictions \\
\bottomrule
\end{tabular}
\end{table}

\paragraph{Each baseline on its own.} Table~\ref{tab:main} reports every baseline and classical ordering under the shared selector; individual library oracles preserve the same ranking.

\paragraph{Other models.} Figure~\ref{fig:app_models} (Section~\ref{sec:results_transfer}) repeats this inference comparison on seven base models, and the trained writer's library outperforms the SFT writer's on each and accounts for more than half the gain over CALM across all seven models (1.6 [1.1, 2.0] points pooled).

\paragraph{What the writer adds.} Of the eight rules admitted per generation, the writer supplies on average 2.1, 5.6 and 6.6 rules in generations 0, 1 and 2 over five runs, and grammar mutation supplies the rest. If we pool all 18,300 survivors of eleven baselines and the mutation loop, then admitting 24 of them greedily by gain on the training goals yields a library oracle of 71.9 percent, 3.5 [2.2, 4.8] points below RuleForge's 75.4 percent. The same pool as a held-out oracle attains 73.2 percent, meaning that the trained writer discovers rules missed by these searches. Matching RuleForge's libraries requires running grammar mutation as its own loop with admission unchanged and spending over thirty times the candidates permitted in the shared budget.

\paragraph{Native representations on inference scheduling.} The shared protocol holds every baseline to our grammar, prescreen and admission for a fair comparison. We also run CALM, EvoTune, EoH-S and ShinkaEvolve in their native settings on inference scheduling. Each generates Python priority functions over the request features and queue state, keeps its own population management and fitness, and skips the shared prescreen. All final populations then pass through the shared admission and selector at 30,833 evaluations. With one rule per goal, their chosen rules meet 65.8, 65.3, 64.9 and 64.3 percent of held-out goals, or 0.6 to 0.8 points above their grammar versions. RuleForge in the grammar continues to outperform native CALM by 5.2 [3.7, 6.7] points. RuleForge's own loop over these same Python functions hits 71.4 percent, or 5.6 [4.3, 6.9] points above native CALM.

\section{The four classical problems}
\label{app:benchmarks}

A goal maps a training instance class to a threshold of a problem metric. During testing, the selector receives an instance class from a test set and the strictest threshold specified by goals over this class. Since all rules share the same instance seeds, paired comparisons evaluate on identical test instances. Table~\ref{tab:app_bench_refs} contains published citations for other models and budgets.

\begin{table}[!htbp]
\centering
\setlength{\abovetopsep}{4pt}
\caption{ \textbf{Reference rules and further results on the four classical problems.} Gaps are in percent, to the L1 lower bound on bin packing, the optimal tour on the traveling salesman problem and the best-known Taillard bounds on the flow shop. The dynamic job shop's block opens with the absolute tardiness of genetic programming, which is the reference for its relative values. NEH with 25 random initial orders runs 25 times the computation, so we claim single-pass rules of NEH's cost.}
\label{tab:app_bench_refs}
\footnotesize
\setlength{\tabcolsep}{4pt}
\begin{tabular}{@{}lr@{}}
\toprule
Rule or method & Value \\
\midrule
\multicolumn{2}{@{}l}{\emph{Online bin packing}} \\
LLM-designed rules with GPT-4o-mini, published \citep{zheng2025mctsahd} & 0.89 to 1.71 \\
CALM, published \citep{huang2026calm} & 0.71 \\
CALM's fixed rule & 0.70 \\
\multicolumn{2}{@{}l}{\emph{Traveling salesman}} \\
Farthest insertion \citep{johnson2002stsp} & 7.4 \\
Random insertion \citep{johnson2002stsp} & 9.2 \\
CALM's fixed rule & 5.2 \\
\multicolumn{2}{@{}l}{\emph{Dynamic job shop}} \\
Genetic programming, time units at utilization 0.85 and 0.95 & 38.4 and 191.7 \\
2PT+WINQ+NPT \citep{holthaus2000efficient} & 1.02 \\
Large-scale genetic programming & 0.96 \\
\multicolumn{2}{@{}l}{\emph{Permutation flow shop}} \\
NEHLJP2 \citep{zhang2023nehljp2} & 2.72 \\
NEH with 25 random orders & 2.42 \\
Every library rule run, best kept, RuleForge and CALM & 2.43 and 2.55 \\
\bottomrule
\end{tabular}
\end{table}

\begin{figure}[!htbp]
\centering
\includegraphics[width=0.88\linewidth]{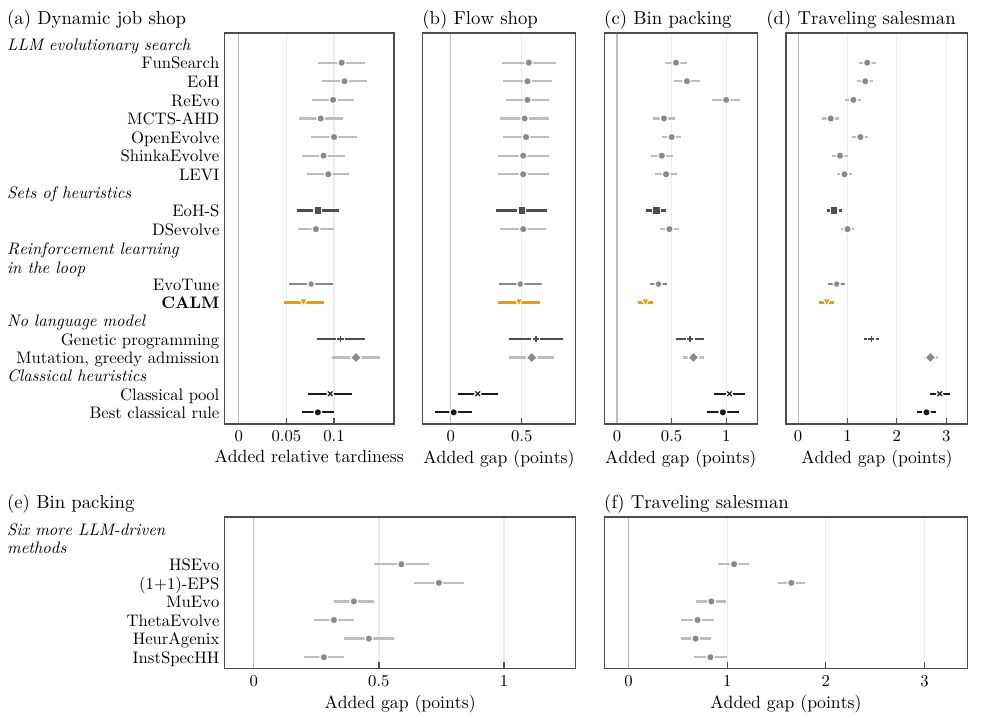}
\caption{ \textbf{On all four classical problems, RuleForge outperforms every LLM-driven method and the classical pool.} Each mark is a method minus RuleForge with its paired 95\% interval, so a mark right of zero is a method that under-performs RuleForge. Lower is better on all problems. The classical pool runs the shared selector over each problem's classical heuristics, and the final row pits the best single classical heuristic against RuleForge's fixed rule.}
\label{fig:app_classical_leads}
\end{figure}

\begin{figure}[!htbp]
\centering
\includegraphics[width=\linewidth]{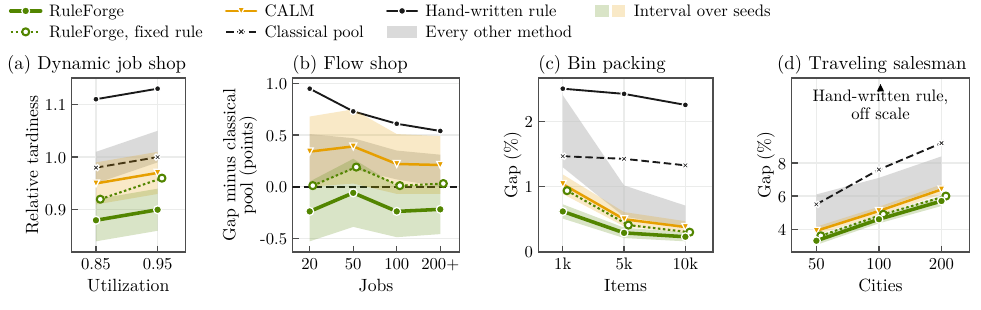}
\caption{ \textbf{RuleForge has the lowest mean on every test set of the four classical problems across the LLM-driven methods.} Means over five seeds, and lower is better on every panel. (a) Dynamic job-shop tardiness relative to genetic programming, at two utilizations. (b) Flow-shop gap minus classical pool's gap, by number of jobs. (c) Bin-packing gap to the L1 lower bound, by number of items. (d) Gap to the optimal tour, by number of cities. Gray band spans every other method.}
\label{fig:app_classical_sets}
\end{figure}

\paragraph{Every method and every test set.} Figure~\ref{fig:app_classical_leads} sets each method against RuleForge on the four classical problems, and Figure~\ref{fig:app_classical_sets} gives every test set.

\paragraph{Online bin packing.} We use the task of \citet{romeraparedes2024funsearch} with the six Weibull test sets of MCTS-AHD \citep{zheng2025mctsahd} and CALM \citep{huang2026calm}. A rule scores every open bin for the arriving item, and the gap is the percentage of bins above the L1 lower bound. Best fit, the hand-written rule, duplicates its published gap.

\paragraph{Traveling salesman.} A rule scores every unvisited city to choose which city to insert next into the partial tour at its cheapest position, evaluated on the MCTS-AHD test sets of 50, 100, and 200 cities \citep{ye2024reevo,zheng2025mctsahd}. The hand-written rule is nearest neighbor, and the classical pool adds three insertion heuristics \citep{johnson2002stsp} (Table~\ref{tab:app_bench_refs}).

\paragraph{Dynamic job shop.} Jobs arrive as a Poisson stream at a ten-machine shop with two utilization levels, following the genetic-programming literature \citep{holthaus2000efficient}. A rule orders each machine's queue, and the hand-written rule is ATC \citep{pinedo2022scheduling}. ATC weights slack by an $\exp$, so we modify Equation~\ref{eq:grammar}'s grammar to include $\exp$, with its argument clipped so scores stay finite. Each goal bounds the mean tardiness against genetic programming at the full budget. On unseen due-date allowances RuleForge's rules achieve a lower tardiness than CALM (Figure~\ref{fig:app_transfer}b).

\paragraph{Permutation flow shop.} A rule is a pair of expressions in NEH: one for the initial order, one for breaking ties between insertion positions \citep{fernandezviagas2014tiebreak}, so it keeps NEH's $O(n^2 m)$ time. Against the Taillard instances, scored against the best known bounds of September 2026, the best classical rule NEHLJP2 \citep{zhang2023nehljp2} is below NEH and every LLM-driven baseline (Table~\ref{tab:main}). The classical pool includes NEH and six published variants, NEH-D, NEHKK1, NEHKK2, NEHLJP, NEHLJP2 and NEHFF \citep{fernandezviagas2017review,zhang2023nehljp2}. RuleForge's chosen pairs beat the classical pool, while its fixed rule is inconclusive against NEHLJP2 (Figure~\ref{fig:app_classical_leads}b).

\paragraph{Baselines.} Genetic programming evolves rules in the same grammar at the full budget and passes them through the same admission and selector.

\paragraph{Parts of the recipe.} The three writer ablations (unsplit credit, the goal reward and the SFT writer) each trail the full recipe on all four problems. The library credit on the prompting goal alone trails the full recipe on bin packing and the traveling salesman problem, where more of a group's gain is on other goals. On the dynamic job shop and the flow shop, less of the gain is on other goals, and the comparison is inconclusive.

\par\vspace{0pt plus 0.45\textheight}\penalty-300\vspace{0pt plus -0.45\textheight}
\section{Other inference settings, serving in vLLM and the selector}
\label{app:robust}\label{app:selector}

\paragraph{At run time.} After training is complete, no model is running when the scheduler is deciding. At the outset of each held-out window, the selector receives the operator's goals for the window and a summary of the prior window (Table~\ref{tab:app_hparams_selector}), but does not see the window it will schedule. It lists for each of its goals at most three library rules, in best-first order, and the window chooses the library rule it lists first for the most goals (a tiebreaker being which library rule satisfied the most training goals). While the window is running, the scheduler only considers that one rule; whenever a slot frees, it scores every request still waiting on its features (Table~\ref{tab:app_features}) and chooses the best (an example queue is depicted below for the most-chosen rule, whose numbers are illustrative not results).
\begin{equation*}
\texttt{where(deficit > 0, 2*deficit - 0.5*tokens, -1.5*tokens) - 0.05*wait}.
\end{equation*}
\begin{center}
\small
\begin{tabular}{@{}llrrrrr@{}}
\toprule
Request & Tenant & \texttt{deficit} & \texttt{tokens} & \texttt{wait} & Score & Order \\
\midrule
R1 & A, below its share & 0.04 & 1.6 & 2.0 & $-0.82$ & 4 \\
R2 & A, below its share & 0.04 & 0.5 & 0.4 & $-0.19$ & 1 \\
R3 & B, above its share & $-0.03$ & 0.3 & 1.0 & $-0.50$ & 3 \\
R4 & C, below its share & 0.01 & 0.6 & 0.2 & $-0.29$ & 2 \\
\bottomrule
\end{tabular}
\end{center}
Deficits are a few hundredths, while \texttt{tokens} is near one on average, so the rule is shortest first with a tilt toward tenants below their share. R2 goes first because it is short and its tenant is below its share. For such tenants, size counts a third as much as for tenants at or above their share, and the deficit adds a little. R3 comes from a tenant above its share, yet it still goes ahead of the long R1 because the size term dominates. The small wait term favors newer requests.

\begin{figure}[!htbp]
\centering
\includegraphics[width=\linewidth]{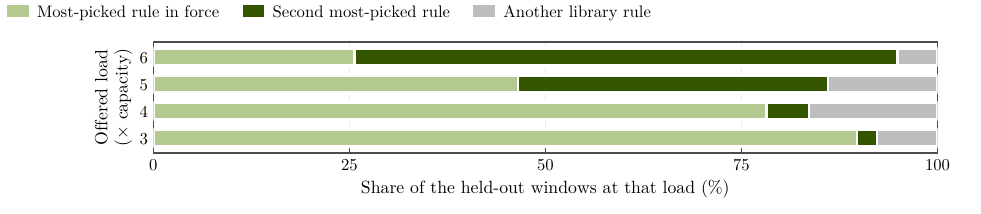}
\caption{ \textbf{Selector runs its most-picked rule in most held-out windows and runs the second most-picked rule more frequently as offered load grows.} Each bar shows the fraction of held-out inference windows at a given offered load that run a rule, across all 176 held-out windows, for a seed. The offered load is a feature in the window summary that the selector uses (Table~\ref{tab:app_hparams_selector}), while the rules are both in Table~\ref{tab:final_rules}. The second rule moves newer requests forward, and counts size double if tenant share exceeds the equal share.}
\label{fig:inference_rules}
\end{figure}

\paragraph{Predicted lengths.} BurstGPT has tokens, not text, so each request is given the prompt of the closest-length \citep{fu2024ltr} LMSYS-Chat-1M conversation \citep{zheng2024lmsyschat}. An OPT-125M fine-tuned on the training prompts ranks requests by length. Each size-aware method misses slightly more goals using predicted lengths than true ones, and retain their order (Figure~\ref{fig:app_inf_robust}).

\begin{figure}[!htbp]
\centering
\includegraphics[width=0.88\linewidth]{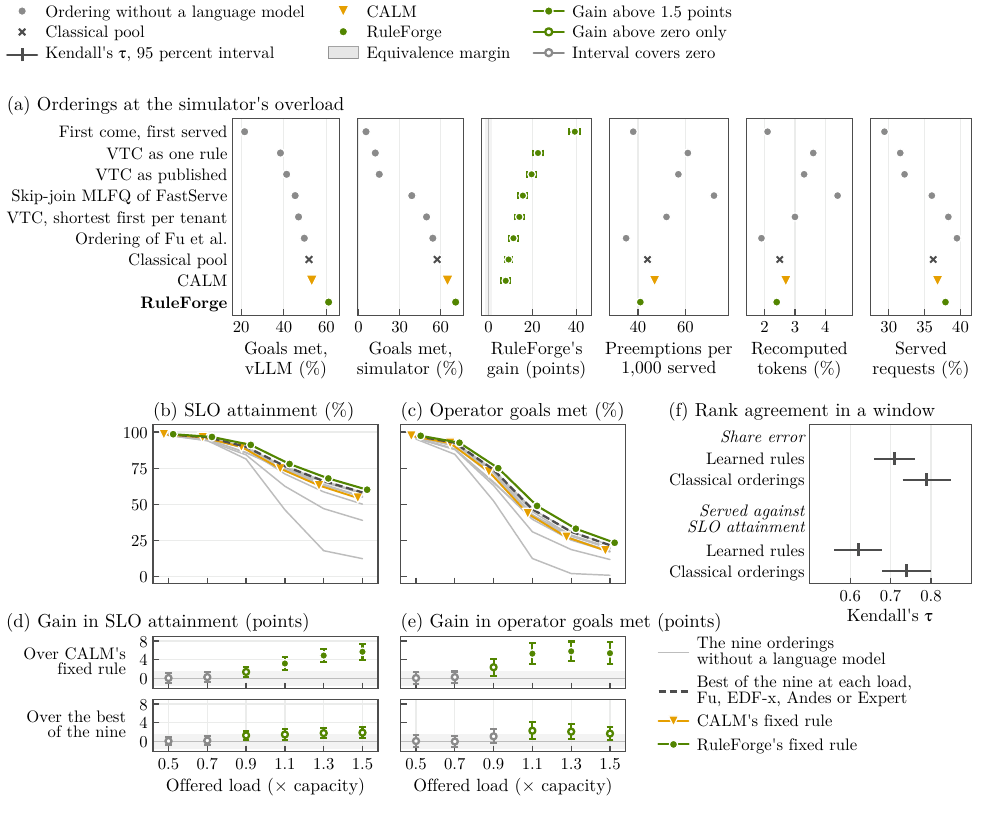}
\caption{ \textbf{The simulator and vLLM rank the orderings in (a) identically, while RuleForge's fixed rule outperforms CALM's from just below capacity upward and every ordering above capacity.} In (a), Kendall's $\tau$ between the two goals-met columns is 1.00 ($p<0.001$), vLLM intervals cover $\pm$1.0 to $\pm$1.7 points, the simulator goals correspond to Table~\ref{tab:main}, and recomputed tokens are a fraction of tokens processed. Each window has six operator goals requiring each tenant to satisfy a 1 or 2 s TTFT limit and 100 ms TPOT limit for 50, 70 or 90 percent of requests (1,056 goals total, capacity given in Table~\ref{tab:app_vllm_setup}). Fixed rules maximize training operator goals at 1.1 times capacity. Orderings include EDF-x (earliest deadline first, expired last), Expert (shortest predicted first in VTC, skipping expired), FastServe's skip-join MLFQ \citep{wu2026fastserve}, VTC-SJF, \citet{fu2024ltr}, QLM \citep{patke2024qlm} and Andes \citep{liu2024andes}. In (f), $\tau$ compares rankings within each window across engines, reporting $t$ intervals over held-out windows.}
\label{fig:app_vllm}
\end{figure}

\paragraph{Replay in vLLM.} A patch sets the vLLM priority \citep{kwon2023vllm} of each request to the rule's score at each step. vLLM accepts the waiting request with the highest score, and evicts the lowest-scored running one if the KV cache is full (Table~\ref{tab:app_vllm_setup}). Goals constrain the 90th-percentile time to first token, the mean time per output token and the share error. Without retraining, the rules selected by RuleForge outperform CALM and every ordering that does not use an LM (Figure~\ref{fig:app_vllm}).

\begin{table}[!htbp]
\centering
\caption{ \textbf{vLLM replay's settings.} By default each rule uses the trace's true lengths, and every goal gets its thresholds from the hand-written rules' outputs on vLLM on the scored window, see Appendix~\ref{app:rules}.}
\label{tab:app_vllm_setup}
\scriptsize
\setlength{\tabcolsep}{4pt}
\begin{tabular}{@{}p{1.2in}p{4.6in}@{}}
\toprule
Item & Setting \\
\midrule
Model, engine & \raggedright\arraybackslash Nemotron 3.5 Lightning in bf16 on one 80 GB H100 under vLLM 0.11.0 and its priority policy \\
Batch limits & \raggedright\arraybackslash \texttt{max\_num\_seqs} 256 and \texttt{max\_num\_batched\_tokens} 8,192, with chunked prefill on \\
KV cache & \raggedright\arraybackslash 8,192 blocks of 16 tokens for inference requests, so the cache binds, and the full cache for agents \\
Preemption, caching & \raggedright\arraybackslash recompute of the lowest-priority request when no block is free, and prefix caching for agents only \\
Rule injection & \raggedright\arraybackslash at each step a patch sets every request's priority to the rule's score from the engine's tenant counters in one NumPy call, and a running request keeps its admission wait \\
Patch cost & \raggedright\arraybackslash a median of 41 µs per step at 1.1 times capacity (99th percentile 118 µs), 0.14 percent of a 29.6 ms step, and 236 µs above capacity. Throughput changes by $-$0.2 percent against fixed priorities \\
Request sizes & \raggedright\arraybackslash LMSYS-Chat-1M prompts (Appendix~\ref{app:robust}) fitted to trace length, with \texttt{ignore\_eos} \\
Capacity & \raggedright\arraybackslash 18.5 requests per second, the rate first come, first served sustains with a bounded queue, so three to six times overload is 55.5 to 111.0 \\
Simulator fit & \raggedright\arraybackslash $\alpha = 0.05$ ms per prompt token and $\beta = 0.17$ ms per response token in Equation~\ref{eq:inference}, the engine's busy time per token at full batch fit by least squares on the training segments ($R^2 = 0.94$) \\
Repeats & \raggedright\arraybackslash three passes per window with different arrival jitter, averaged \\
\bottomrule
\end{tabular}
\end{table}

\paragraph{Load and operator SLOs.} This test uses predicted lengths and operator SLOs pre-set. Well below capacity, RuleForge's fixed rule equals CALM's and from just below capacity upward, it outperforms (Figure~\ref{fig:app_vllm}). As with earliest deadline first with expiry and Andes \citep{liu2024andes}, the fixed rule's newest-first term prefers those requests still able to reach their first token limit. Since it also reads size, it outperforms both orderings on SLO attainment above capacity. On operator goals, which require every tenant to hit its SLO, the fixed rule outperforms every ordering above capacity (even these tenant-blind ones).

\begin{figure}[!htbp]
\centering
\includegraphics[width=0.80\linewidth]{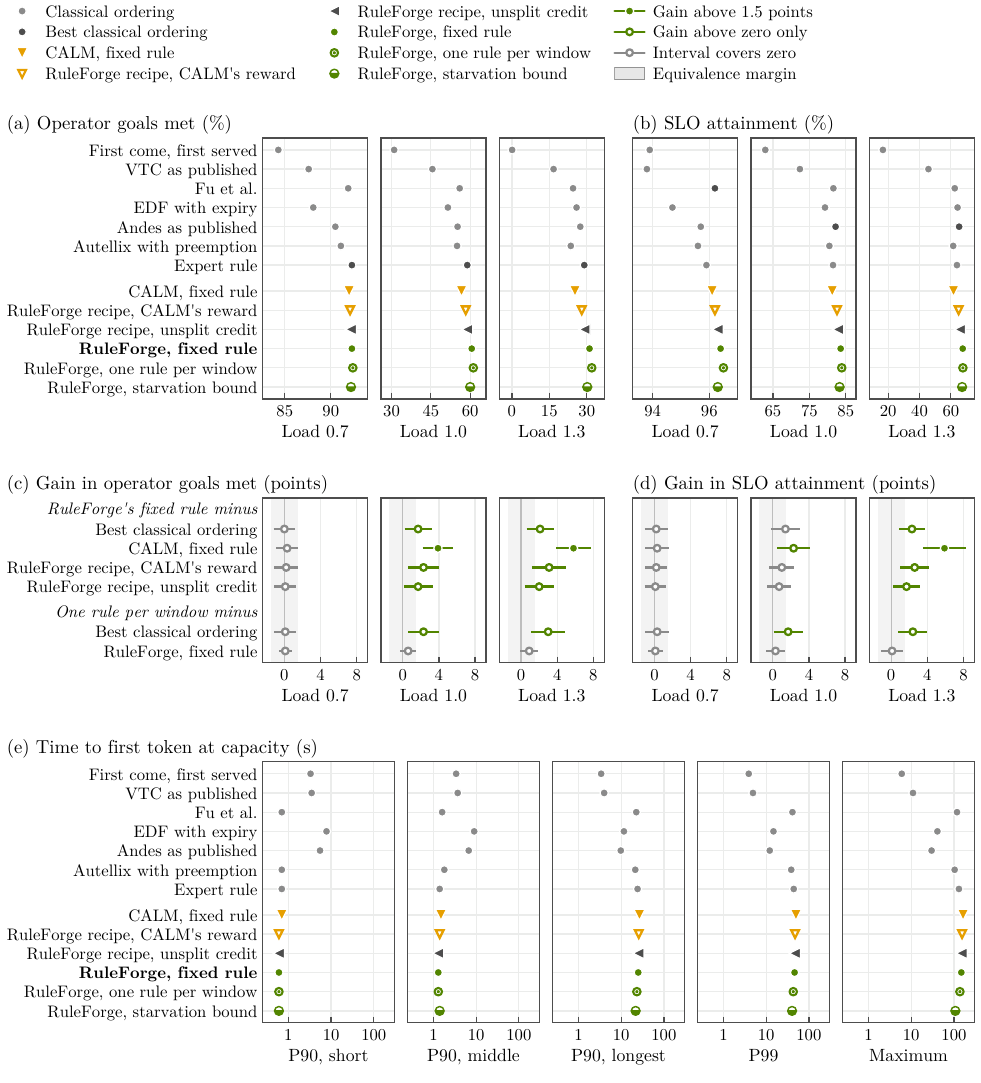}
\caption{ \textbf{In vLLM near capacity, RuleForge's fixed rule is equivalent to the best classical ordering below capacity and beats every ordering on operator goals above capacity.} Each window replays 40 minutes after a 10 minute warmup with predicted lengths, and the goals and orderings of Figure~\ref{fig:app_vllm}. Autellix uses recompute preemption, Andes uses token pacing and preemption, the starvation bound promotes requests waiting over 90 s, and dark marks indicate the best classical ordering (including MLFQ, VTC-SJF and QLM). (c,d) Paired 95\% intervals, (e) TTFT at capacity: p90 by length class, p99 and max overall (counting unstarted requests until the end of the window). Switching rules per window adds little benefit over the fixed rule in vLLM.}
\label{fig:app_vllm_steady}
\end{figure}

\paragraph{Steady state.} In steady-state replays (Figure~\ref{fig:app_vllm_steady}), RuleForge's fixed rule also outperforms the best classical ordering on SLO attainment at maximum load because its deficit branch keeps heavy tenants from crowding out requests not yet in deficit. Its longest tenth of requests waits longer than under classical orderings because the rule prioritizes shorter requests, and mean-wait goals fail to identify within-tenant starvation when the slot is full. Imposing the 90 s starvation bound brings the tail into the length-aware range, and training the same recipe on CALM's reward or unsplit credit produces fixed rules that lag RuleForge on operator goals beyond capacity.

\begin{figure}[!htbp]
\centering
\includegraphics[width=\linewidth]{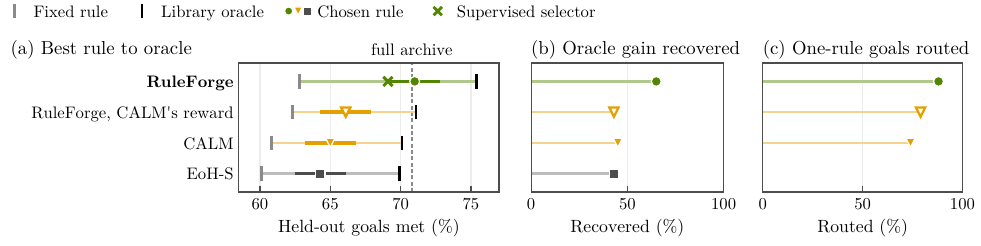}
\caption{ \textbf{The selector gains over the fixed rule by distinguishing complementary rules.} (a) Held-out inference goals met by each library's fixed rule (gray tick), library oracle (black tick), chosen rule (each method's marker) and selector (cross). Dotted line is oracle of full rule archive (Appendix~\ref{app:cost}). (b) Proportion of the oracle's gain over the fixed rule recovered by the chosen rule. (c) On goals met only by a single rule in the library, how often the selector picks that rule. Hollow triangles are RuleForge trained on CALM's reward and thick segments show 95\% intervals for each chosen rule.}
\label{fig:selector_main}
\end{figure}

\begin{figure}[!htbp]
\centering
\includegraphics[width=\linewidth]{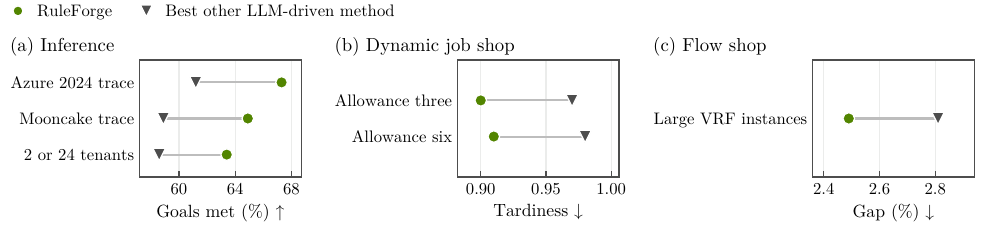}
\caption{ \textbf{Without retraining, the final libraries and selectors retain their advantage over the best other LLM-driven method on other traces, number of tenants, due-date allowances and instance sizes.} Averages across five seeds; one rule per goal at inference time. (a) Inference goals achieved on the 2024 Azure trace, on the Mooncake trace and on windows containing 2 or 24 tenants. (b) Dynamic job-shop tardiness at due-date allowances of three and six times the total work (the best other method is CALM). (c) Flow-shop gap on the large VRF instances.}
\label{fig:app_transfer}
\end{figure}

\paragraph{Transfer without retraining.} Without retraining, the final libraries and selectors maintain their edge over the best other LLM-driven approach on the 2024 Azure and Mooncake traces, on held-out windows with 2 or 24 tenants, at unseen due-date tolerances of the dynamic job shop, and on the 240 large VRF flow-shop instances \citep{vallada2015vrf}, where the classical pool scores 2.42, comparable to RuleForge (Figure~\ref{fig:app_transfer}).

\paragraph{The inference selector.} The selector recovers most of the library oracle's gain over the library's fixed rule, more so than the supervised selector does (Figure~\ref{fig:selector_main}a), while a random forest on the same window summary only gets to about the level of the supervised selector (Figure~\ref{fig:app_variants}). The library credit rewards a rule only for goals the library misses, so each rule admitted owns goals of one recognizable kind; RuleForge's library has many more goals exactly one rule meets than CALM's, and the selector selects that rule more frequently. Recomputing the selector's telemetry strictly from preceding trace rows reproduces the same held-out scores for RuleForge under both Table~\ref{tab:main}'s protocol and the leak-free protocol. The chosen rule requires only one replay per goal, while the library oracle needs 34 replays. A replay takes 0.19 s on one CPU core, and the selector's window call takes 0.41 s on one H100, so the chosen rule takes no more than 0.6 s per goal and the oracle takes 6.5 s.

\section{Writer credits}
\label{app:rl}

\begin{figure}[!htbp]
\centering
\includegraphics[width=0.80\linewidth]{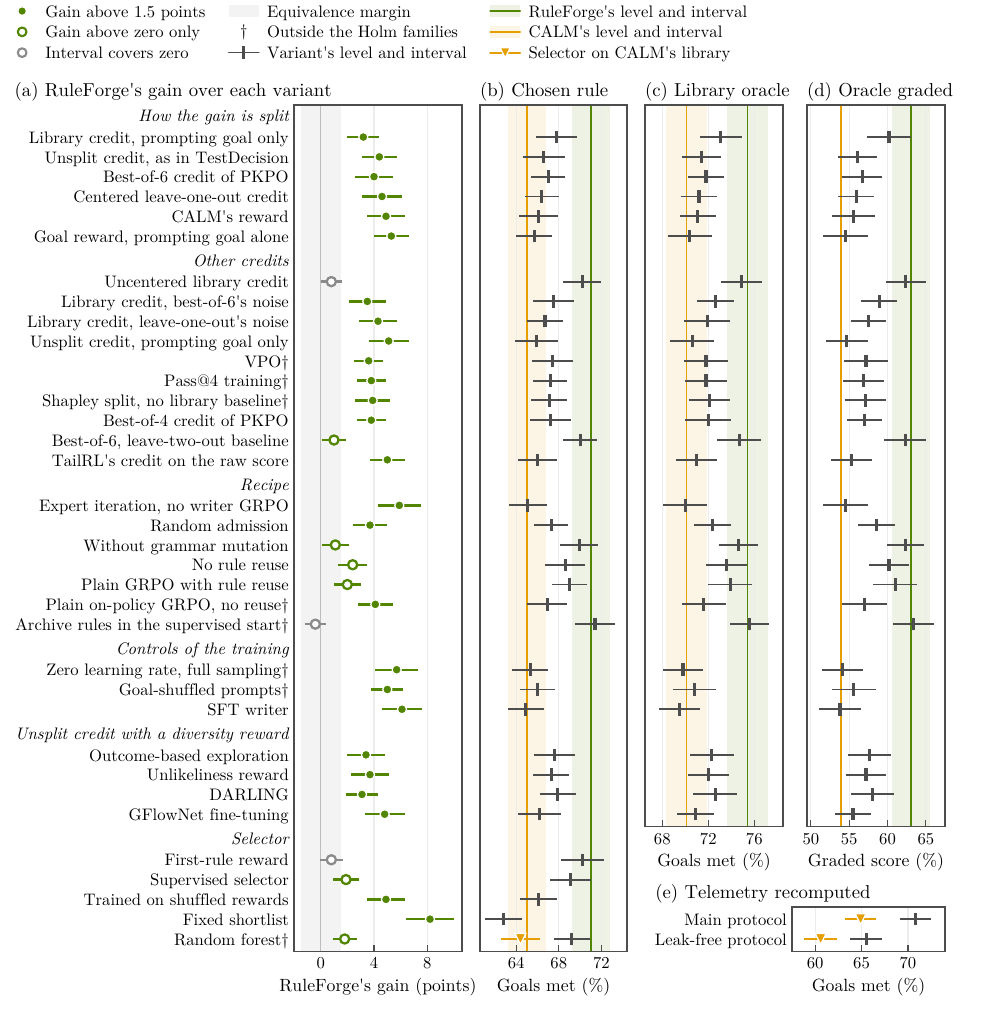}
\caption{ \textbf{RuleForge beats nearly all variants by more than 1.5 points, is equivalent to uncentered library credit and archive rules in the supervised start, and is inconclusive against the first-rule reward.} Unadjusted 95\% intervals with TOST equivalence at $\pm 1.5$ points. Across the Holm families of Appendix~\ref{app:cost}, and four diversity rewards, adjusted $p < 0.001$, except 0.096 for uncentered library credit, leave$-$two-out best-of-6 and no grammar mutation, and 0.061 for first rule reward. Both main contrasts, (a)'s top row and library credit minus mean of eight competing credits at 3.7 [2.8, 4.6] points (the five other credits in Table~\ref{tab:credits}, PKPO best-of-4, leave-two-out best-of-3 and prompting-goal library credit), have unadjusted p < 0.001. Archive rules in supervised start are from unbudgeted rule archive. In (e), recomputing telemetry strictly before each window moves RuleForge -0.2 [-0.6, 0.2] (default) and -0.1 [-0.5, 0.3] (leak-free) which are both equivalent.}
\label{fig:app_variants}
\end{figure}

\begin{figure}[!htbp]
\centering
\includegraphics[width=0.88\linewidth]{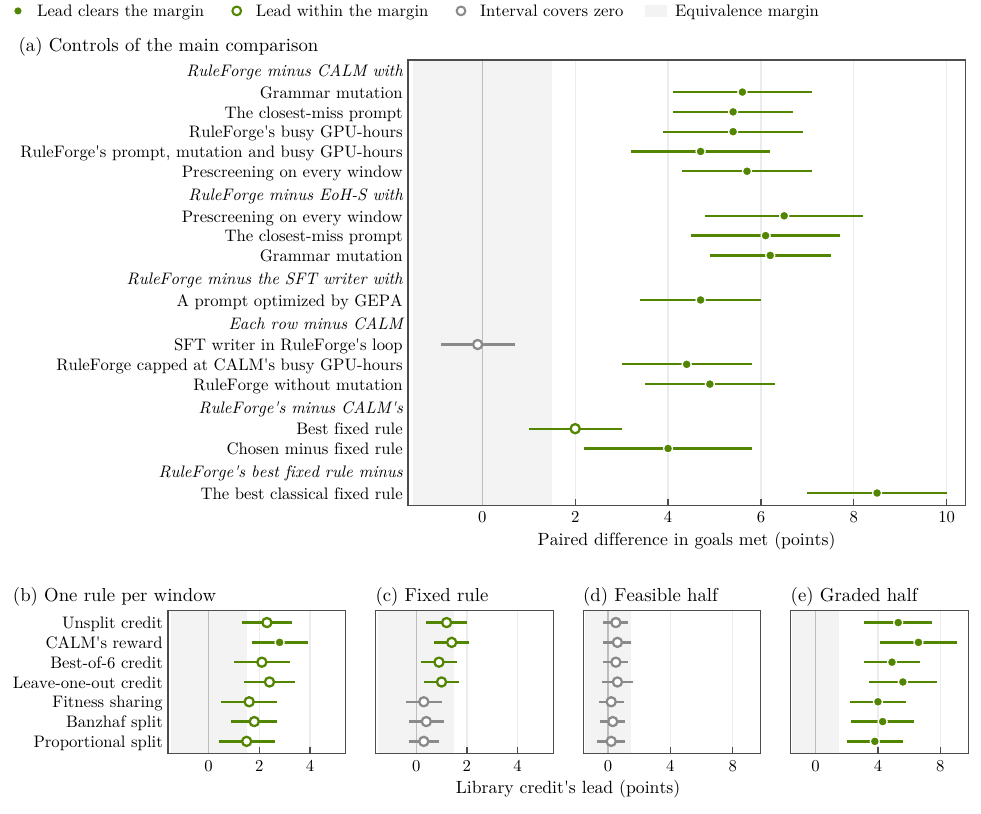}
\caption{ \textbf{RuleForge outperforms every control, and the library credit's gain over each tuned credit shrinks from a rule per goal to a fixed rule.} (b) to (e) use the tuned credits of Figure~\ref{fig:why}, and (d) and (e) split the per-goal advantage over the feasible and graded halves of Section~\ref{sec:problem}, where the library credit meets 98.0 and 44.0 percent of goals. Intervals are 95\% and unadjusted. With a rule per goal, and with each tuned on the same grid in the full recipe, the library credit also outperforms GCPO's split by 3.0 [1.8, 4.2] points and the library credit on the prompting goal only by 2.9 [1.7, 4.1].}
\label{fig:app_variants_controls}
\end{figure}

Figure~\ref{fig:app_variants} gives every ablation at the library credit's learning rate with its paired test, and Figure~\ref{fig:app_variants_controls} gives the controls and the tuned credits of Figure~\ref{fig:why}. As in Section~\ref{sec:results_credit}, rules are chosen per goal unless a figure says otherwise. Plain GRPO is on-policy without reuse, as in Proposition~\ref{prop:greedy}. An untuned credit takes the library credit's learning rate, and a tuned one its best of 20 settings at the full budget. The best-of-6 credit with a leave-two-out baseline is max@$k$'s \citep{takashiro2026maxpo}.

\begin{figure}[!htbp]
\centering
\includegraphics[width=\linewidth]{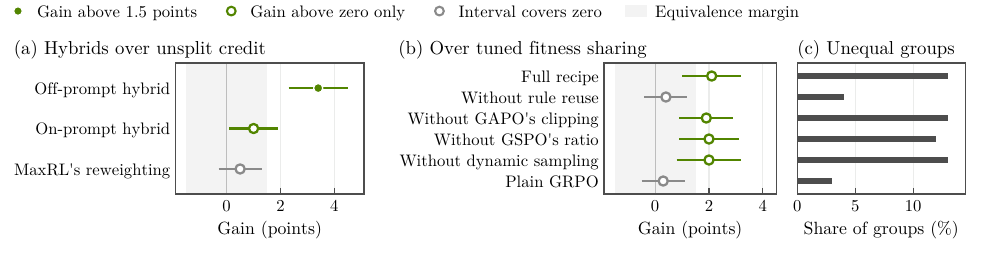}
\caption{ \textbf{Splitting gains only on other training goals beats untuned unsplit credit by more than 1.5 points, and without rule reuse the library credit is equivalent to tuned fitness sharing.} Paired gains in held-out inference goals met by the chosen rule over five seeds, with unadjusted 95\% intervals. (a) The full recipe's off-prompt and on-prompt hybrids from Section~\ref{sec:results_parts} split gains only on the other training goals and only on the prompting goal respectively; each is compared to untuned unsplit credit, as is MaxRL's reweighting \citep{tajwar2026maxrl}. (b) The library credit's margin over tuned fitness sharing when one part of the recipe is removed. (c) The fraction of generation-1 groups with two rules gaining unequal graded amounts on a shared goal, the only groups on which library credit and fitness sharing differ.}
\label{fig:app_hybrids}
\end{figure}

\paragraph{Alternative credits.} CALM's reward \citep{huang2026calm} scores a win over the prompt's best parent as 1 plus the clipped relative gain, a loss as $-0.375$ times the clipped shortfall, a tie as $-0.6$ and a parse failure as $-0.75$ to $-1.0$. The Banzhaf split averages marginal gains over all subsets of the group's other rules equally, $q_k \propto \binom{n-1}{k}$ in Equation~\ref{eq:semivalue}, favoring large coalitions without summing to the group's gain. The proportional split divides each goal's gain $\max_i \Delta_i(g')$ in proportion to individual gains $\Delta_i(g')$. The goal reward scores a rule on its prompting goal $g$ alone, giving 1 if it meets $g$, $0.5 + 0.5\,\eta$ if it closes a share $\eta$ of the gap to $g$'s missed threshold, 0.3 if it meets an already-met goal, and 0 otherwise. Among the generation-2 proposals of a matched control, 787 of the 847 positive goal rewards of trained writers came from the third case, in which the rule adds nothing to the library. That case cannot arise in RuleForge's recipe, where every prompt names a missed goal.

\begin{figure}[!htbp]
\centering
\includegraphics[width=\linewidth]{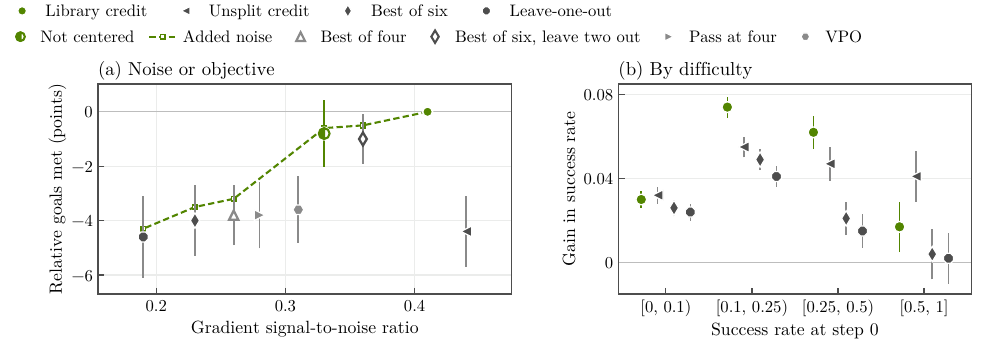}
\caption{ \textbf{Lower noise explains most of the library credit's gain over the best-of-$b$ and leave-one-out credits, but not over unsplit credit.} (a) A credit's held-out goals met relative to the library credit, plotted against its gradient signal-to-noise ratio, with paired 95\% intervals. The library credit plus noise is dashed. (b) Gain in a prompt's success rate $p$ over 100 updates of plain GRPO, binned by initial $p$, for the four credits in the key's first row. The library credit improves more than unsplit credit only in the middle bins, which Equation~\ref{eq:separable} weights less. That extra gain may arise from its credit on other goals.}
\label{fig:credit_mech}
\end{figure}

\paragraph{Gradient noise.} The gradient SNR of a credit is $\lVert \bar g \rVert^2 / \operatorname{tr} \hat\Sigma_{\bar g}$, where $\bar g$ is the mean LoRA gradient over an update's groups and $\hat\Sigma_{\bar g}$ its covariance (Figure~\ref{fig:credit_mech}a).

\paragraph{Controls and other splits.} At a zero learning rate, a writer lands near SFT. A diversity reward in unsplit credit, including GFlowNet fine-tuning \citep{hu2024amortizing}, makes little difference (Figure~\ref{fig:app_variants}). SFT with a GEPA-optimized prompt \citep{agrawal2026gepa} also lags behind the trained writer (Figure~\ref{fig:app_variants_controls}). On the feasible half of the goals, any tuned split is equivalent to the library credit, so Figure~\ref{fig:why}b's gaps derive from the graded half (Figure~\ref{fig:app_variants_controls}).

Restricting the library credit to the prompting goal removes credit on other goals and costs 3.2 points, but shuffling credits within each group still drops goals met to expert iteration, demonstrating that the writer learns from correlated goals it never sees. Naming the eight nearest training goals in the prompt adds 1.2 points. Splitting the training goals into terciles disentangles these two mechanisms without confounding them. The gain from the split increases from 1.4 to 5.0 points as more goals share a fix, and crediting every goal increases from noise to 4.1 points as more gain lands off-prompt. On single-metric goals, where off-prompt gain is limited, the split still adds 2.1 points and crediting every goal remains within noise.

\paragraph{Adversarial goals.} We define two goals on a window as conflicting when their smallest relative slacks have Kendall correlation below $-0.1$ across verified rules, which applies to 29 percent of pairs among the 720 training goals (mostly served fraction versus share error). Adding a reversed-threshold twin to each training goal raises conflict to 50 percent, with \emph{easy twins} sampled from the hand-written range and \emph{hard twins} beyond it (fewer than one sample in ten improves them). Both arms prompt the twins and share the fixed budget on the same held-out goals, running the full recipe outside Proposition~\ref{prop:conflict}. Easy twins hurt unsplit credit because failed samples improve a twin and take full credit, while hard twins do little damage. Under library credit, crediting every goal remains positive with either twin type and RuleForge stays ahead of CALM. With easy twins, 35 percent of library-credit gain goes to other original goals, where Figure~\ref{fig:why}c predicts 2.8 points and the twins' pull costs 0.6 points.

\paragraph{Repeats of the library.} We consider a candidate repeated if its prescreen outputs match a rule in the library to six decimal places. Across RuleForge, mutation, and eleven baselines in Table~\ref{tab:main}, repeat share has a strong negative rank correlation ($-0.89$) with library oracle, and training the writer on library credit reduces its proposal repeat rate from 37\% (SFT writer) down to 12\%, the largest drop among all rewards tested.

\paragraph{One rule per window and one fixed rule.} With one rule per window, the library credit outperforms each tuned credit by about three quarters of its gain with a rule per goal (Figure~\ref{fig:app_variants_controls}). As a fixed rule it is equal to fitness sharing, Banzhaf and proportional splits. Unsplit credit and CALM's reward fall below the 1.5-point threshold, likely because they overfill the library with the same fix.

\paragraph{Expected gains $J_m$.} Unsplit credit increases $J_1$, the gain of one rule by itself, more than any other credit, whereas library credit increases the gain of three or more rules the most, even over leave-one-out credit which emphasizes $J_7$. Proposition~\ref{prop:greedy} sets which objective each update ascends, while the realized $J_m$ levels during training also reflect gradient noise and step size (Figure~\ref{fig:credit_mech}).

\begin{figure}[!htbp]
\centering
\includegraphics[width=\linewidth]{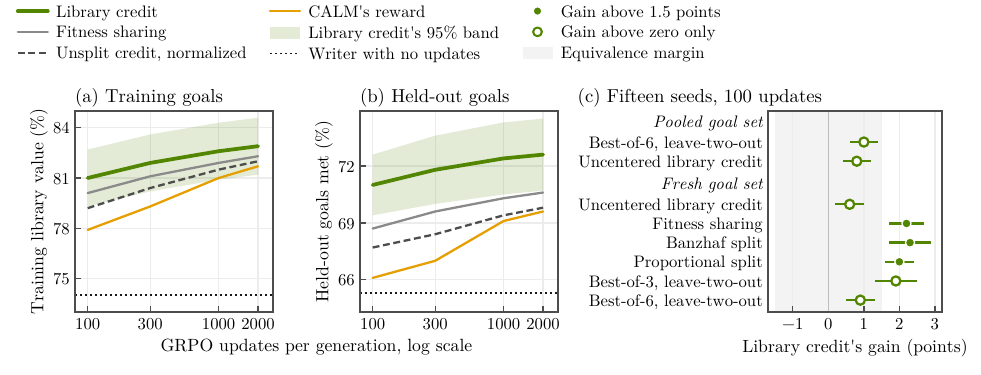}
\caption{ \textbf{(a) Every credit fits the training goals and the library credit transfers the most of its gain to held-out goals, where it beats every other credit.} (b) scores the selected rule. The leftmost point is the default run and the remaining points lie beyond the common budget. At 2,000 updates the library credit beats six other credits by 1.8 to 3.0 points, all with Holm-corrected $p$ at most 0.001, and with as many busy GPU-hours as RuleForge, CALM's own pipeline lags by 5.2 points. (c) takes the default 100 updates and the pooled and fresh goal sets of Table~\ref{tab:app_goal_sets}, 8,448 goals each, with 95\% intervals. Holm's correction on each set's arms reports p less than 0.001, save 0.004 for the uncentered library credit on fresh goals.}
\label{fig:learning_curves}
\end{figure}

\paragraph{Learning curves.} We follow each credit's writer from its default number of GRPO updates to twenty times as many (Figure~\ref{fig:learning_curves}). All credits improve library value on training goals, and after sufficient updates the rest come within approximately a point of the library credit on those. On held-out goals they remain below it, and the library credit's advantages persist after Holm correction. This suggests that library value on training goals only accounts for each goal's best rule, and cannot distinguish between near-copies and complements. Only complements help the selector on novel goals.

\paragraph{Step size.} AdamW normalizes each coordinate, so advantage scales rarely set step sizes. Unsplit credit and CALM's reward boost prompts with reused rules the most, and such prompts keep nudging the adapter in lockstep, causing AdamW to take larger aligned updates and reducing entropy sharply. For plain GRPO, every other credit is close to SFT's writer once library credits are rescaled to match library credit's update norm.

\begin{figure}[!htbp]
\centering
\includegraphics[width=0.80\linewidth]{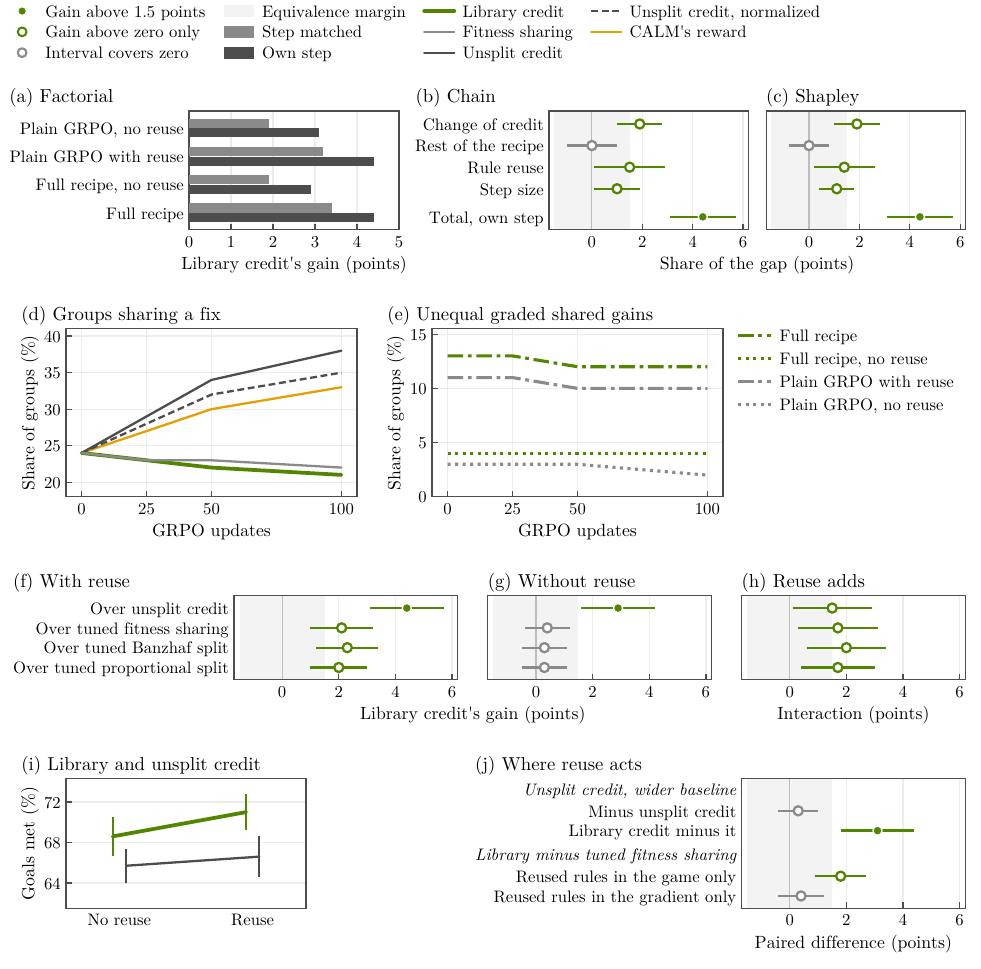}
\caption{ \textbf{Rule reuse widens the library credit's gain over unsplit credit and makes unequal graded shared gains frequent, whereas a wider baseline does not explain it.} Panel (b) adds factors in sequence, and (f) to (h) use each credit's tuned rate. Panels (d, e) show generation-1 group shares with shared fixes and with unequal graded gains ($\pm$2 percent). In (i), reuse adds 2.4 [1.3, 3.5] points to library credit vs.\ 0.9 [0.03, 1.77] to unsplit credit. In (j), scoring unsplit credit against both library and reused rules reaches 67.9$\pm$1.8 percent. Game-only reused rules share credit without gradient while gradient-only rules do the opposite (6.8 vs.\ 2.1 percent of tokens clipped, median ratio 0.96, range 0.87 to 1.04).}
\label{fig:app_reuse}
\end{figure}

\paragraph{Credit and reuse.} When a new rule rediscovered in a group coincides with a reused rule, it receives lower library credit but same unsplit credit, and this reuse gap widens library credit's gain over unsplit credit (Figure~\ref{fig:app_reuse}). Still, even if unsplit credit were measured against reused rules, the library credit's gain would stay the same, so this gap cannot be explained by a wider baseline.

\section{Beyond scheduling}
\label{app:general}

The library credit only requires a verifier that states which goals a sample satisfies and a library whose value is the goals some member satisfies. We implement it for unit-test generation and for the spot-instance problem of ADRS whose policies are Python classes. A third instance substitutes the writer with a probabilistic grammar.

\begin{figure}[!htbp]
\centering
\includegraphics[width=0.88\linewidth]{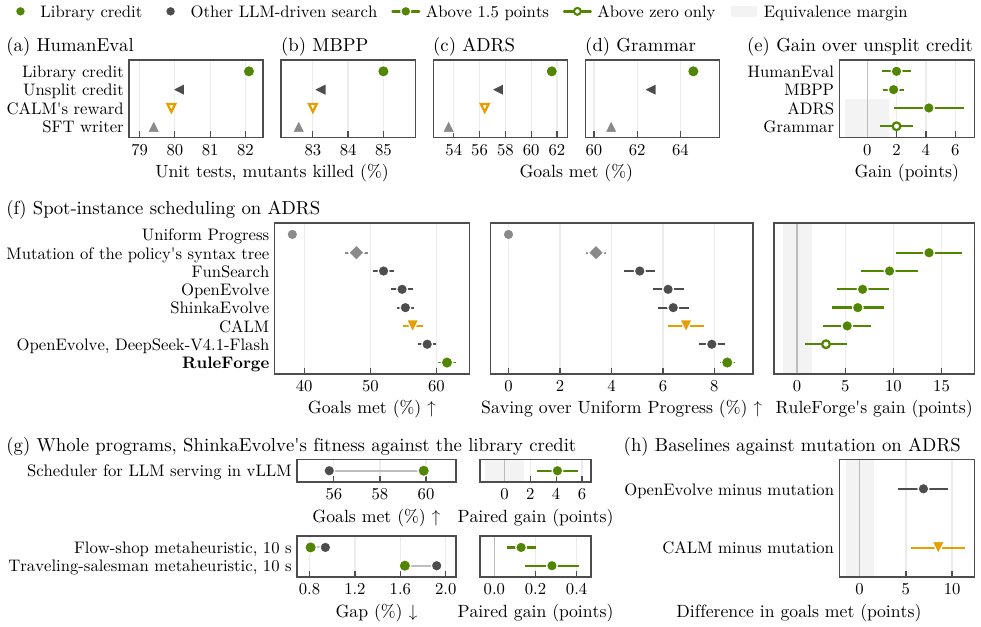}
\caption{ \textbf{Beyond scheduling rules, library credit outperforms unsplit credit in unit-test generation, on ADRS spot instances, for a probabilistic grammar, and in whole-program search.} Five-seed means and paired 95\% intervals, using Qwen3.5-4B \citep{qwen2026qwen35} unless specified with DeepSeek-V4.1-Flash. (a,b) Proportions of killable held-out mutants killed with ten retained tests. (c) ADRS held-out goals achieved (CALM row shows CALM in action). (d) Probabilistic grammar for inference scheduling (no parent rule for CALM, and 6.4 [5.1, 7.7] points improvement by RuleForge's writer). (e) Library minus unsplit credit in (a)-(d). (f) Achieved ADRS goals, cost saving vs Uniform Progress and window-bootstrapped leaders. (g) Library credit replacing ShinkaEvolve's fitness on whole programs (2,000 evaluations). (h) LLM search vs syntax-tree mutation on ADRS. Filled markers without an equivalence margin band exclude zero.}
\label{fig:app_spaces}
\end{figure}

\paragraph{Unit-test generation for mutation testing.} Mutation testing grades a test suite by the mutants it kills, where a mutant is a copy of the program with a single minor flaw. The writer observes a function from HumanEval \citep{chen2021codex} or MBPP's test split \citep{austin2021mbpp}, the tests they have selected and one mutant they miss. It produces one test and its gain is the set of mutants it newly kills. Each method has 30,833 verified tests and greedy admission picks five or ten tests per function from 64 samples. The unsplit credit matches TestDecision \citep{wang2026testdecision}, and Figure~\ref{fig:app_spaces} shows the rewards.

\paragraph{Spot-instance scheduling from ADRS.} In the spot-instance problem in ADRS \citep{cheng2025adrs}, a job with a deadline is running either on cheap spot instances that the cloud can revoke, or on-demand ones. Each switch takes a delay. A goal succeeds if it finishes on-time saving 0.6, 0.7 or 0.8 times what the clairvoyant schedule saved, versus using all on-demand. The policies are Python classes that can choose any action at any step, giving a much larger program space. Every method begins from Uniform Progress \citep{wu2024cantbelate} and a greedy policy, and a selector chooses the policy per goal. Every method is run until either it has tried 6,000 policies or consumed as many busy GPU hours as RuleForge.

OpenEvolve \citep{sharma2025openevolve} and CALM \citep{huang2026calm} outperform syntax-tree mutation, perhaps because the language model is still a relevant prior over such policies (see Figure~\ref{fig:app_spaces}h). But RuleForge outperforms every other method, even on a significantly larger DeepSeek-V4.1-Flash model. Its writer learns to identify promising policies to include in the library, while searches increasingly stay close to their current best policy.

\begin{figure}[!htbp]
\centering
\includegraphics[width=\linewidth]{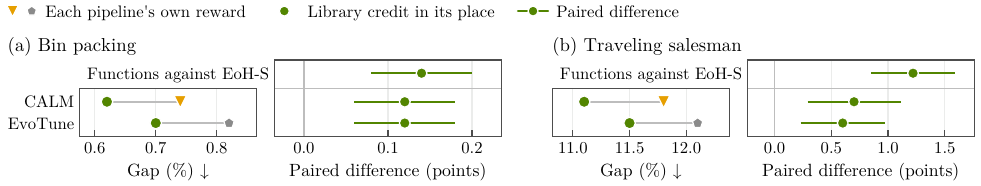}
\caption{ \textbf{The library credit improves CALM's and EvoTune's final gap under their own pipelines, and RuleForge's first ten Python functions improve on EoH-S under its own protocol.} In (a) and (b) the left panel pairs the final gap under each pipeline's own reward with the gap using the library credit instead, and the right panel gives each paired difference in points of gap and its 95\% interval. All intervals lie above zero. Holm's over the four CALM and EvoTune differences yields $p$ of 0.001, 0.008, 0.003 and 0.008. The top row shows the improvement of RuleForge's functions over EoH-S. Because CALM's, EvoTune's, and EoH-S's own published traveling salesman pipelines build tours city by city, their gaps here are on a different scale from Table~\ref{tab:main}.}
\label{fig:app_transplants}
\end{figure}

\paragraph{The reward in other pipelines.} Inside CALM's own code and budget of 2,000 model queries on bin packing and the traveling salesman problem, we swap its reward for the library credit. CALM's population is the library, and each training instance is a goal of zero gap where $u$ is the gap of its best base heuristic so a copy of a kept heuristic gains nothing. Inside EvoTune's code at its budget of 22,400 programs, taking its database as the library and one prompt's outputs as the group, the library credit splits its DPO pairs. The final gap drops in both pipelines on both problems (Figure~\ref{fig:app_transplants}). Following EoH-S's protocol with ten heuristics assessed by their best member on its test sets and 2,000 evaluations, the first ten Python functions admitted by RuleForge's loop outperform EoH-S rerun with a frozen DeepSeek-V4.1-Flash \citep{deepseek2026v41flash}, which lands near EoH-S's reported results \citep{liu2025eohs}, on both problems. Because these three published pipelines construct traveling salesman tours city by city rather than by insertion, their gaps are on a different scale from Table~\ref{tab:main}.

\paragraph{Whole programs.} Inside ShinkaEvolve \citep{lange2025shinka}, a frozen DeepSeek-V4.1-Flash writes entire schedulers for multi-tenant LLM serving in vLLM, or entire metaheuristics for the flow shop and the TSP, and the library credit over its archive supplants its fitness in parent selection and admission. Across 5 seeds of 2,000 evaluated programs, the credit boosts goals achieved in vLLM from 55.8 to 59.9\% and reduces the metaheuristics' gaps from 0.94 to 0.81\% and from 1.92 to 1.64\%, each above 0 (Figure~\ref{fig:app_spaces}g), while these whole schedulers still stay below RuleForge's rules, which meet 61.0\% of the same vLLM goals.

\paragraph{A grammar instead of a language model.} A probabilistic context-free grammar over the inference rules supplants the writer. This grammar is initialized from the hand-written rules and retrained under each credit by REINFORCE once with groups of 8, as in deep symbolic regression \citep{petersen2021dsr} (Figure~\ref{fig:app_spaces}).
\section{GPU cluster scheduling}
\label{app:cluster}

\paragraph{Traces and windows.} The Philly trace \citep{jeon2019philly} captures a Microsoft GPU cluster in late 2017, and Alibaba's Spot GPU trace \citep{duan2026gfs} captures preemptible jobs on spare A100 capacity (Table~\ref{tab:app_cluster_setup}). Each tenant is guaranteed the share of training-period GPU-hours consumed by its jobs. We score twelve-hour windows and replay each job's last attempt from one week prior to the window to three days after it. Training and the main comparisons replay a share of each cluster's machines and consider only the windows that are contended, whose jobs would satisfy that share on average. This demand gate was fixed prior to training any rule. As each trace only holds out a few calendar weeks, the sign test of Section~\ref{sec:results_systems} only rejects when a policy wins all the weeks.

\begin{figure}[!htbp]
\centering
\includegraphics[width=\linewidth]{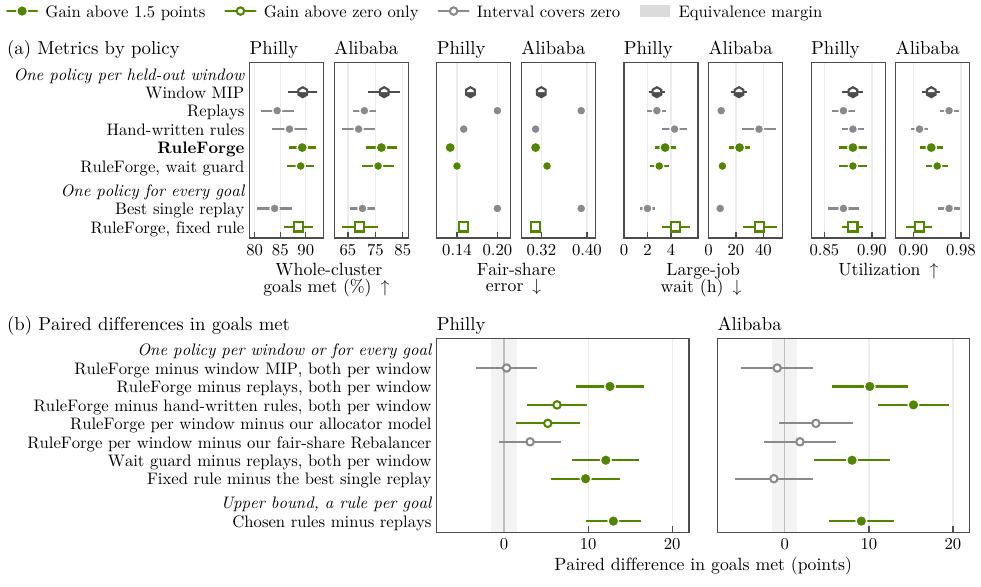}
\caption{ \textbf{RuleForge (one policy per window) beats the replays (with and without a wait guard) and the hand-written rules, and is inconclusive against the window MIP.} (a) The metrics that Figure~\ref{fig:cluster_main} omits, for those policies. Whole cluster goals met counts every held-out window, large-job wait means wait of jobs over 8 GPUs, and the wait guard gives preference to any job waiting over 12 hours. (b) Paired differences in held-out goals met on the contended windows (demand fills the machines in the replays). Error bars are 95\% over 4 day blocks. For each window, the shared selector chooses either a replay or a MIP weight from the goal bounds for the prior week. Our best fixed-variant staged MIP and fair-share Rebalancer (Section~\ref{sec:results_systems}) run as one policy each. On Philly the gain against the hand-written rules is significant in only some weeks, so its line is dotted.}
\label{fig:app_cluster_window}
\end{figure}

\begin{table}[!htbp]
\centering
\setlength{\abovetopsep}{3pt}
\caption{\textbf{Cluster trace replay setup (top) and dominant held-out rules over time (bottom).} Contended windows pass the demand gate; whole-cluster replay covers all 102 Philly and 118 Alibaba held-out twelve-hour windows. Two rules (A and B, neither reclaiming GPUs) cover 214 of 220 windows.}
\label{tab:app_cluster_setup}\label{tab:app_cluster_rules_time}
\scriptsize
\setlength{\tabcolsep}{3.5pt}
\begin{tabular}{@{}lll@{}}
\toprule
& Philly (Aug.--Dec.\ 2017) & Alibaba Spot GPU (184 days) \\
\midrule
Jobs (total, replayed) & 117,325 / 111,639 (15 VCs) & 466,867 / 169,020 (18.7\% Spot, 39/84 orgs) \\
Cluster \& replayed share & 552 nodes, 2,490 GPUs (40\%, 992 GPUs) & 432 8-GPU A100 nodes (80\%, 2,768 GPUs) \\
Windows (train / dev / held-out; whole) & 36 / 18 / 35 (102 whole; 7 wks, 12/13 blocks) & 24 / 12 / 33 (118 whole; 8 wks, 14/15 blocks) \\
Goals (train / held-out) & 720 / 1,120 & 480 / 1,056 \\
\bottomrule
\end{tabular}

\vspace{5pt}
\begin{tabular}{@{}l>{\raggedright\arraybackslash}p{2.5in}>{\raggedright\arraybackslash}p{1.9in}rr@{}}
\toprule
Rule & Expression & Behavior & Philly & Alibaba \\
\midrule
A & \leavevmode{\scriptsize\texttt{where(short > 0, short - 0.002*gpus, short - 0.008*gpus) + 0.0005*wait}} & Furthest below quota first; favors small/waiting jobs & 92 & 76 \\
B & \leavevmode{\scriptsize\texttt{where(short > 0, short - 0.002*gpus, short - 0.008*gpus) + 0.002*wait}} & Rule A with $4\times$ wait weight for backlogs & 8 & 38 \\
Other & Other library rules (changes: 8 Philly / 17 Alibaba; mean run 11.3 / 6.6 win.) & & 2 & 4 \\
\bottomrule
\end{tabular}
\end{table}
\paragraph{Metrics and goals.} Fair-share error measures how close each tenant's GPUs are to a max-min split of the busy GPUs weighted by their promised shares, as an L1 distance per busy GPU-hour. Delay is the 90th-percentile wait, while utilization is how much of the GPU-hour is spent on work that preemption does not discard. Goals bound two or three of these metrics, at thresholds drawn from the range of the replays for that window. Figures~\ref{fig:cluster_main} and \ref{fig:app_cluster_window} plot all the metrics for one policy per window and one policy for every goal.

\paragraph{Rules and the shared host.} It scores a waiting job from the job's GPU count, wait and machine size and from its tenant's shortfall, held GPUs and decayed usage. Its shortfall short is $1 - \mathrm{held}/\mathrm{promised}$ for its job's tenant, i.e., the fraction of promised GPUs lacking. The feature gpus is the job's GPU count, and wait is the job's time in queue (minutes). All rules execute on one shared host, the placement and backfill engine of Section~\ref{sec:results_systems}. It places jobs in score order via best-fit and holds the machine where the first blocked job needs fewest GPUs. The shared selector sees goal bounds derived from last week's replays and never sees bounds of its own scored window. It sees each tenant's shortfall, held GPUs and waiting jobs from last twelve hours. Take three sample jobs under the most-picked cluster rule,
\begin{equation*}
\texttt{where(short > 0, short - 0.002*gpus, short - 0.008*gpus) + 0.0005*wait}.
\end{equation*}
J1's tenant has 12 of its 32 promised GPUs (short 0.625), J1 asks for 32 GPUs after waiting 10 minutes so scores 0.566. J2's tenant has 24 of 32 (0.25), J2 asks for 8 GPUs after waiting 10 minutes so scores 0.239. J3's tenant has 40 of 32 ($-0.25$), J3 asks for 1 GPU after waiting 300 minutes so scores $-0.108$. When GPUs free, host starts J1 then J2 then J3 as in DRF the tenants furthest below their promised GPUs are selected first. J3's long wait lifts its score slowly, without reclaim this rule never evicts running jobs.

\paragraph{Rules over time.} The selector commits to one rule per twelve-hour window; the active rule therefore changes only at window boundaries (Table~\ref{tab:app_cluster_rules_time}). In practice, Rule A runs in 92 of 102 held-out Philly windows (8 changes in 51 days) and 76 of 118 Alibaba windows (17 changes in 59 days), with two rules covering 214 out of the 220 windows. Rule B quadruples Rule A's wait term, increasing a twelve-hour wait bonus from 0.36 to 1.44 so long-waiting jobs are prioritized during backlogs. The selector switches to Rule B after a window where a large portion of queued GPU demand has waited over six hours, and returns to Rule A once that backlog clears, logging one JSON record per window.

\begin{figure}[!htbp]
\centering
\includegraphics[width=0.80\linewidth]{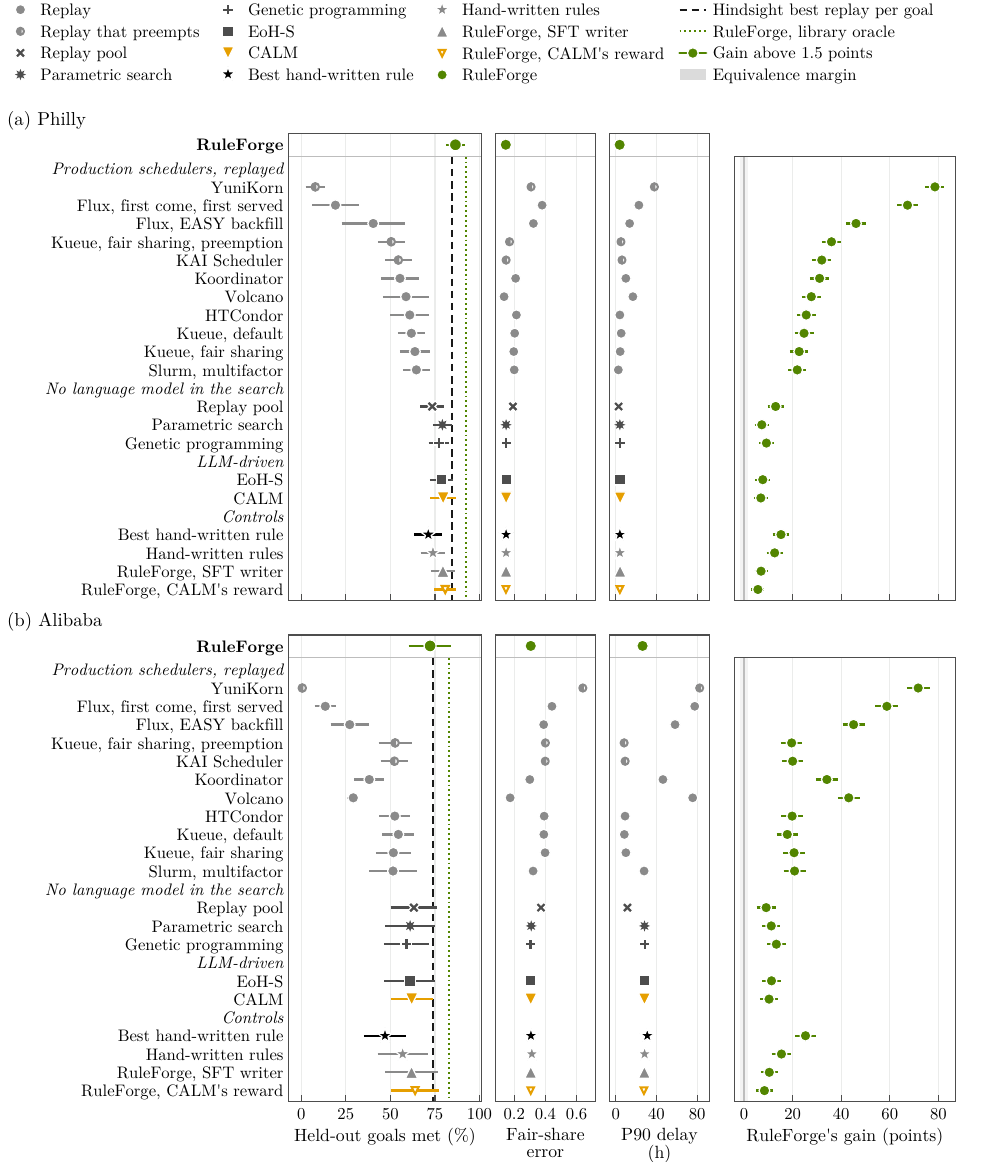}
\caption{ \textbf{With one policy per goal, RuleForge's selected rules achieve more held-out goals than any replay and all other searches on both traces, and their difference from the hindsight best replay per goal remains inconclusive.} The learned methods use five seeds; the replays are performed once on each cluster's replayed share (Table~\ref{tab:app_cluster_setup}). Intervals represent 95\% $t$ intervals from a bootstrap over four-day blocks, paired for the leaders. We report average fair-share error and P90 delay in hours over all held-out goals. Since the hindsight best replay and the library oracle choose a policy per goal after the replay, they are lines and have no metric. The rules and the parametric search run on the shared host.}
\label{fig:app_cluster}
\end{figure}

\begin{figure}[!htbp]
\centering
\includegraphics[width=0.88\linewidth]{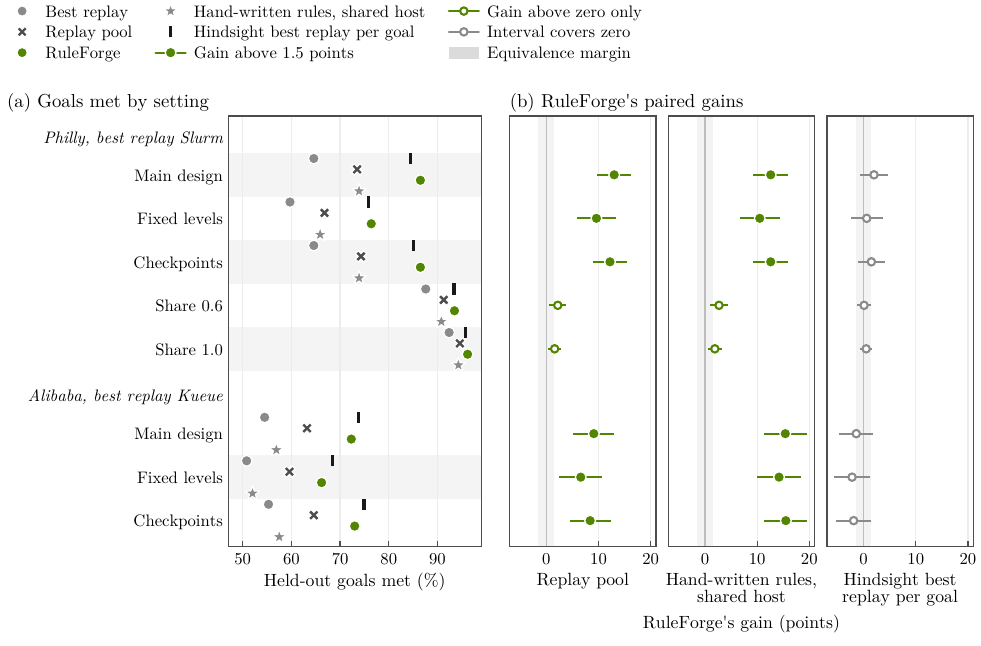}
\caption{ \textbf{RuleForge outperforms the replay pool and hand-written rules in all settings, though some gains are significant in only some weeks.} Fixed levels set fair-share error at most 0.15, 0.25 or 0.35, delay at most 2, 6 or 24 hours, utilization at least 0.85 or 0.90 and large-job wait at most 12 or 48 hours. The checkpoint rows resume preempted jobs from hourly checkpoints and share rows replay Philly on 60 and 100 percent of its GPUs and score every held-out window, as few windows pass the demand gate. Under fixed levels Alibaba's pool wins one of eight weeks and at a larger share Philly's pool and hand-written rules each win one of seven (Section~\ref{sec:results_systems}).}
\label{fig:app_cluster_goals}
\end{figure}

\paragraph{Baselines.} We replay each production scheduler from its documentation and defaults (Table~\ref{tab:app_cluster_map}). A preempted job is restarted from scratch, and Figure~\ref{fig:app_cluster_goals} also resumes it from a checkpoint. YuniKorn fulfills the fewest goals (Figure~\ref{fig:app_cluster}). YuniKorn's default configuration reserves a machine for any job that cannot be scheduled and these reserved machines remain unused as other jobs are pending.

\begin{table}[!htbp]
\centering
\setlength{\abovetopsep}{4pt}
\caption{ \textbf{Eight production schedulers as replayed.} Decayed usage sorts tenants by GPU-hours used over promised shares \citep{ghodsi2011drf}, at Slurm's seven-day or HTCondor's one-day half-life. DRF sorts tenants by GPUs held over promised shares. Volcano only starts a job while its tenant is within its deserved share, and Koordinator only while the tenant is within its runtime quota. Bin packing and best fit take the machine a job leaves fullest. EASY backfill reserves the first blocked job's start from recorded run times. Reclaim evicts the youngest single-machine jobs of tenants above their share. The replay pool lets the selector choose among all eleven configurations of the eight schedulers. The last column grades four replays against released code (Slurm simulator and KWOK controllers) and the other seven against each scheduler's documentation and default configuration (doc.). A documentation grade is close when the replay models every documented mechanism and loose when it approximates one.}
\label{tab:app_cluster_map}
\footnotesize
\setlength{\tabcolsep}{3.5pt}
\begin{tabular}{@{}>{\raggedright\arraybackslash }p{1.72in}>{\raggedright\arraybackslash }p{1.22in}>{\raggedright\arraybackslash }p{0.64in}>{\raggedright\arraybackslash }p{0.68in}>{\raggedright\arraybackslash }p{0.96in}>{\raggedright\arraybackslash }p{0.62in}@{}}
\toprule
Scheduler & Queue order & Placement & Backfill & Preemption & Grade \\
\midrule
Slurm, multifactor fair share & decayed usage & best fit & EASY & none & loose \\
Volcano & DRF within deserved share & bin packing & greedy & none & loose, doc. \\
Kueue, default & within quota first, then arrival & bin packing & greedy & none & close \\
Kueue, fair sharing & least borrowing first & bin packing & greedy & none & close \\
Kueue, fair sharing, preemption & least borrowing first & bin packing & greedy & reclaim over share & close, doc. \\
KAI Scheduler & DRF & bin packing & greedy & reclaim over share & loose \\
YuniKorn & DRF & bin packing & reservations & reclaim over share & loose, doc. \\
HTCondor & decayed usage & best fit & greedy & none & loose, doc. \\
Koordinator & arrival within runtime quota & bin packing & greedy & none & loose, doc. \\
Flux, EASY backfill & arrival & first fit & EASY & none & close, doc. \\
Flux, first come, first served & arrival & first fit & none & none & close, doc. \\
\bottomrule
\end{tabular}

\end{table}

\paragraph{Released schedulers.} On every third contended held-out window we run Slurm in its simulator \citep{simakov2018slurmsim}, and Kueue and KAI as released controllers on KWOK nodes. Run inside Kueue or Slurm, the selected rules follow the scheduler's default. Their discrepancy with the same rules on the shared host is inconclusive.

\paragraph{A policy per goal.} Using a policy per goal, our selected rules beat all replays on both traces in every calendar week (Figure~\ref{fig:app_cluster}). Our rules stay ahead of hand-written rules and the replay pool when operator levels are fixed before any run, when preempted jobs resume from checkpoints, and when Philly is replayed on more of its GPUs (Figure~\ref{fig:app_cluster_goals}). Against Alibaba's pool when levels are fixed and against Philly's pool and hand-written rules at a larger proportion, the gain is significant in only some weeks.

\paragraph{A parametric search.} The most-picked cluster rule is a DRF order with small-job bias (Table~\ref{tab:final_rules}). Parametric search over this family with CMA-ES \citep{hansen2016cmaes} still trails RuleForge (Figure~\ref{fig:app_cluster}).

\paragraph{The shared host.} On Philly the hand-written DRF rule alone achieves more goals on the shared host than any replay, so the shared host accounts for about a third of RuleForge's gain over the best single replay (Figure~\ref{fig:app_cluster}). On Alibaba the best hand-written rule alone achieves fewer goals than the best replay, so the shared host accounts for none of its gain.
\section{Agentic inference scheduling}
\label{app:agentic}

\paragraph{Programs and goals.} The agent program sequentially makes model calls, each only after a tool from the previous call returns. We replay OpenHands \citep{wang2025openhands} trajectories that SWE-Gym \citep{pan2024swegym} provides for eleven Python repositories (Table~\ref{tab:app_agentic_setup}). The simulator never interrupts a call in progress, and a call with a cached context only predicts its newly introduced tokens. A goal limits a tenant's program 90th-percentile finish time, either its deviation from equal share or its proportion of completed programs. Thresholds are derived from the results of four classical window orderings on the scored window.

\begin{table}[!htbp]
\centering
\caption{ \textbf{Agentic workload replay setup.} The main split holds out four repositories, and two rotated splits hold out the other seven. Each tuned baseline setting meets the most training goals on its grid and is retuned on every split.}
\label{tab:app_agentic_setup}
\footnotesize
\begin{tabular}{@{}lp{0.78\linewidth}@{}}
\toprule
Programs & 2,438 SWE-Gym task instances from eleven Python repositories, with tool run times from their timestamps \\
Tenants & 8 synthetic tenants, each program assigned at random \\
Arrivals & 160 programs per window, at three times what four to eight slots serve \\
Prefix cache & 400 thousand tokens, least recently used \\
Training & 12 windows and 576 goals from 7 repositories \\
Held out & 120 windows and 1,920 goals from the other 4 repositories \\
Program features & attained (thousands of tokens served to the program), calls issued so far, a flag for a cached context and the last tool's run time, beside the inference features of Table~\ref{tab:app_features} \\
Autellix's queue order & 4 priority queues, a first boundary of 2 thousand tokens, a boundary ratio of 4 and promotion at a wait of 4 s per thousand tokens served, from grids of 2 to 6 queues, 1 to 8 thousand tokens, ratios 2 to 8 and 1 to 8 s \\
Hierarchy & $w_1 = 2$ from 0.5, 1, 2, 3, 5 and $w_2 = 0.5$ from 0, 0.25, 0.5, 1 \\
DLPM-style & a quantum of 4 thousand tokens per tenant, from 1 to 16 thousand \\
\bottomrule
\end{tabular}
\end{table}

\begin{figure}[!htbp]
\centering
\includegraphics[width=0.76\linewidth]{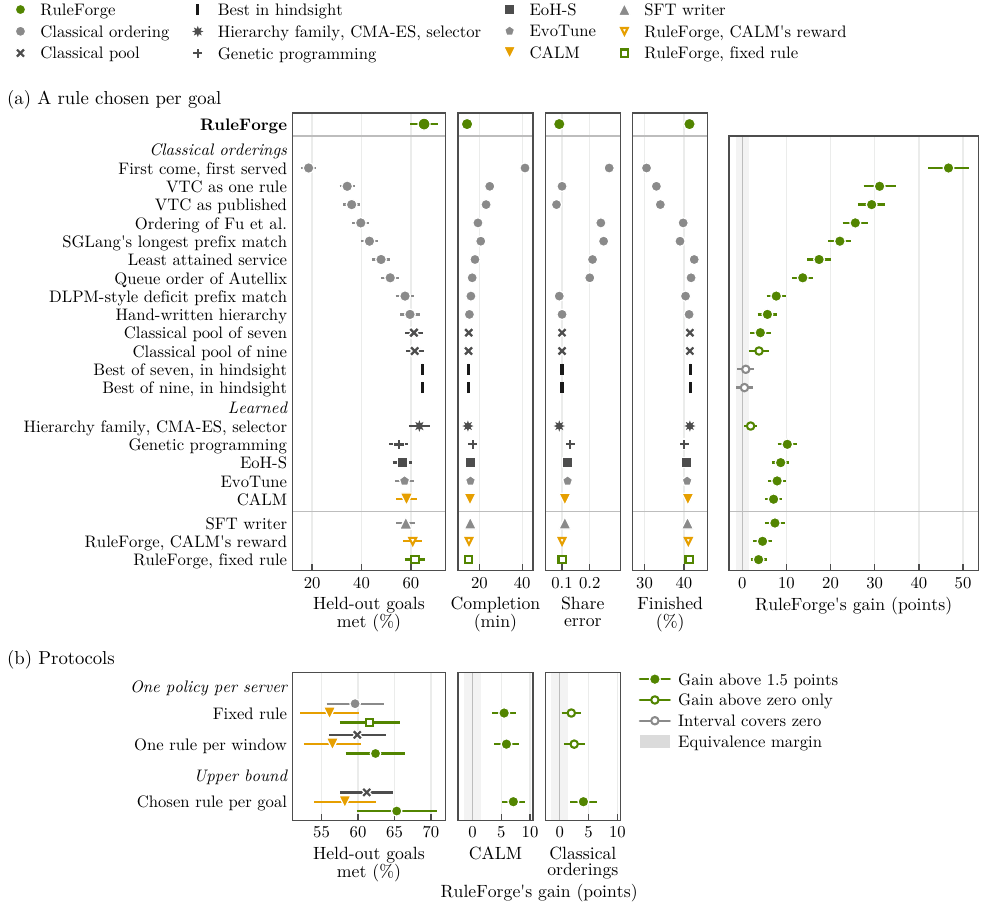}
\caption{ \textbf{On agentic scheduling RuleForge outperforms CALM and the classical orderings under every protocol, and only its contrast with the hindsight best ordering is inconclusive.} Means are over five seeds on the main split's four held-out repositories, with 95\% $t$ intervals over repositories. Completion is the tenant mean of the 90th-percentile program completion time, counting an unfinished program's age at the window's end, and share error is the L1 distance from equal shares. Finished is the percent of programs that finish within the window. Hindsight rows pick the best ordering for each goal after the fact. The hierarchy family row runs CMA-ES at RuleForge's budget over the hand-written hierarchy's form, widened by a deficit gate and a token term, and admits every point it evaluates. In (b) the classical entry is the hand-written hierarchy as a fixed rule and the pool of seven per goal.}
\label{fig:app_agentic}
\end{figure}

\paragraph{Rules and baselines.} An agentic rule observes the inference features and four features of the call's program. VTC \citep{sheng2024vtc} tracks the tokens served to each tenant and serves the tenant with the fewest first. We run it as one rule and as published. Least attained service runs the call of the program least served. Autellix's queue order \citep{luo2025autellix} partitions the least-attained-service order into priority queues and elevates calls that have waited a long time. It runs without preemption in our simulator and with preemption in vLLM (Figure~\ref{fig:app_vllm_steady}). The hand-written hierarchy $w_1\,\mathrm{deficit} + 1/(1 + \mathrm{attained}) + w_2\,\mathrm{cached}$ serves the tenant furthest under its share, and within that the program least served. SGLang's longest prefix match \citep{zheng2024sglang} favors cached prefixes, and a DLPM-style ordering \citep{cao2025dlpm} does the same among tenants with deficit credit. Together with first come, first served and the ordering of \citet{fu2024ltr}, these orderings form the classical pool of nine. The classical pool of seven excludes the two prefix matches.

\paragraph{Results.} Used as one rule per window or as one fixed rule, RuleForge beats CALM and the classical orderings, including the hierarchy (Figure~\ref{fig:app_agentic}). Since the hierarchy does not seed any method's library here, a baseline must discover its deficit term on its own. CALM, EvoTune and EoH-S fail to do so within the budget and trail the hierarchy. Using a rule per goal, RuleForge beats all methods fixed before the replay (Figure~\ref{fig:app_agentic}). The rule picked most often, $3\,\mathrm{deficit} + [\mathrm{deficit} > 0] / (1 + \mathrm{attained}) + 0.5\,\mathrm{cached} - 0.002\,\mathrm{tokens}$, adds a deficit gate and a token term to the hierarchy. CMA-ES over this broader family recovers more than half of RuleForge's gain over the pool of seven.

\paragraph{Repositories and controls.} Across all eleven repositories, an exact sign-flip test rejects a zero gain against the pool of seven, the hierarchy, Autellix's queue order and CALM. This gain remains when thresholds are taken from the preceding window, when programs are traced to completion and when methods are executed using vLLM. RuleForge is equivalent to the pool of seven and the hierarchy on one tenant and the contrast between it and Autellix's queue order remains inconclusive. This contrast is inconclusive on programs shorter than five calls. RuleForge's gain over Autellix's queue order is due to tenant shares and long programs.

\end{document}